\documentclass[10pt,reqno]{amsart}

\usepackage{amsthm,amsmath,amsfonts,amssymb}
\usepackage{bm}
\usepackage[dvipdfmx]{graphicx}
\usepackage{subcaption}
\usepackage[font=small,labelfont=bf]{caption}
\usepackage{booktabs} % For professional-grade table lines

\usepackage{amsaddr}
\usepackage{verbatim}
\usepackage{xcolor}
\usepackage{fullpage}
\usepackage{placeins}
\usepackage{enumitem}

\usepackage{appendix}

\usepackage[sort&compress, numbers]{natbib}

\usepackage{hyperref}					
\hypersetup{colorlinks,					
	linkcolor=blue,
	citecolor=red}

\newtheorem{theorem}{Theorem}[section]

\newtheorem{lemma}{Lemma}[section]
\newtheorem{proposition}{Proposition}[section]
\newtheorem{assumption}{Assumption}[section]
\theoremstyle{definition}

\newtheorem{remark}{Remark}[section]
\newtheorem{example}{Example}

\allowdisplaybreaks

\def\AA{\mathcal{A}}

\def\BB{\mathcal{B}}
\def\LL{\mathcal{L}}
\def\NN{\mathcal{N}}

\def\R{\mathbb{R}}
\def\E{\mathbb{E}}

\newcommand{\ol}{\overline}
\newcommand{\wt}{\widetilde}

\def\llan{\left\langle}
\def\rran{\right\rangle}

\allowdisplaybreaks

\title{Convergence of Gradient Descent for Wide Shallow Networks in an Inverse Wave Source Problem with Interior Observations}
\author{ Yuanyuan Li\and Longjun Wu} 
\address{ Department of Mathematics, The Chinese University of Hong Kong, Shatin, N.T., Hong Kong, P.R. China }

\begin{document}

\begin{abstract}
This work investigates an inverse source problem for the wave equation subject to prescribed initial conditions and Neumann boundary conditions, where the unknown source is recovered from partial observations of the true solution on a subdomain. We employ two neural networks to approximate the source term and the corresponding wave field, respectively, and train the networks simultaneously. To address the ill-posedness of the inverse problem, we propose a regularized loss objective that incorporates the governing equation, initial and boundary conditions, observational data, together with some suitable penalty terms. We further analyze the optimization of the resulting learning problem and prove that, with high probability, gradient descent drives the empirical loss to zero when the networks are sufficiently wide and the step size is chosen appropriately. To the best of our knowledge, this represents the first theoretical optimization analysis for the neural solvers of inverse source problems. Numerical experiments support the convergence result and also demonstrate the effectiveness of the proposed loss formulation for source reconstruction.
\end{abstract}

\maketitle

\section{Introduction}

Inverse source problems for the wave equation arise naturally in a variety of practical engineering applications such as acoustic tomography \cite{IdemenAlkumru2012}, ultrasonic imaging \cite{LiLiebgott2025}, and seismology \cite{Apostol2019}. The form of the observation data gives rise to different classes of inverse source problems that involve distinct techniques, including boundary measurements \cite{ElAbdellatif2001}, interior observations \cite{ImanuvilovYammamoto2001}, final-time data \cite{GuZhangZhang2026}, and other types of observations. We refer to the literature \cite{Yamamoto2025} for a comprehensive overview. 
Delaunay et al. \cite{DelaunayImperialeMoireau2026} investigated the recovery of the spatial component of a separable source in the wave equation with homogeneous Dirichlet boundary conditions from noisy interior observations. Under suitable observability conditions, they established identifiability estimates and developed a reduced-order Kalman estimator that sequentially computes the minimizers of a Tikhonov-regularized least-squares functional. In the present work, we consider the following inverse source problem for the wave equation with nonhomogeneous initial and Neumann boundary data:
\begin{equation}\label{eq:IBVP}
\left\{
    \begin{aligned}
        &\partial_t^{2}u(x,t) = \Delta u(x,t) + p(x) u(x,t) + f(x)R(x,t), &(x,t)\in \Omega\times (0,T),\\
        &u(x,0)=u_0(x),~\partial_tu(x,0)=u_1(x),&x\in\Omega,\\
        &\partial_\nu u(x,t) = \nabla_x u(x,t)\cdot\nu(x)=q(x,t),& (x,t)\in \partial\Omega\times (0,T),
    \end{aligned}
\right.
\end{equation}
where \(\Omega\subset \R^d\) is a bounded domain and $\nu(x)$ is the unit outward normal vector to $\partial \Omega$ at $x$.
The inversion task is to determine the spatial source $f(x)$ from the interior observation $\partial_t u$ and $\partial_t^2 u$ on $\Omega_{s}\times (0,T)$, with $\Omega_s\subset \Omega$, and $T>0$ suitably given. The \(H^2\)-norm in time of \(u\) originates from a stability estimate of the inverse wave source problem by internal measurement (see Lemma \ref{L:Inv-stab}). We will employ neural solvers with a suitably designed loss for the reconstruction and establish rigorous convergence guarantees for the optimization algorithm. 

The uniqueness and stability of the inverse source problem for the wave equation have been extensively studied under various measurement settings. Yamamoto \cite{Yamamoto1995} considered recovery of an unknown spatial source multiplied by a known temporal function with zero initial and Dirichlet boundary conditions. With a suitable observation boundary and sufficiently long observation time, he established uniqueness and global Lipschitz stability such that the \(L^2\)-norm of the source is bounded by the \(H^1\)-norm in time of the solution's normal derivative on the observed boundary. Hu et al. \cite{HuKianZhao2020} studied inverse acoustic source problems in unbounded domains using displacement measurements on an enclosing surface that is far away from
the source support. Under additional separation and connectivity conditions, their results allow for the simultaneous recovery of the spatial source and an embedded sound-soft obstacle from observations over an infinite time interval. They also provided the conditional logarithmic stability of the inversion for time-dependent sources whose dependence on one spatial coordinate is prescribed by a known factor, where the \(L^2\)-norm of the unknown source is controlled by a bound involving the \(H^3\)-norm in time of the solution with values in \(H^{3/2}\)-norm of the observation surface. Moreover, Yu Imanuvilov and Yamamoto \cite{ImanuvilovYammamoto2001} investigated the global Lipschitz stability for spatial source inversion from partial internal measurement in a wave equation with homogeneous initial and Neumann boundary conditions by establishing the lower and upper bounds for the \(L^2\)-norm of the source term through the \(H^2\)-norm in time of the PDE solution, which was then extended to a more general setting \cite{JiangLiuYamamoto2017}. We also refer to \cite{Yamamoto2025,Bellassoued2017} for more details about the inverse source problem in hyperbolic systems. 

In addition to the theoretical analysis, various numerical methods have been developed for the inverse source problems to deal with the ill-posed nature, including approaches based on Tikhonov regularization \cite{JiangLiuYamamoto2017, hu2025conditionalstabilitynumericalreconstruction}, iterative schemes \cite{BaoLinTriki2011}, spectral reconstruction \cite{ZhangGuo2015, WangGuoZhangLiu2017}, and direct sampling methods \cite{JiJiaoLuWang2024}. More recently, neural PDE solvers, especially physics‑informed neural networks (PINNs) \cite{PINN2019}, have become a promising alternative for inverse problems \cite{Zhang2023,CenJinLiZhou:2025,JinLiQuanZhou:2024}, particularly in overcoming the computational challenges of high‑dimensional settings. In \cite{DuanJiaoYangZhang2024}, a deep learning method that integrates Tikhonov regularization with PINNs was developed for solving elliptic inverse source problems from interior data. The authors also provided a convergence analysis of the empirical risk minimization estimator covering both approximation and generalization errors, partially explaining why this approach demonstrated remarkable robustness against the noise. In \cite{ZhangLiLiu2023}, a PINN-based approach was proposed to recover the source term in a parabolic equation from final-time data, where generalization error estimates were derived by establishing conditional stability of the inverse problem, quantified in terms of the training error and the noise level in the data. In \cite{ZhangLi2026}, a PINN was deployed to reconstruct the source term in a heat equation from measurements collected on a subdomain at two distinct time instants, where the authors demonstrated that the neural network can effectively approximate the solution and derived generalization error estimates for the source term, once again expressed in terms of the training error and the data noise level. 

Despite the successful numerical instances of neural solvers for the inverse source problem, the optimization analysis of the training algorithm remains largely absent. Moreover, the approximation and generalization estimates mentioned above are contingent upon the training loss achieved by the networks. This dependence renders a rigorous optimization analysis both necessary and urgent, as the reliability of these estimates hinges on the performance of the training process. 
Convergence of neural-network training has been studied from several perspectives. For shallow ReLU networks classifying data supported on mutually orthogonal subspaces, Long et al. \cite{LongYinXin2021} established convergence of the population hinge loss to zero under boundedness and nondegeneracy assumptions. A kernel-based approach to analyzing network training is provided by the neural tangent kernel (NTK) \cite{JacotGabrielHongler2018}, which has recently been generalized to the differential neural tangent kernel (DNTK), a unified framework specifically designed to study PINNs across various PDEs in the over‑parameterized regime \cite{JinWu:2026DNTK}, where the training objective is a physics‑informed loss that incorporates differential operators. For wide PINNs, the DNTK converges to a deterministic kernel and remains nearly constant throughout training, which enforces the model evolution into a linear kernel regression, thereby arriving at a global minimum. Indeed, through the lens of DNTK, several global convergence results have been derived for linear PDEs, including deterministic \cite{Gao2023,Xu2024,xu2026fast} and stochastic algorithms \cite{JinWu:2027SGM}. However, these theoretical studies on PINNs primarily focus on forward problems where only a single network is involved, while the implications of these optimization dynamics for inverse problems remain unexplored. In contrast, one often employs two networks as surrogates for the source term and the wave field for the inverse problem, which are trained simultaneously by minimizing a coupled loss objective \cite{DuanJiaoYangZhang2024,ZhangLi2026,ZhangLiLiu2023}.

In this work, we consider the inverse source problem \eqref{eq:IBVP} for wave equations with nonzero initial condition and Neumann boundary condition, where we employ two separate neural networks to approximate the solution \(u\) and the source term \(f\), respectively. We propose a novel loss function by combining stability estimates for the ill-posed inverse problem with energy estimates for the underlying PDE, and train the two networks simultaneously. Then, we establish a global stability estimate for the neural solvers covering the noise from both the measurement data and the PDE coefficients. Since practical implementations rely on empirical loss functions based on finite samples, we further investigate the optimization process and prove that, with sufficiently wide neural networks and appropriately chosen learning rates, the empirical loss converges exponentially to zero within the DNTK framework. The difficulty lies in the coupling phenomenon where two sets of network parameters are renewed together through a single loss when the networks are trained simultaneously. Our strategy is to first prove that the joint Gram matrix at initialization is positive with high probability, leveraging the positivity result for the DNTK \cite{JinWu:2026DNTK}, and that it remains in a neighborhood of its initial value during training for wide networks, despite the simultaneous updates of both parameter sets, which induces a linear decay rate. Through our proof, we find that a sufficiently large width for both networks is essential for the convergence guarantee, which aligns with the intuition that powerful expressivity is required for both the source and solution networks in the inverse source problem. Finally, numerical experiments are conducted to validate the convergence guarantee and showcase the efficacy of the proposed PINN-based framework for solving inverse source problems.

The rest of the paper is organized as follows. In Section \ref{S:stability}, we outline our settings and present the design of the loss objective for the inverse problem under consideration, together with a stability estimate. In Section \ref{S:convergence}, we establish that the empirical loss for wide networks trained by gradient descent converges to zero under the DNTK framework. In Section \ref{S:numeric}, we conduct numerical experiments to validate the theoretical findings and the validity of the proposed loss. In Section \ref{se:conclusion_future}, we discuss the directions of the future work.

\section{Source inversion scheme} \label{S:stability}
The neural solver for the source inversion of the hyperbolic equation \eqref{eq:IBVP} relies on the following assumption and stability estimate. 

\begin{assumption}\label{asum:subdomain_IBVP}
    Let $\Omega\subset \mathbb{R}^{d}$ be a bounded domain with $C^2$-smooth boundary $\partial \Omega$ and  \(\Omega_s \subset \Omega\) a subdomain.
    \begin{enumerate}
        \item There exists some $x_0\not\in \overline{\Omega\setminus \Omega_s}$ such that $\left\{x\in\partial \Omega\mid (x-x_0)\cdot \nu(x)>0 \right\}\subset \partial \Omega_s$ and $T>\sup_{x\in\Omega} \left|x-x_0\right|$.
        \item For any $x\in\partial \Omega\setminus \partial \Omega_s$, there exists an open ball $U_x$ centered at $x$ such that $U_x \cap \Omega$ is convex.
        \item There exist positive constants $C$ and $r$ such that the coefficients in the PDE \eqref{eq:IBVP} satisfy $\left\|p\right\|_{L^\infty(\Omega)}\leq C$, $R\in H^1(0,T;L^\infty(\Omega))$ with $ \left\|\partial_t R\right\|_{L^2(0,T;L^\infty(\Omega))}\le C$ and $\left|R(x,0)\right|\geq r>0$ for $x\in\overline{\Omega}$.
    \end{enumerate}
\end{assumption}

\begin{lemma}[\protect{\cite[Corollary 3.1]{ImanuvilovYammamoto2001}}]\label{L:Inv-stab}
    Let $u$ be the solution of the initial-boundary value problem \eqref{eq:IBVP} with zero initial and boundary value, that is $u_0(x)=u_1(x)=0$ for $x\in\Omega$ and $q(x,t)=0$ for $(x,t)\in\partial\Omega\times(0,T)$. Under the Assumption \ref{asum:subdomain_IBVP}, there exists a constant $C_*=C_*(\Omega_s,C,r,\Omega,T)>0$, such that 
    \[
    \left\|f\right\|_{L^2(\Omega)}\ge C_*^{-1}\left(\left\|\partial_t u\right\|_{L^2(\Omega\times (0,T))}+\left\|\partial_t^2 u\right\|_{L^2(\Omega\times (0,T))}\right),
    \]
    and 
    \[
    \left\|f\right\|_{L^2(\Omega)}\le C_*\left(\left\|\partial_t u\right\|_{L^2(\Omega_s\times(0,T))}+\left\|\partial_t^2u\right\|_{L^2(\Omega_s\times (0,T))}\right).
    \]
    % \begin{equation*}
    %     \begin{split}
    %         C_*^{-1}\left(\left\|\partial_t u\right\|_{L^2(\Omega\times (0,T))}+\left\|\partial_t^2 u\right\|_{L^2(\Omega\times (0,T))}\right)\le \left\|f\right\|_{L^2(\Omega)}\le C_1\left(\left\|\partial_t u\right\|_{L^2(\Omega_s\times(0,T))}+\left\|\partial_t^2u\right\|_{L^2(\Omega_s\times (0,T))}\right).
    %     \end{split}
    % \end{equation*}
\end{lemma}

To reconstruct the source term, we use two shallow networks \(u_\theta(x,t)\) and \(f_\kappa(x)\) as the surrogate of the PDE solution and source term in the equation \eqref{eq:IBVP} respectively: 
\begin{equation} \label{E:networks}
    u_{\theta}(x,t)=\frac{1}{\sqrt{M_{\theta}}}\sum_{i=1}^{M_\theta}a_i^{\theta}\sigma\left(w_i^{\theta}\cdot x+v_i^{\theta} t + b_i^{\theta}\right),\quad f_{\kappa}(x)=\frac{1}{\sqrt{M_{\kappa}}}\sum_{j=1}^{M_{\kappa}}a_j^{\kappa}\sigma\left(w_j^{\kappa}\cdot x + b_j^{\kappa}\right),
\end{equation}
where $a_i^{\theta},v_i^{\theta}, b_i^{\theta}, a_j^{\kappa}, b_j^{\kappa}\in\mathbb{R}$, and $w_i^{\theta}, w_j^{\kappa}\in\mathbb{R}^{d}$. We use $P=(\theta,\kappa)$ with $\theta=(a_i^{\theta}, w_i^{\theta},v_i^{\theta},b_i^{\theta})_{i=1}^{M_{\theta}}$ and $\kappa=(a_j^{\kappa},w_j^{\kappa}, b_j^{\kappa})_{j=1}^{M_{\kappa}}$ to denote the learnable parameters. Therefore, the size of $P$ is $|P|=M_{\theta}(d+3)+M_{\kappa}(d+2)$. Suppose we have the following data: initial condition \((u_0^\epsilon(x),u_1^\epsilon(x))\), boundary condition \(q^\epsilon(x,t)\), and the internal measurement of the true solution \( \left. \partial_t u(x,t) \right|_{\Omega_s\times (0,T)} \approx \left. \psi_1^\epsilon(x,t) \right|_{\Omega_s\times (0,T)}\) and \(\left. \partial_t^2 u(x,t) \right|_{\Omega_s\times (0,T)} \approx \left. \psi_2^\epsilon(x,t) \right|_{\Omega_s\times (0,T)}\), where the superscript \(\epsilon\) infects the distance in some suitable norm between the observable and true data caused by the measurement.
To approximate the true solution and source by networks, the intuitive choice for the physics-informed loss is combining of the loss of ordinary PINNs for the PDE \eqref{eq:IBVP} and the data fitting terms from the measurement \((\psi_1^\epsilon,\psi_2^\epsilon)\). However, the stability estimate in Lemma \ref{L:Inv-stab} holds under the zero initial/boundary conditions that are noiseless. In fact, even if we have the exact form of these functions, the noise will still arise due to the discretization. 
Therefore, we need the following energy estimate for the hyperbolic equation under our specific configuration. The proofs in this section can be found in Appendix \ref{S-A:stability}.

\begin{lemma}\label{L:energy-est}
Let $\Omega \subset \mathbb{R}^n$ be a bounded domain with $C^2$ continuous boundary $\partial\Omega$ and $[0, T]$ a finite time interval. Consider the hyperbolic initial-boundary value problem:
\begin{equation}\label{eq:pde_system}
\left\{
\begin{aligned}
&\partial_t^2 u - \Delta u - p(x)u = r(x,t), & (x,t) \in \Omega \times (0,T), \\  
&u(x,0) = u_0(x), \quad \partial_t u(x,0) = u_1(x), &  x\in \Omega,\\
&\partial_\nu u = q(x,t), & (x,t) \in \partial\Omega \times (0,T).
\end{aligned}
\right. 
\end{equation}
Suppose $p \in L^\infty(\Omega)$, $u_0 \in H^2(\Omega)$, $u_1 \in H^1(\Omega)$, $r \in H^1(0,T; L^2(\Omega))$, $q \in H^2(0,T; L^2(\partial\Omega))$ 
% {\color{red} (Should it be $q\in H^1$ or $q\in H^2$?)}
and the compatibility condition \(\partial_\nu u_0=q(\cdot,0)\) on \(\partial\Omega\) holds. 
Then there exists a positive constant $C_T$ depending only on $\Omega$, $T$ and $\|p\|_{L^\infty(\Omega)}$ such that the following space-time energy estimate holds:
\begin{equation*}
\begin{aligned}
\|\partial_t u\|^2_{L^2(\Omega\times(0,T))}+\|\partial_t^2 u\|^2_{L^2(\Omega\times(0,T))} 
\leq  C_T \left( \mathcal{I}_0^2 + \|r\|_{H^1(0,T;L^2(\Omega))} + \|q\|_{H^2(0,T;L^2(\partial\Omega))} \right), 
\end{aligned}
\end{equation*}
where the initial data norm $\mathcal{I}_0^2$ is defined by
\(\mathcal{I}_0^2 = \|u_0\|_{H^2(\Omega)}^2 + \|u_1\|_{H^1(\Omega)}^2 + \|r(\cdot,0)\|_{L^2(\Omega)}^2\). 
Moreover, the conclusion still holds if the initial data norm $\mathcal{I}_0^2$ is replaced by \(\|u_0\|_{H^2(\Omega)}^2 + \|u_1\|_{H^1(\Omega)}^2\) due to the trace inequality \(\|r(\cdot,0)\|_{L^2(\Omega)}^2\leq C_T \|r(x,t)\|_{H^1(0,T; L^2(\Omega))}^2\).
\end{lemma}

Based on the stability estimate Lemma \ref{L:Inv-stab} and energy estimate Lemma \ref{L:energy-est}, we proposed the following expected physics-informed loss: 
\begin{equation}\label{eq:exp_loss}
\begin{aligned}
    L^{\mathrm{exp}}(u_\theta,f_\kappa) 
    =& \left\| \LL u_\theta(x,t) - f_\kappa(x)R(x,t) \right\|_{H^1(0,T;L^2(\Omega))}^2   \\
    & + \left\|u_\theta(x,0)-u_0^\epsilon(x)\right\|_{H^2(\Omega)}^2 
        + \left\|\partial_t u_\theta(x,0)-u_1^\epsilon(x)\right\|_{H^1(\Omega)}^2 \\
    & + \left\|\partial_\nu u_\theta(x,t) - q^\epsilon(x,t)\right\|_{H^2(0,T;L^2(\partial\Omega))}^2 \\
    & + \left\| \partial_t u_\theta(x,t) - \psi_1^\epsilon(x,t) \right\|_{L^2(\Omega_s\times (0,T))}^2 
        + \left\| \partial_t^2 u_\theta(x,t) - \psi_2^\epsilon(x,t) \right\|_{L^2(\Omega_s\times (0,T))}^2,
\end{aligned}
\end{equation}
with \(\LL:=\partial_t^2-\Delta-p\) be the PDE operator in equation \eqref{eq:IBVP}, and the norm \(\|g(x,t)\|_{H^s(0,T;L^2(\Omega))}\) be given by \(\sum_{i\leq s} \|\partial_t^i g(x,t)\|_{L^2(\Omega\times (0,T))}\). Apart from the commonly used \(L^2\) loss in PINNs, we also penalize the PDE residual and initial / boundary condition by adding the higher-order derivative terms. The similar consideration can also be found in the literature \cite{ZhangLiLiu2023,Czarnecki2017sobolev}. 
The following proposition shows the global stability of the considered inverse source problem and explains the principle of such design for the expected risk.  

\begin{proposition}\label{P:PDE_estimate}
Let \(u_{\mathrm{tr}}(x,t)\) be the true solution and \(f_{\mathrm{tr}}(x)\) the true source of the PDE \eqref{eq:IBVP}. Suppose the Assumption \ref{asum:subdomain_IBVP} and the coefficients and measurements satisfy
\begin{gather*}
    \|u_0(x)-u_0^\epsilon(x)\|_{H^2(\Omega)}\leq \epsilon,~ \|u_1(x)-u_1^\epsilon(x)\|_{H^1(\Omega)}\leq \epsilon, ~
    \|q(x,t)-q^\epsilon(x,t)\|_{H^2(0,T;L^2(\Omega))}\leq \epsilon, \\
    \left\| \partial_t u_{\mathrm{tr}}(x,t) - \psi_1^\epsilon(x,t) \right\|_{L^2(\Omega_s\times (0,T))} \leq \epsilon,~
         \left\| \partial_t^2 u_{\mathrm{tr}}(x,t) - \psi_2^\epsilon(x,t) \right\|_{L^2(\Omega_s\times (0,T))}\leq \epsilon.
\end{gather*}
If the networks \(u_\theta(x,t)\) and \(f_\kappa(x)\) satisfy \(L^{\mathrm{exp}}(u_\theta,f_\kappa)\leq \delta^2\), then \(\|f_\kappa(x)-f_{\mathrm{tr}}(x)\|_{L^2(\Omega)}\lesssim \epsilon + \delta \).
\end{proposition}

\begin{remark}\label{R:regularization}
    Intuitively, the norm of high order derivative regarding the PDE and initial / boundary conditions in the expected loss \eqref{eq:exp_loss} serve as regularization terms. Although the primary objective is source term inversion, all the available data pertain to the PDE solution and we can not directly penalize the unknown source because we have no ground-truth data for it. Instead, we penalize the network's approximation of the PDE solution \(u_\theta(x,t)\) which forces the estimated source term to be physically consistent as it is strictly coupled with the solution \(u_\theta(x,t)\) through the PDE. 
\end{remark}

In practice, we can not deal with the expected risk \eqref{eq:exp_loss} directly. Instead, we discretize it by sampling spatial and temporal points as follows:
\begin{itemize}
    \item Interior samples $X^I = \{x_a^{I}\in \Omega: a=1,\cdots, N^{I}\}$;
    \item Boundary samples $X^B = \{x_b^{B}\in\partial \Omega: b=1,\cdots, N^{B}\}$;
    \item Subdomain samples $X^S = \{x_c^{S}\in \Omega_s: c=1,\cdots, N^{S}\}$;
    \item Time domain samples $\{ t_\tau\in[0,T]: \tau=1,\cdots, N^{T}\}$,
\end{itemize}
where the interior samples and the subdomain samples are allowed to have some overlapped points. Then we consider the following empirical loss:
\begin{equation}\label{eq:emp_loss}
    \begin{split}
        L(P) = & \sum_{r=0,1} \frac{\lambda^{R,r}}{N^{T}N^{I}}\sum_{\tau=1}^{N^{T}}\sum_{a=1}^{N^{I}}\frac{1}{2}\left(\partial_t^r \LL u_\theta (x_a^{I},t_\tau)-f_\kappa(x_a^{I}) \partial_t^r R(x_a^{I},t_\tau)\right)^2 \\
        &+ \sum_{r=0,1}\sum_{|\alpha_r|\leq 2-r} \frac{\lambda^{I,r,\alpha_r}}{N^{I}}\sum_{a=1}^{N^{I}}\frac{1}{2}\left( \partial^{\alpha_r} \partial_t^r u_\theta(x_a^{I},0)-\partial^{\alpha_r} u_r(x_a^{I})\right)^2 
        \\
        & + \sum_{r=0,1,2} \frac{\lambda^{B,r}}{N^{T}N^{B}}\sum_{\tau=1}^{N^{T}}\sum_{b=1}^{N^{B}}\frac{1}{2}\left(\partial_t^r \partial_\nu  u_{\theta}(x_b^{B},t_\tau)-\partial_t^r q(x_b^{B},t_\tau)\right)^2\\
        &+\sum_{r=1,2}\frac{\lambda^{S,r}}{N^{T}N^{S}}\sum_{\tau=1}^{N^T}\sum_{c=1}^{N^{S}}\frac{1}{2}\left(\partial_t^{r} u_{\theta}(x_c^{S},t_\tau)-\psi_r(x_c^{S},t_\tau)\right)^2 ,
    \end{split}
\end{equation}
where we drop the superscript \(\epsilon\) for simplicity and add the hyperparameters for all types of loss. We may refer to \(L(P)\) \eqref{eq:emp_loss} as empirical loss, objective function, and training / total loss interchangeably.
The loss function contains four parts, where the first three parts are used to make sure that $u_\theta$ and $f_\kappa$ can satisfy the initial-boundary value problem \eqref{eq:IBVP} with additional regularization conditions, that is, the first part is for the wave equation, the second and the third parts are for the initial condition and the boundary condition, while the fourth part is for data fitting. 
We classify the loss terms into four components accordingly, namely the PDE residual, the initial conditions, the boundary conditions, and the data fitting terms:
\begin{equation}\label{E:types-loss}
\begin{aligned}
    \ell_{a,\tau}^{R,r}=& \sqrt{\frac{\lambda^{R,r}}{N^{T}N^{I}}}\left(\partial_t^r \LL u_\theta (x_a^{I},t_\tau)-f_\kappa(x_a^{I}) \partial_t^r R(x_a^{I},t_\tau)\right), \quad r=0,1;\\
    \ell_{a}^{I,r,\alpha_r}=&\sqrt{\frac{\lambda^{I,r,\alpha_r}}{N^{I}}}\left(\partial^{\alpha_r} \partial_t^r u_\theta(x_a^{I},0)-\partial^{\alpha_r} u_r(x_a^{I})\right), \quad r=0,1, |\alpha_0|\leq 2, |\alpha_1|\leq 1;\\
    \ell_{b,\tau}^{B,r}=&\sqrt{\frac{\lambda^{B,r}}{N^{T}N^{B}}}\left(\partial_t^r\partial_\nu  u_{\theta}(x_b^{B},t_\tau)-\partial_t^r q(x_b^{B},t_\tau)\right),\quad r=0,1,2;\\
    \ell_{c,\tau}^{S,r}=&\sqrt{\frac{\lambda^{S,r}}{N^{T}N^{S}}}\left(\partial_t^r u_{\theta}(x_c^{S},t_\tau)-\psi_r(x_c^{S},t_\tau)\right),\quad r=1,2.
\end{aligned}    
\end{equation}
Meanwhile, define the loss vectors 
\begin{equation}\label{E:types-loss_vec}
\begin{aligned}
    \ell^{R,r}=&\begin{pmatrix}
        \ell_{1,1}^{R,r} & \ell_{2,1}^{R,r} & \cdots & \ell_{N^{I},1}^{R,r} & \ell_{1,2}^{R,r} & \cdots & \ell_{N^{I},N^{T}}^{R,r}
    \end{pmatrix}^{\mathrm{T}}\in\R^{N^TN^I}, \quad r=0,1;\\
    \ell^{I,r,\alpha_r}=& \begin{pmatrix}
        \ell_{1}^{I,r,\alpha_r} & \ell_{2}^{I,r,\alpha_r} & \cdots & \ell_{N^{I}}^{I,r,\alpha_r}
    \end{pmatrix}^{\mathrm{T}}\in\R^{N^I},
    \quad r=0,1, |\alpha_0|\leq 2, |\alpha_1|\leq 1;\\
    \ell^{B,r}=&\begin{pmatrix}
        \ell_{1,1}^{B,r} & \ell_{2,1}^{B,r} & \cdots & \ell_{N^{B},1}^{B,r} & \ell_{1,2}^{B,r} & \cdots & \ell_{N^{B},N^{T}}^{B,r}
    \end{pmatrix}^{\mathrm{T}}\in\R^{N^TN^B},\quad r=0,1,2;\\
    \ell^{S,r} = & \begin{pmatrix}
        \ell_{1,1}^{S,r} & \ell_{2,1}^{S,r} & \cdots & \ell_{N^{S},1}^{S,r} & \ell_{1,2}^{S,r} & \cdots & \ell_{N^{S},N^{T}}^{S,r}
    \end{pmatrix}^{\mathrm{T}}\in\R^{N^TN^S},\quad r=1,2,
\end{aligned}    
\end{equation}
and the total loss vector 
\begin{equation}\label{E:total-loss_vec}
    \ell = \begin{pmatrix}
        (\ell^{R,r})^{\mathrm{T}} & (\ell^{I,r,\alpha_r})^{\mathrm{T}} & (\ell^{B,r})^{\mathrm{T}} & (\ell^{S,r})^{\mathrm{T}} 
    \end{pmatrix}^{\mathrm{T}}\in\R^N, 
\end{equation}
where we abuse the single index \(r\) for all kinds of loss for simplicity. Then, the length of the total loss vector is  
\begin{equation}\label{eq:def_N}
    N = 2N^TN^I + (d^2+5d+4)N^I/2 + 3N^TN^B + 2N^TN^S.
\end{equation}
Under these notations, the empirical loss \eqref{eq:emp_loss} can be restated as 
\begin{equation}\label{eq:emp_loss_vectors}
    L(P)=\frac{1}{2}\left(\sum_{r=0,1}\left\|\ell^{R,r}\right\|_2^2 + \sum_{r=0,1} \sum_{|\alpha_r|\leq 2-r} \left\|\ell^{I,r,\alpha_r}\right\|_2^2+\sum_{r=0,1,2}\left\|\ell^{B,r}\right\|_2^2+\sum_{r=1,2}\left\|\ell^{S,r}\right\|_2^2\right)=\frac{1}{2}\left\|\ell\right\|_2^2.
\end{equation}

\section{Convergence analysis} \label{S:convergence}
In this section, we rigorously prove that the empirical loss \(L(P)\) defined in \eqref{eq:emp_loss} converges to zero when the parameters of the networks in \eqref{E:networks} are trained by gradient descent, provided that the networks are sufficiently wide and the learning rate is sufficiently small.
We update the parameters of \(u_\theta\) and \(f_\kappa\) simultaneously at each iteration. Specifically, let \(k\) denote the iteration index and \(\eta\) the learning rate used for training the networks. Then, the parameters are updated via the formula 
\begin{equation}\label{E:training-step}
    P(k+1)=P(k)-\eta \nabla_{P}L(P(k)).
\end{equation}

\begin{remark} \label{R:simul-train}
    The neural network optimization solves a dual problem: the PDE solution and the source. This implies that simultaneous training of both networks is a prerequisite for the expected risk \(L^{\mathrm{exp}}(u_\theta,f_\kappa)\) to reach the optimal minimum. For instance, a sequential approach, training \(u_\theta(x,t)\) first followed by \(f_\kappa(x)\), can not make the expected risk approach zero. Because the PDE residual inherently depends on the temporal variable, a time-independent source term \(f_\kappa(x)\) updated post-hoc can not satisfy the structural constraints across all time slices simultaneously. Conversely, training \(f_\kappa(x)\) first and then \(u_\theta(x,t)\) is essentially meaningless, and the expected risk is an overdetermined constraint for the function \(u_\theta(x,t)\) once the source \(f_\kappa(x)\) is trained and fixed. In contrast, evaluating an alternating training strategy for these two networks remains a subject for future research.
\end{remark}

We adopt the following assumption on the initialization scheme and network activation.
\begin{assumption}\label{asum:activation}
    Let \(u_\theta\) and \(f_\kappa\) be the networks given by \eqref{E:networks}.
    \begin{itemize}
    \item[(i)] All the parameters of \(u_\theta\) and \(f_\kappa\) are initialized to i.i.d. standard Gaussian. That is,
    \begin{equation}\label{eq:init_parameter}
        \theta_i=(w_i^\theta,v_i^\theta,b_i^\theta,a_i^\theta)
    \sim \mathcal N(0,I_{d+3}),
    \quad
    \kappa_j=(w_j^\kappa,b_j^\kappa,a_j^\kappa)
    \sim \mathcal N(0,I_{d+2})
    \end{equation}
    are independent Gaussian vectors for \(i=1,\cdots,M_\theta\) and \(j=1,\cdots,M_\kappa\). 
    \item[(ii)] 
 
The activation function \(\sigma\), together with its derivatives up to a specified order, is locally Lipschitz continuous, with the corresponding Lipschitz constants bounded polynomially in the magnitude of the input variable.
Specifically, let $A(R)$ be the Lipschitz constant for $\sigma^{(k)}$ with \(0\leq k\leq 4\) on the interval $(-R,R)$ defined as 
    \begin{equation}\label{eq:def_AR}
        A(R)=\inf_{a}\left\{a>0
        \ \middle|\
\begin{aligned}
&\max_{0\le k\le 4}\left|\sigma^{(k)}(0)\right|\le a,\\
&\max_{0\le k\le 4}\left\{\left|\sigma^{(k)}(z_1)-\sigma^{(k)}(z_1)\right|\right\}\le a\left|z_1-z_2\right|,\\
&\forall~z_1,z_2\in(-R,R)\\
\end{aligned}
     \right\}.
    \end{equation}
    Then $A(R)$ increases with respect to $R$ and the polynomial growth implies that there exists some $s\ge 0$ such that 
    \begin{equation}\label{eq:AR_polynomial}
        A(R)=\mathcal{O}(R^{s}).
    \end{equation} 
    \end{itemize} 
\end{assumption}

\begin{remark}
    The assumption (i) is needed for the positivity of the infinite Gram matrix \cite{JinWu:2026DNTK}. The assumption (ii) is satisfied by the global Lipschitz functions such as softplus and hyperbolic tangent, and the RePU function. For instance, if $\sigma$ is RePU activation $\sigma(x)=\max\left\{x,0\right\}^{p}$ with $p\ge5$, then \[A(R)=\max\left\{pR^{p-1}, \frac{p!}{(p-2)!}R^{p-2}, \frac{p!}{(p-3)!}R^{p-3}, \frac{p!}{(p-4)!}R^{p-4},\frac{p!}{(p-5)!}R^{p-5}\right\}=\mathcal{O}(R^{p-1}).\]
    Note that the derivative order is required to be four, coinciding with the highest-order derivative appearing in \(\nabla_{P}\ell\) as shown in Appendix \ref{S-A:estimates}.
\end{remark}

The proofs in this section are provided in Appendix \ref{S-A:convergence}, which heavily on the estimates in Appendix \ref{S-A:estimates}. 

\subsection{The positivity of the infinite Gram matrix}

To illustrate the evolution and convergence of total loss, we consider the case where the parameters are updated by gradient flow, the continuous limit of equation \eqref{E:training-step}:
\begin{equation*}
\begin{aligned}
    \frac{d P}{dk} =& -\nabla_P L(P) = -\ell^{\mathrm{T}} \nabla_P\ell.
\end{aligned}
\end{equation*}
For the PDE residual term \(\ell^{R,r}_{a,\tau}\) with \(r\in\{0,1\}\) and \(a\in[N^I],\tau\in[N^T]\), by the chain rule we have 
\begin{align*}
	\frac{d \ell^{R,r}_{a,\tau}}{dk} = (\nabla_P \ell^{R,r}_{a,\tau}) \left(\frac{dP}{dk}\right)^{\mathrm{T}} = (\nabla_P \ell^{R,r}_{a,\tau}) (-\nabla_P L)^{\mathrm{T}} = - (\nabla_P \ell^{R,r}_{a,\tau}) (\nabla_P \ell)^{\mathrm{T}}  \ell.
\end{align*}
Similar equations hold for other types of losses in \eqref{E:types-loss_vec}. Combining all these equations together, we obtain the ODE system which describes the loss dynamics:
\begin{equation*}
    \frac{d \ell}{dk} = - (\nabla_P \ell) (\nabla_P \ell)^{\mathrm{T}}  \ell = -G \ell.
\end{equation*}
where \(G = \nabla_{P}\ell \left(\nabla_{P}\ell\right)^{\mathrm{T}}\in \R^{N\times N}\) is the joint Gram matrix with $\nabla_P\ell = [\nabla_\theta \ell ~~ \nabla_\kappa\ell] \in \R^{N\times |P|}$ that involves both networks. The Gram matrix \(G\) depends on many aspects, such as the sampling points and the networks, including the width, the activations, and the parameters. Therefore, the initial Gram matrix has a deep relation to the initialization of the parameters and then changes accordingly during the training dynamics. 

We prove that the infinite Gram matrix \(G^\infty := \E_{P}[G(P)]\) equals the limit in probability of the finite Gram matrix \(G\) as the width of the networks \(u_\theta\) and \(f_{\kappa}\) tend to infinity simultaneously, which in particular implies that the matrix \(G^\infty\) is deterministic and independent of the network width. 

\begin{lemma}\label{L:inf-Gram}
    When all the parameters are initialized to Gaussian and the width of the networks \(u_\theta\) and \(f_{\kappa}\) tend to infinity, the infinite Gram matrix \(G^\infty := \E_{P}[G(P)]\) corresponds to the limit in probability of the finite Gram matrix \(G(P)\), i.e., 
    \[ \lim_{M_{\theta},M_{\kappa}\to \infty} G(P) \overset{p}{\longrightarrow} G^\infty = \E_{P}[G(P)]. \]
    Moreover, if the \(\sigma\) is RePU or non-polynomially smooth, then the infinite Gram matrix \(G^\infty\) is positive definite.
\end{lemma}

\begin{remark}
    Here we require the widths of both networks to simultaneously tend to infinity in order to ensure the positivity, a condition that departs from the standard PINN setting, where only a single network is involved. This requirement aligns with the intuition that both networks must possess strong expressivity to drive the empirical risk to zero, since the two networks are coupled together in the same objective function and the problem is overdetermined for either network individually, as discussed in Remark \ref{R:simul-train}.
    Specifically, in the proof in Appendix \ref{subse:proof_inf_Gram}, we decompose \(G^{\infty}=G_\theta^{\infty}+G_\kappa^{\infty}\) as a sum of two positive semidefinite matrices arising from the two networks, respectively. Then, the vanishing of the inner product \(w^{\mathrm{T}}G^{\infty}w=0\) for a test vector \(w\) implies \(w^{\mathrm{T}}G_{\theta}^{\infty}w=w^{\mathrm{T}}G_{\kappa}^{\infty}w=0\). 
    We then show that the simultaneous vanishing of these two quadratic forms forces a zero vector \(w\). By contrast, neither \(w^{\mathrm T}G_{\theta}^{\infty}w=0\) nor \(w^{\mathrm T}G_{\kappa}^{\infty}w=0\) alone is sufficient to conclude that all components of \(w\) vanish within our argument. Therefore, the positive definiteness of \(G^{\infty}\) follows from the complementary contributions of \(G_{\theta}^{\infty}\) and \(G_{\kappa}^{\infty}\), which must be considered simultaneously.
\end{remark}

\subsection{Initialization}\label{subse:init}
Throughout this subsection, we assume that the initial parameters \(\theta_i(0)\) and \(\kappa_j(0)\), denoted simply by \(\theta_i\) and \(\kappa_j\), are i.i.d. Gaussians as in \eqref{eq:init_parameter}.
We first provide a uniform upper bound for \(\left\|\theta_i\right\|_2\) and \(\left\|\kappa_j\right\|_2\) with \(i\in[M_\theta]\) and \(j\in[M_\kappa]\), which grows as the square root of the logarithm of number of neurons. Then, we give the positivity of the initial Gram matrix and an upper bound of the initial loss in high probability sense.

\begin{lemma}\label{lem:init_P_bound}
   For any \(0<\delta<1\), with probability at least \(1-\delta\), the initial parameters satisfy 
    \[
    \sup_{i\in\left\{1,\cdots,M_\theta\right\}}\left\|\theta_i\right\|_2 \le \sqrt{2(d+3)\ln \left(\frac{4(d+3)M_{\theta}}{\delta}\right)},\quad \sup_{j\in\left\{1,\cdots,M_\kappa\right\}}\left\|\kappa_j\right\|_2 \le \sqrt{2(d+2)\ln \left(\frac{4(d+2)M_{\kappa}}{\delta}\right)}.
    \]
\end{lemma}

\begin{lemma}\label{L:Init-Gram} % Initial Gram matrices 
     There are positive constants $C_\theta$ and $C_\kappa$, for any $0<\delta<1$,
    % {\color{red} [for any \(\delta\) there exists OR there exists s.t. for any \(\delta\)]} 
    such that if \(M_\theta\ge C_\theta \frac{d^{4(s+5)}}{\lambda_{\min}^2} \ln^{2(s+5)}\left(\frac{N}{\delta}\right)\) and \(M_\kappa\ge C_\kappa \frac{d^{4(s+2)}}{\lambda_{\min}^2} \ln^{2(s+2)}\left(\frac{2N^TN^I}{\delta}\right)\), then with probability at least $1 - \delta$, the initial Gram matrix satisfies 
	\begin{gather*}
		\|G(0) - G^\infty\|_2 \leq \frac{\lambda_{\min}}{4}\quad
	 \Longrightarrow \quad \lambda_{\min}(G(0))\geq \frac{3}{4}\lambda_{\min}.
	\end{gather*}
\end{lemma}

\begin{lemma}\label{lem:init_L_bound}
With \(N\) given by \eqref{eq:def_N}, for any \(0<\delta<1\), with probability at least \(1-\delta\), the initial loss satisfies
\[
L(P(0))
\lesssim
d^{s+5}\ln\left(\frac{N}{\delta}\right)
+
\frac{d^{s+5}}{M_\theta}
\ln^{s+5}\left(\frac{N}{\delta}\right)
+
\frac{d^{s+2}}{M_\kappa}
\ln^{s+2}\left(\frac{N^I}{\delta}\right)
+1.
\]
Therefore, there exists a positive constant $C_0$ dependent on $\Omega$, $T$ and the PDE \eqref{eq:IBVP}, for any \(0<\delta<1\),
% {\color{red} [for any \(\delta\) there exists OR there exists s.t. for any \(\delta\)]}
if 
\[
M_{\theta}\ge d^{s+5}\ln^{s+5}\left(\frac{N}{\delta}\right),\quad M_{\kappa}\ge d^{s+2}\ln^{s+2}\left(\frac{N^{I}}{\delta}\right), 
\]  such that with probability at least $1-\delta$,  
\[
L(P(0))\le C_0d^{s+5}\ln\left(\frac{N}{\delta}\right)+C_0. %\quad {\color{red}\text{ It seems that } 1\leq \ln\left(\frac{N}{\delta}\right)}
\] 
\end{lemma}

\subsection{One step estimates}\label{subse:one_step}

In this subsection, we estimate the one-step change of the parameters and the loss under the update rule \eqref{E:training-step}, based on the positivity of the Gram matrix.
\begin{lemma}\label{lem:change_P_one_step}
    For a set of parameters $P=(\theta, \kappa)$, let $\bar{P}=P-\eta \nabla_{P}L(P)$ and 
    \[
    B_{\theta}\ge \max\left\{1,\sup_{i\in\left\{1,\cdots,M_{\theta}\right\}}\left\|\theta_i\right\|_2\right\},\quad B_{\kappa}\ge \max\left\{1,\sup_{j\in\{1,\cdots,M_{\kappa}\}}\left\|\kappa_j\right\|_2\right\}.
    \]
Then, there exists a constant $C_2$ dependent on $\Omega$ and $T$ such that 
\begin{align*}
    \sup_{i\in\{1,\cdots,M_{\theta}\}} \left\|\bar{\theta}_i-\theta_i\right\|_2\le&  \frac{C_2\eta d}{\sqrt{M_{\theta}}}\sqrt{L(P)} B_{\theta}^{s+5},\\
    \sup_{j\in\{1,\cdots,M_{\kappa}\}} \left\|\bar{\kappa}_j-\kappa_j\right\|_2\le&  \frac{C_2\eta}{\sqrt{M_{\kappa}}}\sqrt{L(P)} B_{\kappa}^{s+2}.
\end{align*}
\end{lemma}

\begin{lemma}\label{lem:change_L_one_step}
        Given a set of parameters $P=(\theta,\kappa)$, assume $\lambda_{\min}(G(P))>0$. Let $\bar{P}=P-\eta\nabla_{P}L(P)$ and $\delta\in(0,1)$. Suppose the two sets of parameters satisfy 
        \begin{gather*}
            \max_{i\in\{1,\cdots,M_\theta\}}\max\left\{\left\|\theta_i\right\|_2,\left\|\bar{\theta}_i\right\|_2\right\}\le B_{\theta} \asymp \sqrt{d\ln\left(\frac{dM_{\theta}}{\delta}\right)}, \\
            \max_{j\in\{1,\cdots,M_\kappa\}}\max\left\{\left\|\kappa_j\right\|_2,\left\|\bar{\kappa}_j\right\|_2\right\}\le B_\kappa \asymp \sqrt{d\ln\left(\frac{dM_{\kappa}}{\delta}\right)}.
        \end{gather*}
        If the network widths $M_{\theta}$, $M_{\kappa}$ are large enough such that  
        \begin{align*}
             M_\theta\ge & C_3 L(P)d
        ^4 B_{\theta}^{4s+18}\asymp L(P) d^{2s+13}\left(\ln \left(\frac{dM_{\theta}}{\delta}\right)\right)^{2s+9},\\
        M_{\kappa} \ge & C_3 L(P) B_{\kappa}^{4s+6}\asymp L(P)d^{2s+3}\left(\ln \left(\frac{d M_{\kappa}}{\delta}\right)\right)^{2s+3},
        \end{align*}
        and the learning late $\eta$ is small enough such that  
        \[
        \eta\le C_4 \frac{\lambda_{\min}(G(P))}{d^{4}B_{\theta}^{4s+18}+B_{\kappa}^{4s+6}}\asymp \frac{\lambda_{\min}(G(P))}{d^{2s+13}\left(\ln(dM_{\theta}/\delta)\right)^{2s+9}+d^{2s+3}(\ln(dM_{\kappa}/\delta))^{2s+3}},
        \]
        then, there exists a constant $C_3$ and $C_4$ dependent on $\Omega$ and $T$ such that 
        % {\color{red} [for any \(\delta\) there exists OR there exists s.t. for any \(\delta\)]}
        \[
        L(\bar{P})\le (1-\eta \lambda_{\min}(G(P))) L(P).
        \]
\end{lemma}
\begin{remark}
    The asymptotic bounds for the terms $B_{\theta}$ and $B_{\kappa}$ arise from the uniform bound of initial parameters in Lemma \ref{lem:init_P_bound}. Since these bounds grow polynomially in the logarithmic terms $\ln M_{\theta}$ and $\ln M_{\kappa}$, they are dominated by linear terms $M_{\theta}$ and $M_{\kappa}$ when the networks are sufficiently wide. We point out that the conclusion still holds if all asymptotic bounds in the lemma are omitted.
\end{remark}
Lemma \ref{lem:change_P_one_step} shows that the one-step change in the parameters can be controlled by the loss, while Lemma \ref{lem:change_L_one_step} shows that the loss continues to decrease as long as the smallest eigenvalue of the Gram matrix has a positive lower bound. 
The condition on \(\eta\) depends on both \(M_{\theta}\) and \(M_{\kappa}\). When one of the two network widths is strictly smaller than the other, the upper bound on \(\eta\) is effectively determined by the smaller width.

\subsection{Convergence}\label{subse:converge}

We have already proved the Gram matrix is positive definite at initialization with high probability in Lemma \ref{L:Init-Gram}. The smallest eigenvalue of the Gram matrix at each iteration admits the lower bound $\lambda_{\min}(G(k))\ge \lambda_{\min}(G(0))-\left\|G(k)-G(0)\right\|_F$. Therefore, the Gram matrix remains positive definite as long as it stays sufficiently close to its initial value in the Frobenius norm. The following lemma bounds the Frobenius distance between two Gram matrices in terms of the corresponding parameters.

\begin{lemma}\label{lem:G_F_norm_Lip}
    Let  $\bar{G}=\nabla_{P}\ell(\bar P)\left(\nabla_{P}\ell(\bar P)\right)^{\mathrm{T}}$ and  $G=\nabla_P\ell(P)\left(\nabla_{P}\ell(P)\right)^{\mathrm{T}}$ with two parameter $P=(\theta,\kappa)$, $\bar{P}=(\bar{\theta},\bar{\kappa})$ with $M_{\theta}=M_{\bar\theta}$ and $M_{\kappa}=M_{\bar{\kappa}} $. 
    Let 
     \[
    B_{\theta}\ge \max\left\{1,\sup_{i\in\left\{1,\cdots,M_{\theta}\right\}}\max\left\{\left\|\theta_i\right\|_2,\left\|\bar{\theta}_i\right\|_2\right\}\right\},\quad B_{\kappa}\ge \max\left\{1,\sup_{j\in\{1,\cdots,M_{\kappa}\}}\max\left\{\left\|\kappa_j\right\|_2,\left\|\bar{\kappa_j}\right\|_2\right\}\right\}.
    \]
    Then, there exists $C_1$ dependent on $\Omega$ and $T$ such that 
    \begin{equation*}
        \begin{split}
            \left\|\bar{G}-G\right\|_{F}^2\le  & \frac{C_1 d^2}{M_{\theta}}B_{\theta}^{2(2s+9)}\left\|\theta-\bar{\theta}\right\|_2^2+\frac{C_1}{M_{\kappa}}B_{\kappa}^{2(2s+3)}\left\|\kappa-\bar{\kappa}\right\|_2^2.
        \end{split}
    \end{equation*}
    
\end{lemma}

With high probability, Lemma \ref{L:Init-Gram} guarantees that the Gram matrix is positive definite when the two neural networks are sufficiently wide, while Lemma \ref{lem:init_P_bound} and Lemma \ref{lem:init_L_bound} provide bounds on the parameters and the empirical risk at the beginning. Lemma \ref{lem:change_P_one_step} shows that the parameters change only slightly in a single iteration, with the magnitude of the change controlled by the empirical risk. Lemma \ref{lem:change_L_one_step} establishes a one-step descent estimate, showing that the decrease in the empirical risk is proportional to its value at last iteration, provided the parameters remain bounded and the networks are sufficiently wide. These estimates motivate an inductive argument that simultaneously controls the parameter displacement, preserves the positive definiteness of the Gram matrix, and ensures the decay of the empirical risk. The following theorem formalizes this argument and establishes the convergence of the empirical risk under gradient descent, with high probability over initialization, when the networks are sufficiently wide and the constant step size is sufficiently small.

\begin{theorem}\label{thm:global_convergence}
Suppose that Assumption \ref{asum:activation} holds and the parameters are updated by \eqref{E:training-step}. Further assume that the activation \(\sigma\) is RePU or non-polynomially smooth, then \( \lambda_\infty:=\lambda_{\min}(G^\infty)>0\) by Lemma \ref{L:inf-Gram}. Let \(\lambda :=\frac{3}{8}\lambda_\infty\) and \(\delta\in(0,1/3)\). 
Define 
\begin{gather*}
B_\theta:=
2\sqrt{
2(d+3)
\ln\left(
\frac{4(d+3)M_\theta}{\delta}
\right)
}, \\
B_\kappa
:=
2\sqrt{
2(d+2)
\ln\left(
\frac{4(d+2)M_\kappa}{\delta}
\right)
}, \\
L_0
:=
C_0d^{s+5}
\ln\left(\frac{N}{\delta}\right)
+
C_0.
\end{gather*}
Suppose the nework widths satisfy 
\begin{align*}
M_\theta
\ge
\max\Biggl\{&
\frac{9C_\theta d^{4(s+5)}}{64\lambda^2}
\ln^{2(s+5)}
\left(\frac{N}{\delta}\right),\;
d^{s+5}
\ln^{s+5}
\left(\frac{N}{\delta}\right),
\\
&
\frac{8C_1C_2^2d^4 B_{\theta}^{6s+28} L_0}{\lambda^4},\;
\frac{
16C_2^2d^2B_\theta^{2s+8}L_0
}{\lambda^2},\;
C_3L_0d^4B_\theta^{4s+18}
\Biggr\},
\end{align*}
\begin{align*}
M_\kappa
\ge
\max\Biggl\{&
\frac{9C_\kappa d^{4(s+2)}}{64\lambda^2}
\ln^{2(s+2)}
\left(
\frac{2N^TN^I}{\delta}
\right),\;
d^{s+2}
\ln^{s+2}
\left(
\frac{N^I}{\delta}
\right),
\\
&
\frac{8C_1C_2^2 B_{\kappa}^{6s+10}L_0}{\lambda^4},\;
\frac{
16C_2^2B_\kappa^{2s+2}L_0
}{\lambda^2},\;
C_3L_0B_\kappa^{4s+6}
\Biggr\},
\end{align*}
and the learning satisfies 
\[
0<\eta
\le
\min\left\{
\frac{1}{\lambda},
\frac{C_4 \lambda}{d^4 B_{\theta}^{4s+18}+B_{\kappa}^{4s+6}}
\right\}, 
\]
where \(C_0,C_\theta,C_\kappa,C_1,C_2,C_3\), and
\(C_4\) are positive constants independent of
\(M_\theta\), \(M_\kappa\), \(d\), and $\delta$
% {\color{red} [\(C\) independent of \(\delta\)?]} 
appearing
in Lemmas \ref{lem:init_L_bound}, \ref{L:Init-Gram}, \ref{lem:G_F_norm_Lip},  
\ref{lem:change_P_one_step},
and \ref{lem:change_L_one_step}. 
Then, with probability at least \(1-3\delta\), the following
statements hold simultaneously for every \(k\ge0\):
\begin{enumerate}[label=(\alph*)]
    \item
    \(
    \max_{1\le i\le M_\theta}
    \|\theta_i(k)\|_2
    \le B_\theta,~
    \max_{1\le j\le M_\kappa}
    \|\kappa_j(k)\|_2
    \le B_\kappa;
    \)\vspace{0.5em}

    \item
    \(
    \lambda_{\min}(G(k))
    \ge \lambda;
    \)\vspace{0.5em}

    \item
    \(
    L(P(k))
    \le
    (1-\eta\lambda)^kL(P(0))
    \le
    (1-\eta\lambda)^kL_0
    \le
    e^{-\eta\lambda k}L_0.
    \)
\end{enumerate}
\end{theorem}

\section{Numerical experiments} \label{S:numeric}

In the numerical experiments, we assume the measurement of the initial and boundary conditions are exact without noise, while the internal observation contains a time-independent Gaussian noise proportional to the amplitude of the true data. Specifically, let \(u_{\mathrm{tr}}(x,t)\) be the true solution of the PDE \eqref{eq:IBVP} given the accurate source \(f_{\mathrm{tr}}(x)\) and initial-boundary conditions. Then, the observed data are given by 
\begin{equation*}
    \psi_r^\epsilon(x,t) = \partial_t^r u_{\mathrm{tr}}(x,t) + \epsilon_r \NN(0,I_d), \quad r=1,2 \text{ and } (x,t)\in \Omega_s\times (0,T).
\end{equation*}
with the noise level given by 
\begin{equation*}
    \epsilon_r = \epsilon \max_{\ol{\Omega}\times T} \left| \partial_t^r u_{\mathrm{tr}} \right|,\quad r=1,2 \text{ and }\epsilon\in [0,1].
\end{equation*}
We consider two-dimensional case and take \(\Omega=(0,1)^2\) while \(\Omega_s\) the subdomain after removing a rectangle from \(\Omega\). We investigate the influence of network width, noise level, and the shape of measurement domain \(\Omega_s\) on source reconstruction. We also investigate the impact of the regularization terms for source inversion. In the numerical experiments, we use the following example for illustration: true source \(f(x)=\cos(\pi x_1)+\cos(\pi x_2)\) and the true solution \(u(x,t)=e^t(\cos(\pi x_1)+\cos(\pi x_2))\) with the coefficients \(p(x)=\cos(\pi x_1)+\cos(\pi x_2)\) and \(R(x,t)=e^t(1+\pi^2 - \cos(\pi x_1)-\cos(\pi x_2))\) for \(x\in(0,1)^2\) and \(t\in[0,1]\). Then the initial conditions are given by \(u_0(x)=u_1(x)=\cos(\pi x_1)+\cos(\pi x_2)\) while the boundary condition \(q(x)\) are zero. The data points used for training are uniformly randomly sampled from the corresponding domain. Moreover, the observation data \(X^S\) are contained in the interior data \(X^I\), which means that we first sample \(N^S\) points from \(\Omega_s\) and then another \(N^I-N^S\) points from \(\Omega \setminus\Omega_s\), so that \(X^I\) are the disjoint union are the two set of points. The numbers of sampling points are \(N^I=60, N^B=60\) and \(N^T=20\) respectively, with \(N^S\) chosen such that \(N^S/N^I\) equals to the ratio between areas of \(\Omega_s\) and \(\Omega\). Thus the total number of points is \((N^I+N^B)\times N^T=2400\). The hyperparameters in the empirical loss \eqref{eq:emp_loss} are chosen as follows: \(\lambda^{R,0,I} = \lambda^{I,0,\alpha} = \lambda^{I,1,\beta} = 30\) for \(|\alpha|\leq 2\) and \(|\beta|\leq 1\), \(\lambda^{S,1} = \lambda^{S,2} = 5\) and \(\lambda^{R,0} = \lambda^{R,1} = \lambda^{B,0} = \lambda^{B,1} = 1\). In this strategy, we assign much larger weights to the initial loss terms to maintain accuracy at the beginning of training, as any early error tends to accumulate over time. In addition, we scale up the data‑fitting loss coefficients, since these terms are the sole carriers of the true solution information.

\begin{example}\label{Exm:gd-adam}
    In this example, we investigate the impact of network widths to the training loss and relative \(L^2\)-error given by \(\|\hat{f}-f\|_{L^2}/\|f\|_{L^2}\) for the predicted and true source. We consider the following width pairs of source network \(f_\kappa\) and solution network \(u_\theta\): \((M_f, M_u) = (500,2000), (700,3000), (1000,4000)\) with \(\Omega_s = \Omega\setminus[0.2,0.8]^2 ~ (N^S = 36) \) and the noise level 0.01. We use the vanilla gradient descent with the learning rate \(0.0008\) and total epochs \(300k\) to train the networks. The curves of loss and relative \(L^2\)-error versus epoch are give in Figure \ref{F:gd-loss-l2err} and the images of source reconstruction are given in Figure \ref{F:source}. Figure \ref{F:gd-loss-l2err} reveals the following main observations. First, the training loss decreases linearly with time at nearly the same rate across all width pairs. This is partially consistent with our theory, in which the decay rate is independent of network width (Theorem \ref{thm:global_convergence}). This further suggests that reasonably large widths drive the model into the lazy training regime. Second, we find no evident relationship, neither between width and final relative \(L^2\) error, nor between final training loss and relative \(L^2\) error, indicating that the inverse problem training involves intricate mechanisms beyond simple loss–error correspondence.
    The final relative \(L^2\)-error results shown in the first line of Table \ref{Tab:final l2err} indicates that even in this simple setting, the neural solver with a properly designed risk can reach the accuracy closed to noise level. Figure \ref{F:source}, particularly the third column, reveals that although the learning effect varies across different width pairs, the initial patterns captured by the network stay unchanged regardless of the width configuration. This aligns with the well‑known spectral bias phenomenon that neural networks preferentially learn low‑frequency components before high‑frequency ones \cite{Chai2024:overcoming,Seroussi:2024}.
\begin{figure}[h]
    \centering
    \begin{subfigure}{0.48\textwidth}
        \centering
        \includegraphics[width=0.9\linewidth]{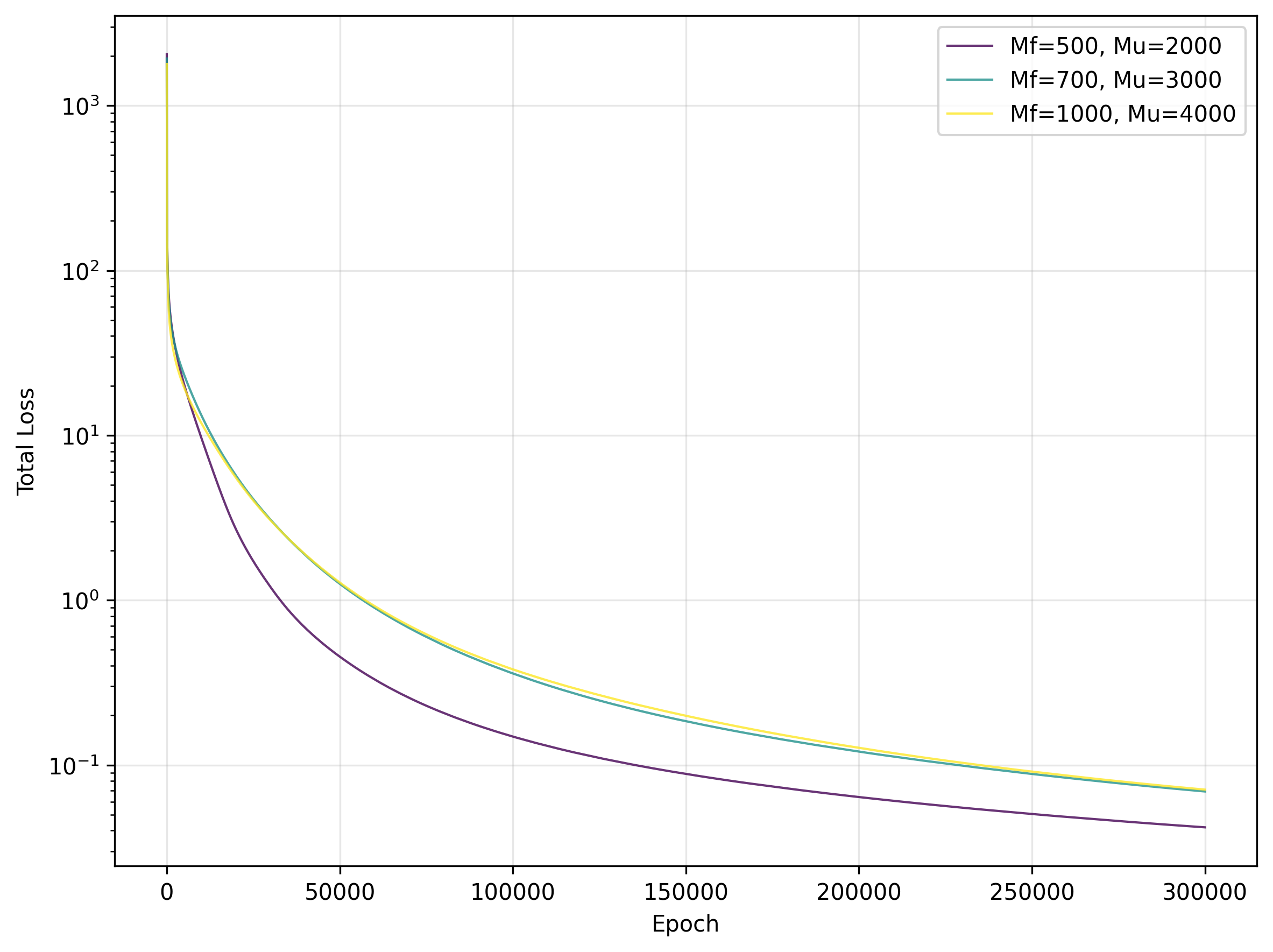}
        \caption{Loss comparison (GD)}
    \end{subfigure}
    \hfill
    \begin{subfigure}{0.48\textwidth}
        \centering
        \includegraphics[width=0.9\linewidth]{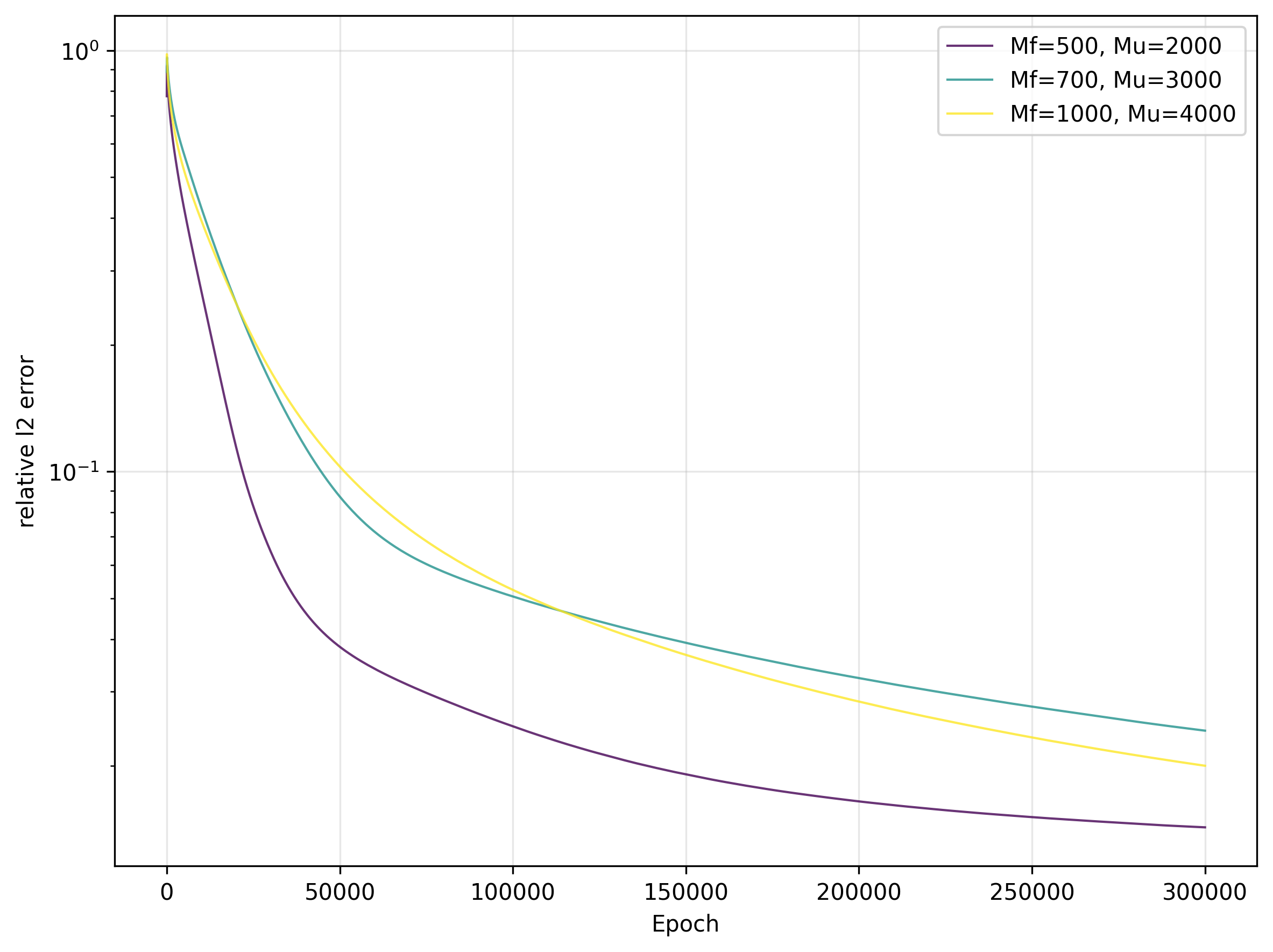}
        \caption{\(L^2\)-error comparison (GD)}
    \end{subfigure}

    \caption{The loss (left) and relative \(L^2\)-error (right) versus epoch for different network width pairs trained by vanilla gradient descent with \(\Omega_s = \Omega\setminus[0.2,0.8]^2 ~ (N^S = 36)\) and noise level 0.01.}
    \label{F:gd-loss-l2err}
\end{figure}

\begin{figure}[h]
    \centering
    \begin{subfigure}{0.95\textwidth}
        \centering
        \includegraphics[width=0.9\linewidth]{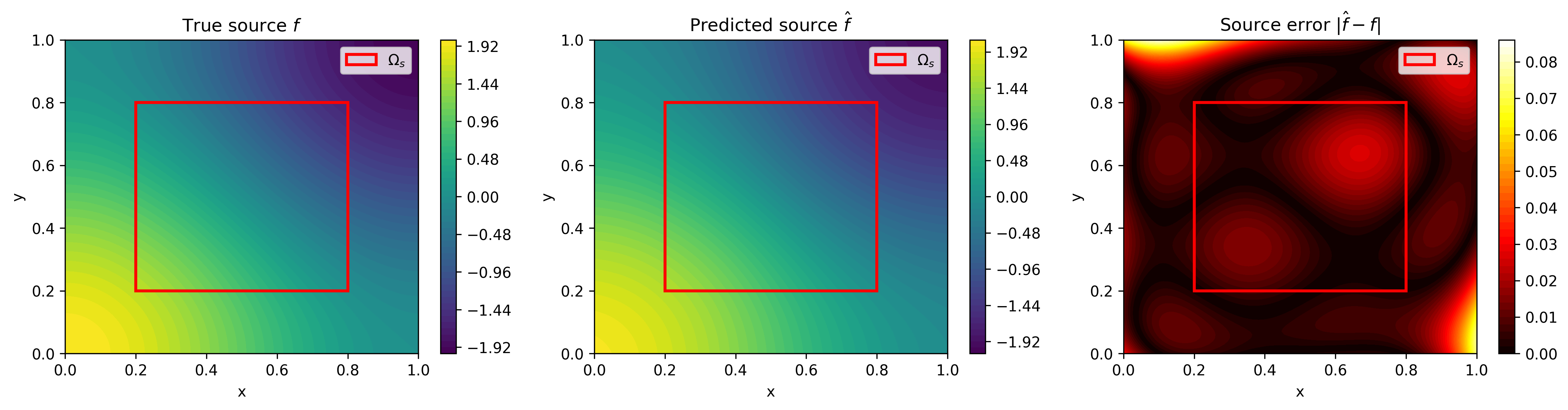}
    \end{subfigure}

    \begin{subfigure}{0.95\textwidth}
        \centering
        \includegraphics[width=0.9\linewidth]{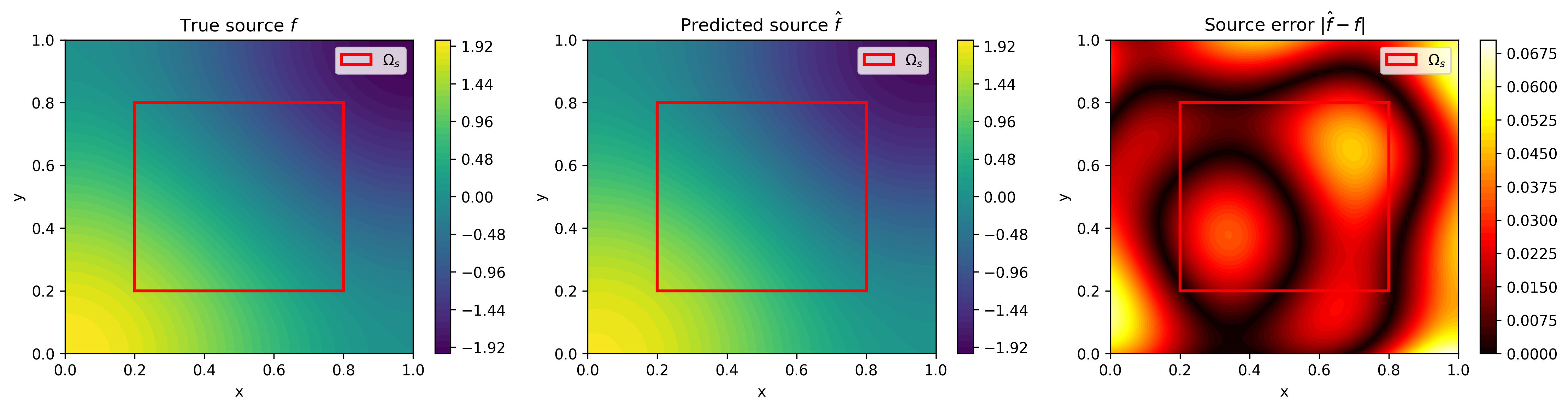}
    \end{subfigure}

    \begin{subfigure}{0.95\textwidth}
        \centering
        \includegraphics[width=0.9\linewidth]{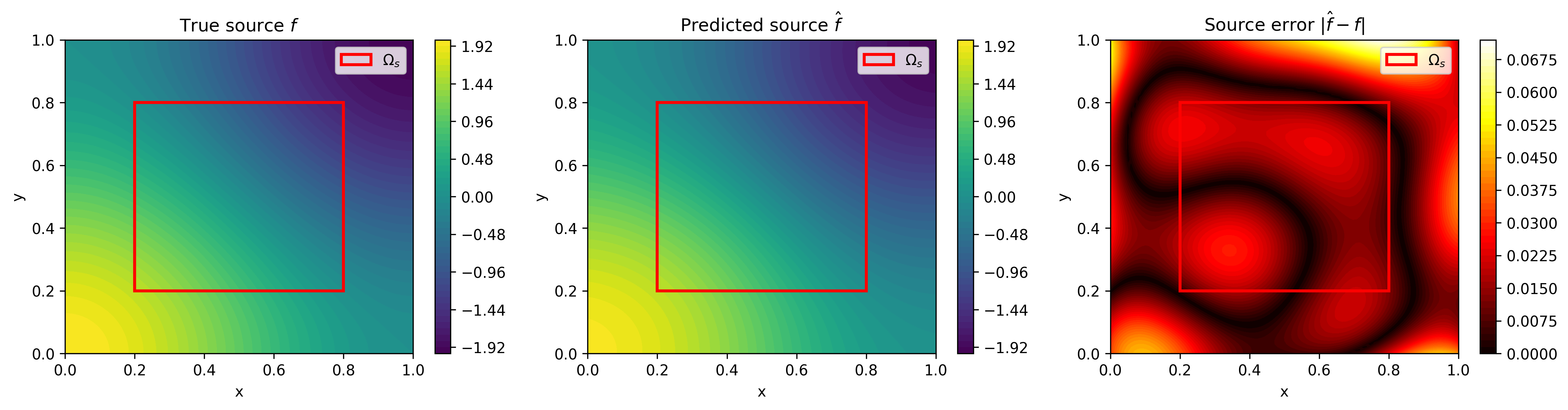}
    \end{subfigure}

    \caption{The images of source reconstruction for different network width pairs, with \((M_f, M_u) = (500,2000), (700,3000), (1000,4000)\) in the first, second and third line respectively, trained by vanilla gradient descent with \(\Omega_s = \Omega\setminus[0.2,0.8]^2 ~ (N^S = 36)\) and noise level 0.01.}
    \label{F:source}
\end{figure}

We also present the numerical results under the same settings for Adam optimizer with the learning rate \(0.001\) and total epochs \(30k\) as a benchmark. The curves of loss and relative \(L^2\)-error versus epoch are shown in Figure \ref{F:adam-loss-l2err}, while the final relative \(L^2\)-error are listed in the second line of Table \ref{Tab:final l2err}, where we observe lower final loss for larger width pairs. In comparison with GD, Adam achieves lower final losses and also offers a marked speedup in convergence, though it introduces slight fluctuations in the \(L^2\)-error throughout the training process.

\begin{figure}[h]
    \centering
    \begin{subfigure}{0.48\textwidth}
        \centering
        \includegraphics[width=0.9\linewidth]{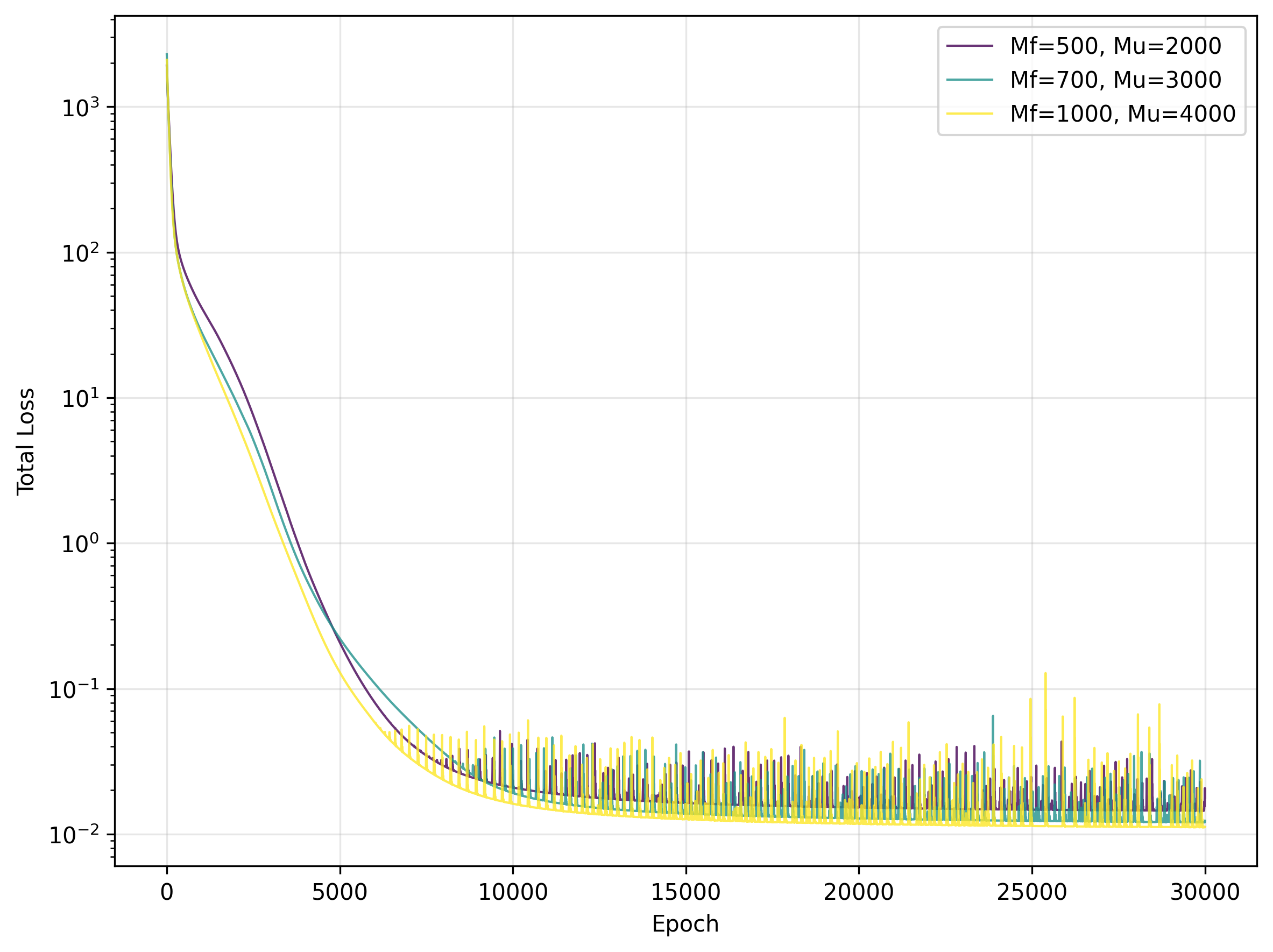}
        \caption{Loss comparison (Adam)}
    \end{subfigure}
    \hfill
    \begin{subfigure}{0.48\textwidth}
        \centering
        \includegraphics[width=0.9\linewidth]{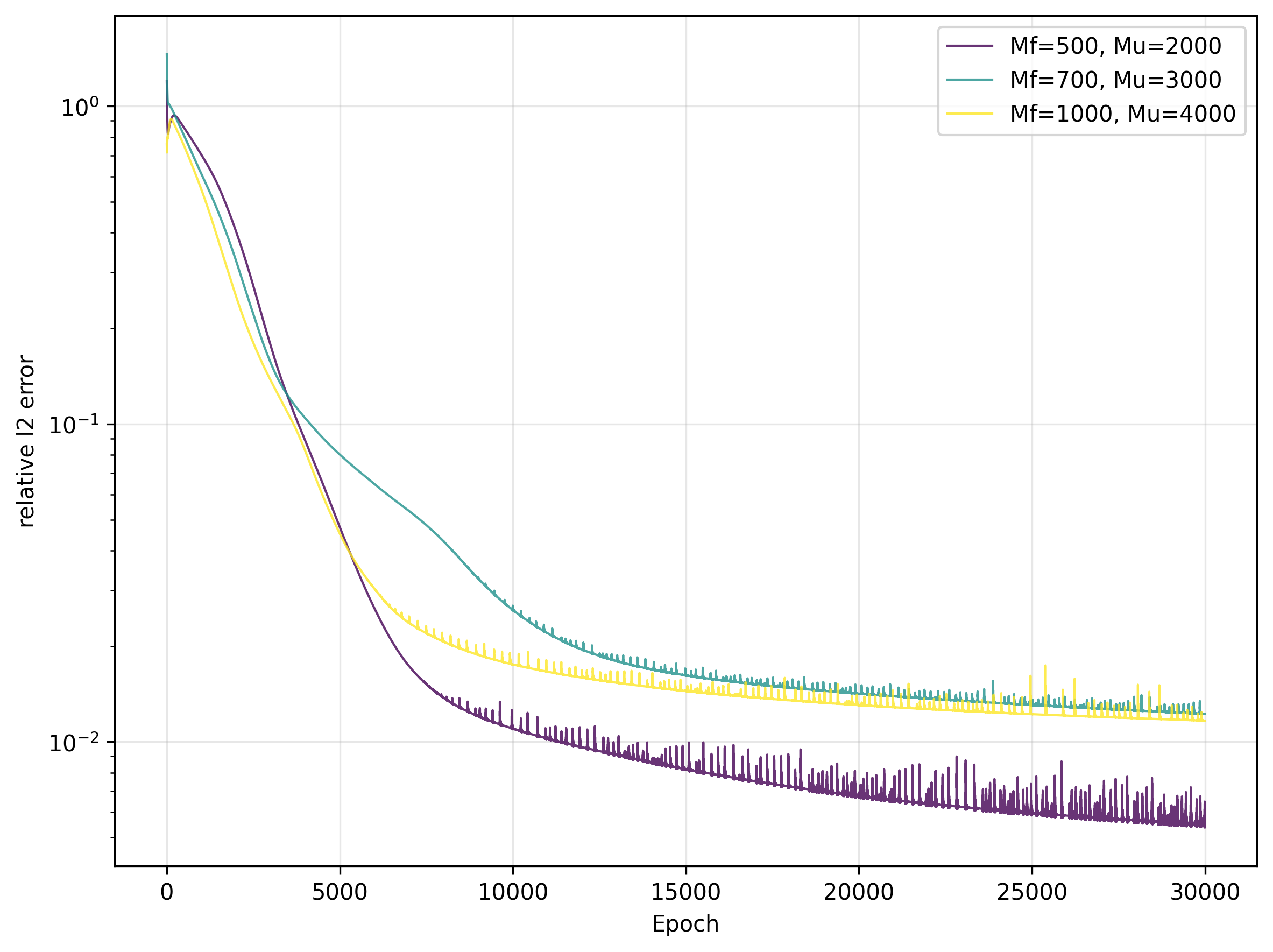}
        \caption{\(L^2\)-error comparison (Adam)}
    \end{subfigure}

    \caption{The loss (left) and relative \(L^2\)-error (right) versus epoch for different network width pairs trained by Adam with \(\Omega_s = \Omega\setminus[0.2,0.8]^2 ~ (N^S = 36)\) and noise level 0.01.}
    \label{F:adam-loss-l2err}
\end{figure}
    
\end{example}

\begin{example}
    In this example, we examine the effect of the regularization terms added to the expected risk \(L^{\mathrm{exp}}\) \eqref{eq:exp_loss} on the numerical results. Specifically, we use Adam optimizer with the learning rate \(0.001\) and total epochs \(30k\) under the same settings as in Example \ref{Exm:gd-adam}, except that the empirical risk is replaced by the discretization of the following expected risk \(L^{\mathrm{exp}}_{\mathrm{nr}}\) with no regularization: 
\begin{equation}\label{eq:exp_loss-nr}
\begin{aligned}
    L^{\mathrm{exp}}_{\mathrm{nr}}(u_\theta,f_\kappa) 
    =& \left\| \LL u_\theta(x,t) - f_\kappa(x)R(x,t) \right\|_{L^2(\Omega\times (0,T))}^2  \\
    & + \left\|u_\theta(x,0)-u_0^\epsilon(x)\right\|_{L^2(\Omega)}^2 
        + \left\|\partial_t u_\theta(x,0)-u_1^\epsilon(x)\right\|_{L^2(\Omega)}^2  \\
    & + \left\|\partial_\nu u_\theta(x,t) - q^\epsilon(x,t)\right\|_{L^2(\partial\Omega\times (0,T))}^2 \\
    & + \left\| \partial_t u_\theta(x,t) - \psi_1^\epsilon(x,t) \right\|_{L^2(\Omega_s\times (0,T))}^2 
        + \left\| \partial_t^2 u_\theta(x,t) - \psi_2^\epsilon(x,t) \right\|_{L^2(\Omega_s\times (0,T))}^2, 
\end{aligned}
\end{equation}
where we discard the time derivative with respect to PDE residual and boundary condition, and also change the Sobolev norm of the initial conditions to \(L_2\)-norm in \(L^{\mathrm{exp}}_{\mathrm{nr}}\) compared to \(L^{\mathrm{exp}}\). Figure \ref{F:nr-loss-l2err} displays the evolution of the loss and relative \(L^2\)-error over epochs, and the final relative \(L^2\)-errors are reported in the third row of Table \ref{Tab:final l2err}. Compared with the GD (Figure \ref{F:gd-loss-l2err}) and Adam cases (Figure \ref{F:adam-loss-l2err}), the no regularization setting yields the lowest training loss for all width pair configurations. However, it also produces the highest final relative \(L^2\)-errors as seen in Table \ref{Tab:final l2err}, except \((M_f, M_u) = (700,3000)\) in GD case. This contrast suggests that, despite the expressive power of neural networks, regularization plays a critical role in achieving accurate source inversion.

\begin{figure}[h]
    \centering
    \begin{subfigure}{0.48\textwidth}
        \centering
        \includegraphics[width=0.9\linewidth]{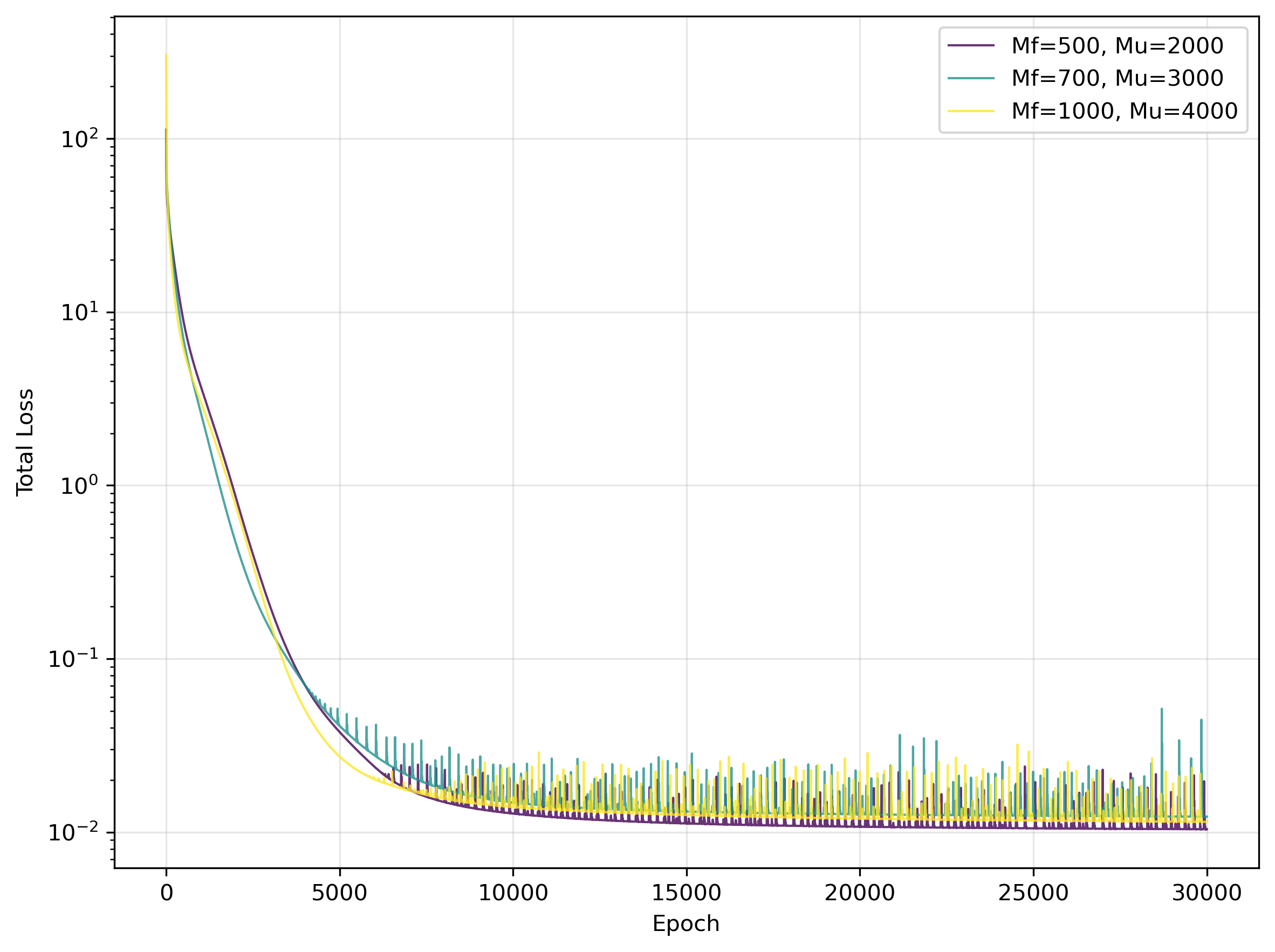}
        \caption{Loss comparison (Adam with no regularization)}
    \end{subfigure}
    \hfill
    \begin{subfigure}{0.48\textwidth}
        \centering
        \includegraphics[width=0.9\linewidth]{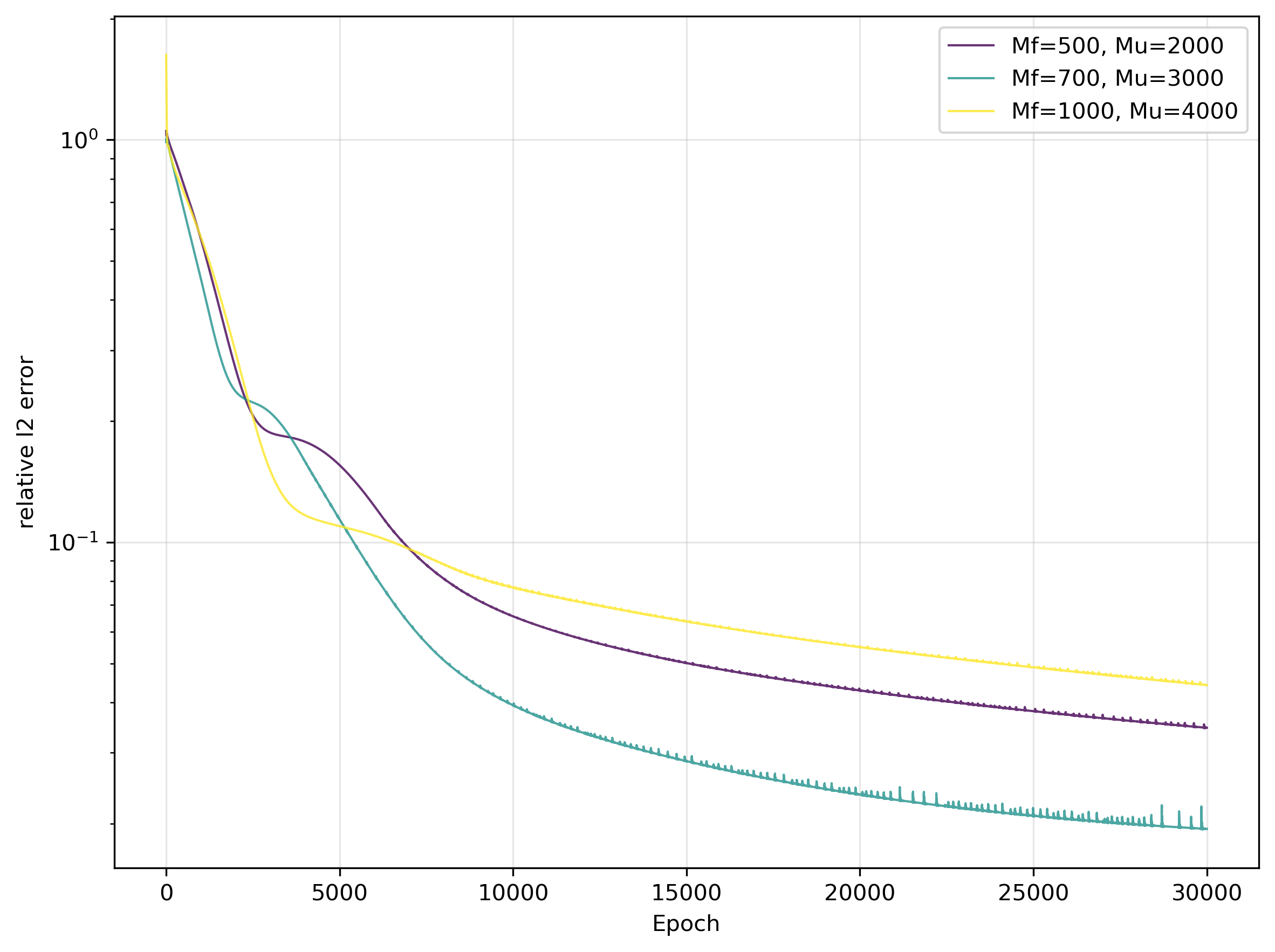}
        \caption{\(L^2\)-error comparison (Adam with no regularization)}
    \end{subfigure}

    \caption{The loss (left) and relative \(L^2\)-error (right) versus epoch for different network width pairs trained by Adam with \(\Omega_s = \Omega\setminus[0.2,0.8]^2 ~ (N^S = 36)\) and noise level 0.01, without regularization terms.}
    \label{F:nr-loss-l2err}
\end{figure}

\end{example}

\begin{table}[h]

\centering
\caption{The final relative \(L^2\)-error for source reconstruction  with \(\Omega_s = \Omega\setminus[0.2,0.8]^2 ~ (N^S = 36)\) and noise level 0.01. First line: GD optimizer with the learning rate \(0.0008\) and total epochs \(300k\) with regularization terms. Second line: Adam optimizer with the learning rate \(0.001\) and total epochs \(30k\) with regularization terms. Third line: Adam optimizer with the learning rate \(0.001\) and total epochs \(30k\) without regularization terms.}

\begin{tabular}{cccc}
\toprule
 $(M_f,M_u)$   & $(500, 2000)$                  & $(700,3000)$                  & $(1000, 4000)$         \\ 
\midrule
GD (wr)   & $1.43\%$ & $2.42\%$ & $2.00\%$ \\
Adam (wr)  & $1.78\%$ & $1.24\%$ & $1.12\%$ \\
Adam (nr) & $3.46\%$ & $1.94\%$ & $4.42\%$ \\ 
\bottomrule
\end{tabular}
\label{Tab:final l2err}
\end{table}

\begin{example}
    In this example, we study the role of the noise level and the measurement domain \(\Omega_s\) in the effect of source inversion. We choose the width pair as \((M_f, M_u) = (1000,4000)\) and use Adam optimizer with the learning rate \(0.001\) and total epochs \(30k\) to accelerate the training process. We consider the cases with noise level \(\epsilon = 0.0, 0.01, 0.05, 0.1\) and the excluded square \(\Omega\setminus\Omega_s = [0.2,0.8]\times[0.2,0.8], [0.1,0.9]\times[0.1,0.9], [0.0,0.6]\times[0.0,0.6]\) with \(N^S = 36, 12, 36\) respectively. The (final loss, final relative \(L^2\) error) pairs are listed in the Table \ref{Tab:adam-misce}. 
    Two main trends can be discerned from the table. First, when \(\Omega_s\) is fixed, the final loss increases with the noise level. This is because the random noise is generally incompatible with the differential operators, which tends to elevate the loss. Second, when the noise level is fixed, the final relative \(L^2\)-error increases from left to right. This suggests that the inversion outcome depends on both the area of \(\Omega_s\) and the position of the ground truth's dominant features relative to \(\Omega_s\). For example, \(\Omega_s\) in the third column covers a larger portion of the domain than in the second column but leads to a higher \(L^2\)-error, while both worse than the outcomes in the first column. There is no clear relationship between the training loss or noise level and the \(L^2\)-error, possibly attributable to the regularization terms. Broadly speaking, however, the \(L^2\)-error tends to increase with the noise level. Furthermore, when the measurement domain \(\Omega_s\) is fixed, the final loss increases up to a certain magnitude while the final relative error changes only slightly. This further highlights the importance of regularization in overcoming the data noise.

\begin{table}[h]
\centering
\caption{The (final loss, final relative \(L^2\) error) pairs with \((M_f, M_u) = (1000,4000)\), trained by Adam with the learning rate \(0.001\) and total epochs \(30k\) with regularization terms. }
\begin{tabular}{cccc}
\toprule
 $\Omega\setminus\Omega_s$   & $[0.2,0.8]\times[0.2,0.8]$  & $[0.1,0.9]\times[0.1,0.9]$                  & $[0.0,0.6]\times[0.0,0.6]$         \\ 
\midrule
\(\epsilon = 0.0\)   & $(1.48\text{e-3},~0.84\%)$ & $(2.64\text{e-3},~0.97\%)$ & $(1.02\text{e-3},~2.90\%)$ \\
\(\epsilon = 0.01\)   & $(1.35\text{e-2},~1.72\%)$ & $(1.32\text{e-2},~2.16\%)$ & $(1.23\text{e-2},~2.51\%)$ \\
\(\epsilon = 0.05\)   & $(3.40\text{e-1},~0.97\%)$ & $(2.66\text{e-1},~2.10\%)$ & $(1.10\text{e-1},~4.39\%)$ \\
\(\epsilon = 0.1\)   & $(1.00\text{e-0},~1.43\%)$ & $(1.17\text{e0},~4.42\%)$ & $(1.29\text{e0},~4.48\%)$ \\
\bottomrule
\end{tabular}

\label{Tab:adam-misce}
\end{table}

\end{example}

\section{Conclusion and future work}\label{se:conclusion_future}

In this work, we consider an inverse source problem for the wave equation with prescribed non-homogeneous initial conditions and Neumann boundary conditions. We reconstruct the unknown source using neural networks from observations collected on a subdomain. Specifically, we employ two neural networks to represent the source term and the wave field, respectively, and design a regularized loss function to mitigate the ill-posedness of the inverse problem. Moreover, we prove that, with high probability, the empirical risk converges to zero under gradient descent if the neural networks are sufficiently wide and the step size is appropriately chosen. Numerical experiments further demonstrate the effectiveness of the proposed loss function.

The discrepancy between the empirical and expected loss is commonly referred to as the generalization gap. A standard approach to controlling this gap is to bound the complexity of the hypothesis class using measures such as the VC dimension \cite{vcd} and Rademacher complexity \cite{BartlettMendelson2002}. Many existing generalization bounds for neural networks depend explicitly on the network width. Width-independent bounds often require additional norm control, for instance through Barron-type norms. However, it is unclear whether such norms can be controlled uniformly in the network width within the NTK-based framework adopted in this work. Bounds involving more refined data-dependent quantities \cite{AroraEta2019} provide another possible route, although their applicability may rely on assumptions on the the data that are difficult to verify in the present setting. Establishing a generalization bound compatible with the overparameterized regime considered here is therefore beyond the scope of this work and is left for future investigation.

\section*{Use of Generative-AI Tools Declaration}

The authors used ChatGPT (OpenAI) to assist with
English-language editing and the drafting of literature
summaries in the Introduction. The authors checked the
cited sources and reviewed and revised all AI-assisted
text. The authors take full responsibility for the
content of the manuscript.

\bibliographystyle{abbrv}
\bibliography{reference}

@incollection {ImanuvilovYammamoto2001,
    AUTHOR = {Imanuvilov, Oleg Yu. and Yamamoto, Masahiro},
     TITLE = {Global {L}ipschitz stability in an inverse hyperbolic problem
              by interior observations},
      NOTE = {Special issue to celebrate Pierre Sabatier's 65th birthday
              (Montpellier, 2000)},
   JOURNAL = {Inverse Problems},
  FJOURNAL = {Inverse Problems. An International Journal on the Theory and
              Practice of Inverse Problems, Inverse Methods and Computerized
              Inversion of Data},
    VOLUME = {17},
      YEAR = {2001},
    NUMBER = {4},
     PAGES = {717--728},
}

@article{Kuchibhotla2022,
    author = {Kuchibhotla, Arun Kumar and Chakrabortty, Abhishek},
    title = {Moving beyond sub-{G}aussianity in high-dimensional statistics: applications in covariance estimation and linear regression},
    journal = {Inf. Inference},
    volume = {11},
    number = {4},
    pages = {1389-1456},
    year = {2022},
}

@inproceedings{xu2026fast,
  title={Fast Convergence of Natural Gradient Descent for Over-parameterized Physics-Informed Neural Networks},
  author={Xu, Xianliang and Kong, Wang and Mao, Jiaheng and Huang, Zhongyi and Li, Ye},
  booktitle={International Conference on Learning Representations},
  volume={2026},
  pages={56790--56834},
  year={2026}
}

@InProceedings{Gao2023,
  title = 	 {Gradient Descent Finds the Global Optima of Two-Layer Physics-Informed Neural Networks},
  author =       {Gao, Yihang and Gu, Yiqi and Ng, Michael},
  booktitle = 	 {Proceedings of the 40th International Conference on Machine Learning},
  pages = 	 {10676--10707},
  year = 	 {2023},
  volume = 	 {202},
}

@misc{Xu2024,
      title={Convergence of Implicit Gradient Descent for Training Two-Layer Physics-Informed Neural Networks}, 
      author={Xianliang Xu and Ting Du and Wang Kong and Ye Li and Zhongyi Huang},
      howpublished = {Preprint, arXiv:2407.02827},
      year={2024},
}

@article{Zhang2023, 
title={Solving an inverse source problem by deep neural network method with convergence and error analysis}, 
volume={39},
number={7}, 
journal={Inverse Problems},
author={Zhang, Hui and Liu, Jijun}, 
year={2023}, 
pages={075013}
}

@article{Vladimirova2020,
  title={Sub-{W}eibull distributions: Generalizing sub-{G}aussian and sub-Exponential properties to heavier tailed distributions},
  author={Vladimirova, Mariia and Girard, St{\'e}phane and Nguyen, Hien and Arbel, Julyan},
  journal={Stat},
  volume={9},
  number={1},
  pages={e318},
  year={2020},
  publisher={Wiley Online Library}
}

@misc{Rigollet2023,
  title={High-dimensional statistics},
  author={Rigollet, Philippe and H{\"u}tter, Jan-Christian},
  howpublished={Preprint, arXiv:2310.19244},
  year={2023}
}

@article {CenJinLiZhou:2025,
    AUTHOR = {Cen, Siyu and Jin, Bangti and Li, Xiyao and Zhou, Zhi},
     TITLE = {Imaging anisotropic conductivity from internal measurements
              with mixed least-squares deep neural networks},
   JOURNAL = {J. Comput. Phys.},
  FJOURNAL = {Journal of Computational Physics},
    VOLUME = {523},
      YEAR = {2025},
     PAGES = {113648, 25},
      ISSN = {0021-9991,1090-2716},
   MRCLASS = {65N21 (65K10 68T07)},
  MRNUMBER = {4836578},
       DOI = {10.1016/j.jcp.2024.113648},
       URL = {https://doi.org/10.1016/j.jcp.2024.113648},
}

@article {JinLiQuanZhou:2024,
    AUTHOR = {Jin, Bangti and Li, Xiyao and Quan, Qimeng and Zhou, Zhi},
     TITLE = {Conductivity imaging from internal measurements with mixed
              least-squares deep neural networks},
   JOURNAL = {SIAM J. Imaging Sci.},
  FJOURNAL = {SIAM Journal on Imaging Sciences},
    VOLUME = {17},
      YEAR = {2024},
    NUMBER = {1},
     PAGES = {147--187},
      ISSN = {1936-4954},
   MRCLASS = {65N21 (68T07 78A46)},
  MRNUMBER = {4695748},
       DOI = {10.1137/23M1562536},
       URL = {https://doi.org/10.1137/23M1562536},
}

@book{Evans:2022PDE,
  title={Partial differential equations},
  author={Evans, Lawrence C},
  volume={19},
  year={2022},
  publisher={American mathematical society}
}

@misc{hu2025conditionalstabilitynumericalreconstruction,
      title={Conditional Stability and Numerical Reconstruction of a Parabolic Inverse Source Problem Using Carleman Estimates}, 
      author={Tianhao Hu and Xinchi Huang and Bangti Jin and Qimeng Quan and Zhi Zhou},
      year={2025},
      eprint={2508.15406},
      archivePrefix={arXiv},
      primaryClass={math.NA},
      url={https://arxiv.org/abs/2508.15406}, 
}

@article {JiangLiuYamamoto2017,
    AUTHOR = {Jiang, Daijun and Liu, Yikan and Yamamoto, Masahiro},
     TITLE = {Inverse source problem for the hyperbolic equation with a
              time-dependent principal part},
   JOURNAL = {J. Differential Equations},
  FJOURNAL = {Journal of Differential Equations},
    VOLUME = {262},
      YEAR = {2017},
    NUMBER = {1},
     PAGES = {653--681},
}

@article {Yamamoto1995,
    AUTHOR = {Yamamoto, Masahiro},
     TITLE = {Stability, reconstruction formula and regularization for an
              inverse source hyperbolic problem by a control method},
   JOURNAL = {Inverse Problems},
  FJOURNAL = {Inverse Problems. An International Journal on the Theory and
              Practice of Inverse Problems, Inverse Methods and Computerized
              Inversion of Data},
    VOLUME = {11},
      YEAR = {1995},
    NUMBER = {2},
     PAGES = {481--496},
}

@article{Chai2024:overcoming,
  title={Overcoming the spectral bias problem of physics-informed neural networks in solving the frequency-domain acoustic wave equation},
  author={Chai, Xintao and Cao, Wenjun and Li, Jianhui and Long, Hang and Sun, Xiaodong},
  journal={IEEE Trans. Geosci. Remote Sens.},
  volume={62},
  pages={1--20},
  year={2024},
  publisher={IEEE}
}

@article{Seroussi:2024,
  title={Spectral-bias and kernel-task alignment in physically informed neural networks},
  author={Seroussi, Inbar and Miron, Asaf and Ringel, Zohar},
  journal= {Mach. Learn.: Sci. Technol.},
  fjournal={Machine Learning: Science and Technology},
  volume={5},
  number={3},
  pages={035048},
  year={2024},
  publisher={IOP Publishing}
}

@incollection {BaoLinTriki2011,
    AUTHOR = {Bao, Gang and Lin, Junshan and Triki, Faouzi},
     TITLE = {Numerical solution of the inverse source problem for the
              {H}elmholtz equation with multiple frequency data},
 BOOKTITLE = {Mathematical and statistical methods for imaging},
    SERIES = {Contemp. Math.},
    VOLUME = {548},
     PAGES = {45--60},
 PUBLISHER = {Amer. Math. Soc., Providence, RI},
      YEAR = {2011},
}

@article {ZhangGuo2015,
    AUTHOR = {Zhang, Deyue and Guo, Yukun},
     TITLE = {Fourier method for solving the multi-frequency inverse source
              problem for the {H}elmholtz equation},
   JOURNAL = {Inverse Problems},
  FJOURNAL = {Inverse Problems. An International Journal on the Theory and
              Practice of Inverse Problems, Inverse Methods and Computerized
              Inversion of Data},
    VOLUME = {31},
      YEAR = {2015},
    NUMBER = {3},
     PAGES = {035007, 30},
}

@article {WangGuoZhangLiu2017,
    AUTHOR = {Wang, Xianchao and Guo, Yukun and Zhang, Deyue and Liu,
              Hongyu},
     TITLE = {Fourier method for recovering acoustic sources from
              multi-frequency far-field data},
   JOURNAL = {Inverse Problems},
  FJOURNAL = {Inverse Problems. An International Journal on the Theory and
              Practice of Inverse Problems, Inverse Methods and Computerized
              Inversion of Data},
    VOLUME = {33},
      YEAR = {2017},
    NUMBER = {3},
     PAGES = {035001, 18},
}

@article {JiJiaoLuWang2024,
    AUTHOR = {Ji, Xia and Jiao, Yuling and Lu, Xiliang and Wang, Fengru},
     TITLE = {Error estimation to the direct sampling method for the inverse
              acoustic source problem with multi-frequency data},
   JOURNAL = {Inverse Probl. Imaging},
  FJOURNAL = {Inverse Problems and Imaging},
    VOLUME = {18},
      YEAR = {2024},
    NUMBER = {2},
     PAGES = {517--540},
}

@article {DuanJiaoYangZhang2024,
    AUTHOR = {Duan, Chenguang and Jiao, Yuling and Yang, Jerry Zhijian and
              Zhang, Pingwen},
     TITLE = {Recovering the source term in elliptic equation via deep
              learning: method and convergence analysis},
   JOURNAL = {East Asian J. Appl. Math.},
  FJOURNAL = {East Asian Journal on Applied Mathematics},
    VOLUME = {14},
      YEAR = {2024},
    NUMBER = {3},
     PAGES = {460--489},
}

@article {ZhangLiLiu2023,
    AUTHOR = {Zhang, Mengmeng and Li, Qianxiao and Liu, Jijun},
     TITLE = {On stability and regularization for data-driven solution of
              parabolic inverse source problems},
   JOURNAL = {J. Comput. Phys.},
  FJOURNAL = {Journal of Computational Physics},
    VOLUME = {474},
      YEAR = {2023},
     PAGES = {Paper No. 111769, 20},
}

@article {ZhangLi2026,
    AUTHOR = {Zhang, Xuezhao and Li, Zhiyuan},
     TITLE = {Convergence analysis of a {PINN}s-based approach to the
              inverse source problem of the heat equation with local
              measurements},
   JOURNAL = {J. Comput. Appl. Math.},
  FJOURNAL = {Journal of Computational and Applied Mathematics},
    VOLUME = {476},
      YEAR = {2026},
     PAGES = {Paper No. 117077, 18},
}

@article {PINN2019,
    AUTHOR = {Raissi, M. and Perdikaris, P. and Karniadakis, G. E.},
     TITLE = {Physics-informed neural networks: a deep learning framework
              for solving forward and inverse problems involving nonlinear
              partial differential equations},
   JOURNAL = {J. Comput. Phys.},
  FJOURNAL = {Journal of Computational Physics},
    VOLUME = {378},
      YEAR = {2019},
     PAGES = {686--707},
}

@inproceedings{JacotGabrielHongler2018,
 author = {Jacot, Arthur and Gabriel, Franck and Hongler, Clement},
 booktitle = {Advances in Neural Information Processing Systems},
 editor = {S. Bengio and H. Wallach and H. Larochelle and K. Grauman and N. Cesa-Bianchi and R. Garnett},
 pages = {},
 publisher = {Curran Associates, Inc.},
 title = {Neural Tangent Kernel: Convergence and Generalization in Neural Networks},
 volume = {31},
 year = {2018}
}

@article{Czarnecki2017sobolev,
  title={Sobolev training for neural networks},
  author={Czarnecki, Wojciech M and Osindero, Simon and Jaderberg, Max and Swirszcz, Grzegorz and Pascanu, Razvan},
  journal={Advances in neural information processing systems},
  volume={30},
  year={2017}
}

@article{JinWu:2027SGM,
title = {Convergence of stochastic gradient methods for wide two-layer physics-informed neural networks for the Poisson equation},
journal = {Neural Networks},
volume = {205},
pages = {109335},
year = {2027},
author = {Bangti Jin and Longjun Wu},
}

@article{JinWu:2026DNTK,
  title={The Differential Neural Tangent Kernel and Its Positivity},
  author={Jin, Bangti and Wu, Longjun},
  journal={arXiv preprint arXiv:2607.10200},
  year={2026}
}

@article{IdemenAlkumru2012,
  title={On an inverse source problem connected with photo-acoustic and thermo-acoustic tomographies},
  author={Idemen, M and Alkumru, A},
  journal={Wave Motion},
  volume={49},
  number={6},
  pages={595--604},
  year={2012},
  publisher={Elsevier}
}

@article{LiLiebgott2025,
  title={Regularizing the inverse problem of ultrasound beamforming with non-local structure tensor total variation},
  author={Li, Zhiyuan and Liebgott, Herv{\'e} and Zhao, Yue and Varray, Fran{\c{c}}ois},
  journal={Ultrasonics},
  pages={107788},
  year={2025},
  publisher={Elsevier}
}

@article{Apostol2019,
  title={An inverse problem in seismology: derivation of the seismic source parameters from P and S seismic waves},
  author={Apostol, Bogdan Felix},
  journal={Journal of Seismology},
  volume={23},
  number={5},
  pages={1017--1030},
  year={2019},
  publisher={Springer}
}

@article{ElAbdellatif2001,
  title={Determination of point wave sources by boundary measurements},
  author={El Badia, Abdellatif and Ha-Duong, T},
  journal={Inverse Problems},
  volume={17},
  number={4},
  pages={1127--1139},
  year={2001}
}

@article{GuZhangZhang2026,
  title={Solving the inverse source problems for wave equation with final time measurements by a data driven approach},
  author={Gu, Qiling and Zhang, Wenlong and Zhang, Zhidong},
  journal={Journal of Computational Physics},
  pages={114645},
  year={2026},
  publisher={Elsevier}
}

@book{Yamamoto2025,
  title={Introduction to Inverse Problems for Evolution Equations: Stability and Uniqueness by Carleman Estimates},
  author={Yamamoto, Masahiro},
  year={2025},
  publisher={Springer Nature}
}

@article{HuKianZhao2020,
  title={Uniqueness to some inverse source problems for the wave equation in unbounded domains},
  author={Hu, Guang-hui and Kian, Yavar and Zhao, Yue},
  journal={Acta Mathematicae Applicatae Sinica, English Series},
  volume={36},
  number={1},
  pages={134--150},
  year={2020},
  publisher={Springer}
}

@book{Bellassoued2017,
  title={Carleman estimates and applications to inverse problems for hyperbolic systems},
  author={Bellassoued, Mourad and Yamamoto, Masahiro},
  volume={8},
  year={2017},
  publisher={Springer}
}

@incollection {vcd,
    AUTHOR = {Vapnik, V. N. and Chervonenkis, A. Ya.},
     TITLE = {On the uniform convergence of relative frequencies of events
              to their probabilities},
 BOOKTITLE = {Measures of complexity},
     PAGES = {11--30},
      NOTE = {Reprint of Theor. Probability Appl. {\bf 16} (1971), 264--280},
 PUBLISHER = {Springer, Cham},
      YEAR = {2015},
}

@article {BartlettMendelson2002,
    AUTHOR = {Bartlett, Peter L. and Mendelson, Shahar},
     TITLE = {Rademacher and {G}aussian complexities: risk bounds and
              structural results},
   JOURNAL = {J. Mach. Learn. Res.},
  FJOURNAL = {Journal of Machine Learning Research (JMLR)},
    VOLUME = {3},
      YEAR = {2002},
     PAGES = {463--482},
}

@InProceedings{AroraEta2019,
  title = 	 {Fine-Grained Analysis of Optimization and Generalization for Overparameterized Two-Layer Neural Networks},
  author =       {Arora, Sanjeev and Du, Simon and Hu, Wei and Li, Zhiyuan and Wang, Ruosong},
  booktitle = 	 {Proceedings of the 36th International Conference on Machine Learning},
  pages = 	 {322--332},
  year = 	 {2019},
  editor = 	 {Chaudhuri, Kamalika and Salakhutdinov, Ruslan},
  volume = 	 {97},
  series = 	 {Proceedings of Machine Learning Research},
  month = 	 {09--15 Jun},
  publisher =    {PMLR},
}

@article {DelaunayImperialeMoireau2026,
    AUTHOR = {Delaunay, Tiphaine and Imperiale, S\'ebastien and Moireau,
              Philippe},
     TITLE = {Mathematical analysis of an observer for solving inverse
              source wave problem},
   JOURNAL = {Inverse Probl. Imaging},
  FJOURNAL = {Inverse Problems and Imaging},
    VOLUME = {22},
      YEAR = {2026},
     PAGES = {14--52},
}

@article {LongYinXin2021,
    AUTHOR = {Long, Ziang and Yin, Penghang and Xin, Jack},
     TITLE = {Global convergence and geometric characterization of slow to
              fast weight evolution in neural network training for
              classifying linearly non-separable data},
   JOURNAL = {Inverse Probl. Imaging},
  FJOURNAL = {Inverse Problems and Imaging},
    VOLUME = {15},
      YEAR = {2021},
    NUMBER = {1},
     PAGES = {41--62},
}

\appendix

\section{Some estimates}\label{S-A:estimates}
Here, we derive bounds and Lipschitz constants for several components of the empirical loss and their partial derivatives. These estimates serve as key ingredients in the subsequent proofs.

\subsection{The derivatives of networks}\label{subse:appendix_terms}

We first give some notation. Let
\(
z_i^\theta(x,t)=w_i^\theta\cdot x+v_i^\theta t+b_i^\theta .
\)
The derivatives of the solution network \(u_\theta\) can be written in the unified form
\[
\mathcal P u_\theta(x,t)
=
\frac{1}{\sqrt{M_\theta}}
\sum_{i=1}^{M_\theta}
a_i^\theta
C_{\mathcal P}(w_i^\theta,v_i^\theta;x)
\sigma^{(r_{\mathcal P})}
\left(z_i^\theta(x,t)\right),
\]
where \(\mathcal P\) denote the differential operators as in Table \ref{tab:operator-bounds},
\(C_{\mathcal P}\) is the corresponding coefficient depending on
\(w_i^\theta\), \(v_i^\theta\), and possibly \(x\), and
\(r_{\mathcal P}\) denotes the order of the derivative of \(\sigma\).
Let $P=(\theta,\kappa)$ and $\bar{P}=(\bar{\theta},\bar{\kappa})$ be two sets of parameters.
Define the vector
\begin{equation}\label{eq:def_S_theta_i}
  S^{\theta_i}=(S^{\theta_i,0},S^{\theta_i,1},S^{\theta_i,2}, S^{\theta_i,3},S^{\theta_i,4}),  
\end{equation}
with \(S^{\theta_i,1}=\left\|w_i^{\theta}\right\|_2^2,
~ S^{\theta_i,2}=\left|v_i^{\theta}\right|^2,
~ S^{\theta_i,3} =\left|b_i^{\theta}\right|^2,
~ S^{\theta_i,4}=|a_i^{\theta}|^2,
~ S^{\theta_i,0}=S^{\theta_i,1}+S^{\theta_i,2}+S^{\theta_i,3}\), and the quantities 
$S^{\theta,r}$, $S^{\theta_i,\bar{\theta}_i,r}$ and $S^{\theta, \bar{\theta},r}$ for $r=0,1,2,3,4$ as
\begin{align}\label{eq:def_S_theta}
    S^{\theta,r}=\max_{i\in\left\{1,\cdots,M_{\theta}\right\}} S^{\theta_i,r},\quad S^{\theta_i,\bar{\theta}_i,r}=\max\left\{S^{\theta_i,r}, S^{\bar{\theta}_i,r}\right\},\quad S^{\theta,\bar{\theta},r}=\max_{i\in\left\{1,\cdots,M_{\theta}\right\}} S^{\theta_i,\bar{\theta}_i,r}.
\end{align} 
Moreover, let \(
\Lambda_0(S^\theta)=(S^{\theta,0}+1)^{s+1},
\Lambda_1(S^{\theta,\bar{\theta}})=(S^{\theta,\bar{\theta},0}+1)^s
\) and 
\[
\eta_m(S^{\theta,\bar{\theta}})
:=
\begin{cases}
0, & m=0,\\
(S^{\theta,\bar{\theta},1})^{m-1}, & m\ge 1,
\end{cases}\qquad 
\zeta_m(S^{\theta,\bar{\theta}})
:=
\begin{cases}
0, & m=0,1,\\
(S^{\theta,\bar{\theta},1})^{m-2}, & m\ge 2.
\end{cases}
\]

The derivatives of \(\mathcal P u_\theta\) with respect to
\(a_i^\theta, b_i^\theta,w_i^\theta\) and \(v_i^\theta\)
are given by
\begin{align*}
    &\frac{\partial}{\partial a_i^\theta}
\mathcal P u_\theta(x,t)
=
\frac{1}{\sqrt{M_\theta}}
C_{\mathcal P}(w_i^\theta,v_i^\theta;x)
\sigma^{(r_{\mathcal P})}
\left(z_i^\theta(x,t)\right),\\
&\frac{\partial}{\partial b_i^\theta}
\mathcal P u_\theta(x,t)
=
\frac{a_i^\theta}{\sqrt{M_\theta}}
C_{\mathcal P}(w_i^\theta,v_i^\theta;x)
\sigma^{(r_{\mathcal P}+1)}
\left(z_i^\theta(x,t)\right),\\
&\nabla_{w_i^\theta}\mathcal P u_\theta(x,t)
=
\frac{a_i^\theta}{\sqrt{M_\theta}}
\left[
G_{\mathcal P}(w_i^\theta,v_i^\theta;x)
\sigma^{(r_{\mathcal P})}\bigl(z_i^\theta(x,t)\bigr)
+
C_{\mathcal P}(w_i^\theta,v_i^\theta;x)
\sigma^{(r_{\mathcal P}+1)}\bigl(z_i^\theta(x,t)\bigr)x
\right], \\
& \frac{\partial}{\partial v_i^\theta}
\mathcal P u_\theta(x,t)
=
\frac{a_i^\theta}{\sqrt{M_\theta}}
\left[
Q_{\mathcal P}(w_i^\theta,v_i^\theta;x)
\sigma^{(r_{\mathcal P})}\bigl(z_i^\theta(x,t)\bigr)
+
t\,C_{\mathcal P}(w_i^\theta,v_i^\theta;x)
\sigma^{(r_{\mathcal P}+1)}\bigl(z_i^\theta(x,t)\bigr)
\right],
\end{align*}
with the coefficients \(G_{\mathcal P}(w,v;x):=\nabla_w C_{\mathcal P}(w,v;x)\) and \(Q_{\mathcal P}(w,v;x)
:=\partial_v C_{\mathcal P}(w,v;x)\).
Note that we have the following inequalities for the above quantities: 
\begin{gather*}
|C_{\mathcal P}(w_i,v_i;x)|^2
\lesssim  B_{\mathcal P}(S^{\theta_i}),    
~\|G_{\mathcal P}(w_i,v_i;x)\|_2^2
\lesssim
B_{\mathcal P,w}(S^{\theta_i}),
~ |Q_{\mathcal P}(w_i,v_i;x)|^2
\lesssim
B_{\mathcal P,v}(S^{\theta_i}),
\\
    |C_{\mathcal P}(w_i,v_i;x)-C_{\mathcal P}(\bar w_i,\bar v_i;x)|^2
\lesssim 
D_{\mathcal P}(S^{\theta_i,\bar{\theta}_i})
\left(
\|w_i-\bar{w}_i\|_2^2+|v_i-\bar{v}_i|^2
\right),\\
\|G_{\mathcal P}(w_i,v_i;x)-G_{\mathcal P}(\bar{w}_i,\bar{v}_i;x)\|_2^2
\lesssim
D_{\mathcal P,w}(S^{\theta_i,\bar{\theta}_i})
\left(
\|w_i-\bar{w}_i\|_2^2+|v_i-\bar{v}_i|^2
\right),\\
|Q_{\mathcal P}(w_i,v_i;x)-Q_{\mathcal P}(\bar{w}_i,\bar{v}_i;x)|^2
\lesssim
D_{\mathcal P,v}(S^{\theta_i,\bar{\theta}_i})
\left(
\|w_i-\bar{w}_i\|_2^2+|v_i-\bar{v}_i|^2
\right), 
\end{gather*}
where the bounds for \(C_{\mathcal P}, G_{\mathcal P}\) can be found in Table \ref{tab:operator-w-bounds} and \ref{tab:operator-v-bounds} respectively.
Therefore, we have the following estimates for the derivatives of \(\mathcal P u_\theta\) with respect to the parameters:  
\begin{align}\label{eq:P_u_theta_a_and_b_bound}
    \left|\frac{\partial}{\partial a_i^{\theta}}\mathcal P u_\theta(x,t)\right|^2 \lesssim \frac{1}{M_{\theta}}\Lambda_0(S^{\theta_i})B_{\mathcal{P}}(S^{\theta_i}),\quad \left|\frac{\partial}{\partial b_i^{\theta}}\mathcal P u_\theta(x,t)\right|^2 \lesssim \frac{1}{M_{\theta}}\Lambda_0(S^{\theta_i})B_{\mathcal{P}}(S^{\theta_i})S^{\theta_i,4},
\end{align}
\begin{equation}\label{eq:P_u_theta_w_bound}
    \left\|\nabla_{w_i^{\theta}}\mathcal P u_\theta(x,t)\right\|_2^2 \lesssim \frac{1}{M_{\theta}}\Lambda_0(S^{\theta_i})\left(B_{\mathcal P,w}(S^{\theta_i})+B_{\mathcal{P}}(S^{\theta_i})\right)S^{\theta_i,4},
\end{equation}
\begin{equation}\label{eq:P_u_theta_v_bound}
    \left|\frac{\partial}{\partial v_i^{\theta}}\mathcal P u_\theta(x,t)\right|^2 \lesssim \frac{1}{M_{\theta}}\Lambda_0(S^{\theta_i})\left(B_{\mathcal{P},v}(S^{\theta_i})+B_{\mathcal{P}}(S^{\theta_i})\right)S^{\theta_i,4}.
\end{equation}

\begin{table}[htbp]
\centering
\caption{Bounds associated with different differential operators $\mathcal{P}$.}
\label{tab:operator-bounds}
\begin{tabular}{c|c|c|c|c}
\hline 
% \rule{0pt}{3ex} adds 3ex of invisible height to this row
\rule{0pt}{3ex}
$\mathcal{P}u_\theta$
&
$C_{\mathcal{P}}(w,v;x)$
&
$r_{\mathcal{P}}$
&
$B_{\mathcal{P}}(S^\theta)$
&
$D_{\mathcal{P}}(S^{\theta,\bar{\theta}})$
\\
\hline

$u_\theta$
&
$1$
&
$0$
&
$1$
&
$0$
\\

$\partial_t u_\theta$
&
$v$
&
$1$
&
$S^{\theta,2}$
&
$1$
\\

$\partial_t^2 u_\theta$
&
$v^2$
&
$2$
&
$(S^{\theta,2})^2$
&
$S^{\theta,\bar{\theta},2}$
\\

$\partial_t^3 u_\theta$
&
$v^3$
&
$3$
&
$(S^{\theta,2})^3$
&
$(S^{\theta,\bar{\theta},2})^2$
\\

$\Delta u_\theta$
&
$\| w\|_2^2$
&
$2$
&
$(S^{\theta,1})^2$
&
$S^{\theta,\bar{\theta},1}$
\\

$\partial_\nu u_\theta$
&
$w\cdot \nu(x)$
&
$1$
&
$S^{\theta,1}$
&
$1$
\\

$\partial^\alpha u_\theta$
&
$w^\alpha$
&
$\lvert\alpha\rvert$
&
$(S^{\theta,1})^{\lvert\alpha\rvert}$
&
$\eta_{\lvert\alpha\rvert}(S^{\theta,\bar{\theta}})$
\\

$\partial^\alpha\partial_t u_\theta$
&
$v w^\alpha$
&
$\lvert\alpha\rvert+1$
&
$S^{\theta,2}(S^{\theta,1})^{\lvert\alpha\rvert}$
&
$\displaystyle
\max\left\{
(S^{\theta,\bar{\theta},1})^{\lvert\alpha\rvert},
S^{\theta,\bar{\theta},2}
\eta_{\lvert\alpha\rvert}(S^{\theta,\bar{\theta}})
\right\}$
\\

$\partial_t\Delta u_\theta$
&
$v\| w\|_2^2$
&
$3$
&
$S^{\theta,2}(S^{\theta,1})^2$
&
$\displaystyle
\max\left\{
(S^{\theta,\bar{\theta},1})^2,
S^{\theta,\bar{\theta},2}
S^{\theta,\bar{\theta},1}
\right\}$
\\

$\partial_t\partial_\nu u_\theta$
&
$v(w\cdot \nu(x))$
&
$2$
&
$S^{\theta,2}S^{\theta,1}$
&
$\displaystyle
\max\left\{
S^{\theta,\bar{\theta},1},
S^{\theta,\bar{\theta},2}
\right\}$
\\

$\partial_t^2\partial_\nu u_\theta$
&
$v^2(w\cdot \nu(x))$
&
$3$
&
$(S^{\theta,2})^2S^{\theta,1}$
&
$\displaystyle
\max\left\{
S^{\theta,\bar{\theta},2}S^{\theta,\bar{\theta},1},
(S^{\theta,\bar{\theta},2})^2
\right\}$
\\
\hline
\end{tabular}
\end{table}

\begin{table}[htbp]
\centering
\caption{Bounds associated with the $w$-derivatives of different differential operators $\mathcal{P}$.}
\label{tab:operator-w-bounds}
\begin{tabular}{c|c|c|c}
\hline
% \rule{0pt}{3ex} adds 3ex of invisible height to this row
\rule{0pt}{3ex}
$\mathcal{P}u_\theta$
&
$G_{\mathcal{P}}(w,v;x)$
&
$B_{\mathcal{P},w}(S^\theta)$
&
$D_{\mathcal{P},w}(S^{\theta,\bar{\theta}})$
\\
\hline

$u_\theta$
&
$0$
&
$0$
&
$0$
\\

$\partial_t u_\theta$
&
$0$
&
$0$
&
$0$
\\

$\partial_t^2 u_\theta$
&
$0$
&
$0$
&
$0$
\\

$\partial_t^3 u_\theta$
&
$0$
&
$0$
&
$0$
\\

$\Delta u_\theta$
&
$2w$
&
$S^{\theta,1}$
&
$1$
\\

$\partial_\nu u_\theta$
&
$\nu(x)$
&
$1$
&
$0$
\\

$\partial^\alpha u_\theta$
&
$\nabla_w w^\alpha$
&
$\eta_{\lvert\alpha\rvert}(S^\theta)$
&
$\zeta_{\lvert\alpha\rvert}(S^{\theta,\bar{\theta}})$
\\

$\partial^\alpha\partial_t u_\theta$
&
$v\nabla_w w^\alpha$
&
$S^{\theta,2}\eta_{\lvert\alpha\rvert}(S^\theta)$
&
$\displaystyle
\max\left\{
\eta_{\lvert\alpha\rvert}(S^{\theta,\bar{\theta}}),
S^{\theta,\bar{\theta},2}
\zeta_{\lvert\alpha\rvert}(S^{\theta,\bar{\theta}})
\right\}$
\\

$\partial_t\Delta u_\theta$
&
$2vw$
&
$S^{\theta,2}S^{\theta,1}$
&
$\displaystyle
\max\left\{
S^{\theta,\bar{\theta},1},
S^{\theta,\bar{\theta},2}
\right\}$
\\

$\partial_t\partial_\nu u_\theta$
&
$v\nu(x)$
&
$S^{\theta,2}$
&
$1$
\\

$\partial_t^2\partial_\nu u_\theta$
&
$v^2\nu(x)$
&
$(S^{\theta,2})^2$
&
$S^{\theta,2}$
\\

\hline
\end{tabular}

\end{table}

\begin{table}[htbp]
\centering
\caption{Bounds associated with the $v$-derivatives of different differential operators $\mathcal{P}$.}
\label{tab:operator-v-bounds}
\begin{tabular}{c|c|c|c}
\hline
% \rule{0pt}{3ex} adds 3ex of invisible height to this row
\rule{0pt}{3ex}
$\mathcal{P}u_\theta$
&
$Q_{\mathcal{P}}(w,v;x)$
&
$B_{\mathcal{P},v}(S^\theta)$
&
$D_{\mathcal{P},v}(S^{\theta,\bar{\theta}})$
\\
\hline

$u_\theta$
&
$0$
&
$0$
&
$0$
\\

$\partial_t u_\theta$
&
$1$
&
$1$
&
$0$
\\

$\partial_t^2 u_\theta$
&
$2v$
&
$S^{\theta,2}$
&
$1$
\\

$\partial_t^3 u_\theta$
&
$3v^2$
&
$(S^{\theta,2})^2$
&
$S^{\theta,\bar{\theta},2}$
\\

$\Delta u_\theta$
&
$0$
&
$0$
&
$0$
\\

$\partial_\nu u_\theta$
&
$0$
&
$0$
&
$0$
\\

$\partial^\alpha u_\theta$
&
$0$
&
$0$
&
$0$
\\

$\partial^\alpha\partial_t u_\theta$
&
$w^\alpha$
&
$(S^{\theta,1})^{\lvert\alpha\rvert}$
&
$\eta_{\lvert\alpha\rvert}(S^{\theta,\bar{\theta}})$
\\

$\partial_t\Delta u_\theta$
&
$\| w\|_2^2$
&
$(S^{\theta,1})^2$
&
$S^{\theta,\bar{\theta},1}$
\\

$\partial_t\partial_\nu u_\theta$
&
$w\cdot\nu(x)$
&
$S^{\theta,1}$
&
$1$
\\

$\partial_t^2\partial_\nu u_\theta$
&
$2v(w\cdot\nu(x))$
&
$S^{\theta,2}S^{\theta,1}$
&
$\max\left\{S^{\theta,\bar{\theta},1},S^{\theta,\bar{\theta},2}\right\}$
\\

\hline
\end{tabular}
\end{table}

Similarly, for the $\kappa$ and $\bar{\kappa}$, we define the vector
\begin{equation}\label{eq:def_S_kappa_j}
    S^{\kappa_j}=(S^{\kappa_j,0},S^{\kappa_j,1},S^{\kappa_j,2},S^{\kappa_j,3}),
\end{equation}
with \(S^{\kappa_j,1}=\left\|w_j^{\kappa}\right\|_2^2,~S^{\kappa_j,2} =\left|b_j^{\kappa}\right|^2,~S^{\kappa_j,3}=|a_j^{\kappa}|^2,~S^{\kappa_j,0}=S^{\kappa_j,1}+S^{\kappa_j,2}\), and the quantities $S^{\kappa,r}$, $S^{\kappa_j,\bar{\kappa}_j,r}$, and $S^{\kappa,\bar{\kappa},r}$ for $r=0,1,2,3$ as 
\begin{align}\label{eq:def_S_kappa}
    S^{\kappa,r}=\max_{j\in\left\{1,\cdots,M_{\kappa}\right\}}S^{\kappa_j,r},\quad S^{\kappa_j,\bar{\kappa}_j,r}=\max\left\{S^{\kappa_j,r},S^{\bar{\kappa}_j,r}\right\},\quad S^{\kappa,\bar{\kappa},r}=\max_{j\in\left\{1,\cdots,M_{\kappa}\right\}}S^{\kappa_j,\bar{\kappa}_j,r}.
\end{align}
Let \(\Lambda_0(S^{\kappa})=(S^{\kappa,0}+1)^{s+1},~ \Lambda_1(S^{\kappa,\bar\kappa})=(S^{\kappa,\bar\kappa,0}+1)^{s}\). 
For any $j\in\left\{1,2,\cdots,M_{\kappa}\right\}$, the derivatives of $f_{\kappa}$ are
\begin{gather*}
    \nabla_{w_j^{\kappa}}f_{\kappa}(x)=\frac{1}{\sqrt{M_{\kappa}}}a_j^{\kappa}\sigma'\left(w_j^{\kappa}\cdot x + b_j^{\kappa}\right)x,\\
    \frac{\partial }{\partial a_j^{\kappa}}f_{\kappa}(x)=\frac{1}{\sqrt{M_{\kappa}}}\sigma\left(w_j^{\kappa}\cdot x + b_j^{\kappa}\right),\\
    \frac{\partial }{\partial b_j^{\kappa}}f_{\kappa}(x)=\frac{1}{\sqrt{M_{\kappa}}}a_j^{\kappa}\sigma'\left(w_j^{\kappa}\cdot x + b_j^{\kappa}\right).
\end{gather*}
Therefore, we have 
\begin{align}
    \left\|\nabla_{w_j^\kappa}f_{\kappa}(x)\right\|_2^2\lesssim \frac{1}{M_{\kappa}}\Lambda_0(S^{\kappa_j})S^{\kappa_j,3},\quad \left|\frac{\partial}{\partial a_j^\kappa}f_{\kappa}(x)\right|^2\lesssim \frac{1}{M_\kappa}\Lambda_0(S^{\kappa_j}),\quad \left|\frac{\partial }{\partial b_j^\kappa}f_\kappa(x)\right|^2\lesssim \frac{1}{M_{\kappa}}\Lambda_0(S^{\kappa_j})S^{\kappa_j,3}.\label{eq:f_derive_bound}
\end{align}

\subsection{The Lipschitz constants of networks}\label{subse:Lipschits_term}

With the notation the same as in Appendix \ref{subse:appendix_terms}, there holds, 
\begin{equation}\label{eq:P_u_lip}
    \left|\mathcal P u_\theta(x,t)-\mathcal P u_{\bar{\theta}}(x,t)\right|^2 \lesssim \left\|\theta-\bar{\theta}\right\|_2^2\Phi_{\mathcal P}^{(0)}(S^\theta,S^{\bar{\theta}}),
\end{equation}
where
\[
\Phi_{\mathcal P}^{(0)}(S^\theta,S^{\bar{\theta}})
=
\max\left\{
\Lambda_0(S^\theta)B_{\mathcal P}(S^\theta),
\;
\Lambda_0(S^{\theta})D_{\mathcal P}(S^{\theta,\bar{\theta}})S^{\bar{\theta},4},
\;
\Lambda_1(S^{\theta,\bar{\theta}})B_{\mathcal P}(S^{\bar{\theta}})S^{\bar{\theta},4}
\right\}.
\]
For derivative with respect to $a_i^{\theta}$, there holds
\begin{equation}\label{eq:P_u_a_Lip}
    \left|\frac{\partial}{\partial{a_i^{\theta}}}\mathcal P u_\theta(x,t)-\frac{\partial}{\partial{a_i^{\theta}}}\mathcal P u_{\bar{\theta}}(x,t) \right|^2\lesssim \frac{1}{M_{\theta}}\left\|\theta_i-\bar{\theta}_i\right\|_2^2\Phi_{\mathcal P,a}^{(1)}(S^{\theta_i},S^{\bar{\theta}_i}),
\end{equation}
where
\[
\Phi_{\mathcal P,a}^{(1)}(S^\theta,S^{\bar{\theta}})
=
\max\left\{
\Lambda_0(S^{\theta})D_{\mathcal P}(S^{\theta,\bar{\theta}}), \Lambda_1(S^{\theta,\bar{\theta}})B_{\mathcal{P}}(S^{\bar{\theta}})
\right\}.
\]
% For the derivative with respect to \(b_i^\theta\), we recall that
% \[
% \frac{\partial}{\partial b_i^\theta}
% \mathcal P u_\theta(x,t)
% =
% \frac{a_i^\theta}{\sqrt{M_\theta}}
% C_{\mathcal P}(w_i^\theta,v_i^\theta;x)
% \sigma^{(r_{\mathcal P}+1)}
% \bigl(z_i^\theta(x,t)\bigr),
% \]
% Similarly,
For the derivative with respect to \(b_i^\theta\), there holds
\begin{equation}\label{eq:P_u_b_Lip}
    \left|\frac{\partial}{\partial{b_i^{\theta}}}\mathcal P u_\theta(x,t)-\frac{\partial}{\partial{b_i^{\theta}}}\mathcal P u_{\bar{\theta}}(x,t) \right|^2\lesssim \frac{1}{M_{\theta}}\left\|\theta_i-\bar{\theta}_i\right\|_2^2\Phi_{\mathcal P,b}^{(1)}(S^{\theta_i},S^{\bar{\theta}_i}),
\end{equation}
where
\[
\Phi_{\mathcal P,b}^{(1)}(S^\theta,S^{\bar{\theta}})
=
\max\left\{ \Lambda_0(S^{\theta})B_{\mathcal P}(S^{\theta}),\; 
\Lambda_0(S^{\theta})D_{\mathcal P}(S^{\theta,\bar{\theta}})S^{\bar\theta,4},\;  \Lambda_1(S^{\theta,\bar{\theta}})B_{\mathcal{P}}(S^{\bar\theta})S^{\bar\theta,4}
\right\}.
\]
For the derivative with respect to \(w_i^\theta\), there holds
% we recall that 
% \[
% \nabla_{w_i^\theta}\mathcal P u_\theta(x,t)
% =
% \frac{a_i^\theta}{\sqrt{M_\theta}}
% \left[
% G_{\mathcal P}(w_i^\theta,v_i^\theta;x)
% \sigma^{(r_{\mathcal P})}\bigl(z_i^\theta(x,t)\bigr)
% +
% C_{\mathcal P}(w_i^\theta,v_i^\theta;x)
% \sigma^{(r_{\mathcal P}+1)}\bigl(z_i^\theta(x,t)\bigr)x
% \right].
% \]
% Therefore,
\begin{equation}\label{eq:P_u_w_Lip}
    \left\|
\nabla_{w_i^\theta}\mathcal P u_\theta(x,t)
-
\nabla_{\bar w_i^\theta}\mathcal P u_{\bar\theta}(x,t)
\right\|_2^2
\lesssim
\frac{1}{M_\theta}
\|\theta_i-\bar{\theta}_i\|_2^2
\Phi_{\mathcal P,w}^{(1)}(S^{\theta_i},S^{\bar{\theta}_i}),
\end{equation}
where
\[
\Phi_{\mathcal P,w}^{(1)}(S^\theta,S^{\bar{\theta}})
=
\max\left\{\Phi_{\mathcal P}^{(0)}(S^\theta,S^{\bar{\theta}}),\;  
\Lambda_0(S^\theta)B_{\mathcal P,w}(S^\theta),
\;
\Lambda_0(S^\theta)D_{\mathcal P,w}(S^{\theta,\bar{\theta}})S^{\bar{\theta},4}, \; 
\Lambda_1(S^{\theta,\bar{\theta}})B_{\mathcal P,w}(S^{\bar\theta})S^{\bar\theta,4}
\right\}.
\]
For the derivative with respect to $v_i^\theta$, there holds
% \[
% \frac{\partial}{\partial v_i^\theta}
% \mathcal P u_\theta(x,t)
% =
% \frac{a_i^\theta}{\sqrt{M_\theta}}
% \left[
% Q_{\mathcal P}(w_i^\theta,v_i^\theta;x)
% \sigma^{(r_{\mathcal P})}\bigl(z_i^\theta(x,t)\bigr)
% +
% t\,C_{\mathcal P}(w_i^\theta,v_i^\theta;x)
% \sigma^{(r_{\mathcal P}+1)}\bigl(z_i^\theta(x,t)\bigr)
% \right].
% \]
% Therefore,
\begin{equation}\label{eq:P_u_v_Lip}
    \left|
\frac{\partial}{\partial v_i^{\theta}}\mathcal P u_\theta(x,t)
-
\frac{\partial}{\partial v_i^{\theta}}\mathcal P u_{\bar\theta}(x,t)
\right|^2
\lesssim
\frac{1}{M_\theta}
\|\theta_i-\bar{\theta}_i\|_2^2
\Phi_{\mathcal P,v}^{(1)}(S^{\theta_i},S^{\bar{\theta}_i}),
\end{equation}
where
\[
\Phi_{\mathcal P,v}^{(1)}(S^\theta,S^{\bar{\theta}})
=
\max\left\{\Phi_{\mathcal P}^{(0)}(S^\theta,S^{\bar{\theta}}),\;  
\Lambda_0(S^\theta)B_{\mathcal P,v}(S^\theta),
\;
\Lambda_0(S^\theta)D_{\mathcal P,v}(S^{\theta,\bar{\theta}})S^{\bar\theta,4}, \; 
\Lambda_1(S^{\theta,\bar{\theta}})B_{\mathcal P,v}(S^{\bar\theta})S^{\bar\theta,4}
\right\}.
\]

Similarly, for the parameter $\kappa$, $\bar{\kappa}$, define
\[
    \Psi^{(0)}(S^{\kappa},S^{\bar\kappa}) = \Psi_{w}^{(1)}(S^{\kappa},S^{\bar\kappa})=\Psi_{b}^{(1)}(S^{\kappa},S^{\bar\kappa})=\max\left\{\Lambda_0(S^{\kappa}),\; \Lambda_1(S^{\kappa,\bar\kappa})S^{\bar\kappa,3}\right\},\quad \Psi_{a}^{(1)}(S^{\kappa},S^{\bar\kappa})=\Lambda_1(S^{\kappa,\bar\kappa}).
\]
Then, we have the estimates 
\begin{align}
    \left|f_{\kappa}(x)-f_{\bar{\kappa}}(x)\right|^2\lesssim & \left\|\kappa-\bar{\kappa}\right\|_2^2\Psi^{(0)}(S^{\kappa},S^{\bar{\kappa}}),\label{eq:f_lip}\\
     \left\|\nabla_{w_j^{\kappa}}f_{\kappa}(x)-\nabla_{w_j^{\kappa}}f_{\bar{\kappa}}(x)\right\|_2^2\lesssim & \frac{1}{M_{\kappa}}\left\|\kappa_j-\bar{\kappa}_j\right\|_2^2\Psi_w^{(1)}(S^{\kappa_j},S^{\bar{\kappa}_j}),\label{eq:f_w_Lip}\\
     \left|\nabla_{a_j^{\kappa}}f_{\kappa}(x)-\nabla_{a_j^{\kappa}}f_{\bar{\kappa}}(x)\right|^2\lesssim & \frac{1}{M_{\kappa}}\left\|\kappa_j-\bar{\kappa}_j\right\|_2^2\Psi_{a}^{(1)}(S^{\kappa_j},S^{\bar{\kappa}_j}),\label{eq:f_a_Lip}\\
     \left|\nabla_{b_j^{\kappa}}f_{\kappa}(x)-\nabla_{b_j^{\kappa}}f_{\bar{\kappa}}(x)\right|^2\lesssim & \frac{1}{M_{\kappa}}\left\|\kappa_j-\bar{\kappa}_j\right\|_2^2\Psi_{b}^{(1)}(S^{\kappa_j},S^{\bar{\kappa}_j}).\label{eq:f_b_Lip}
\end{align}

\subsection{Norms and Lipschitz constants of elements in $\nabla_P \ell$}\label{subset:norms_elements_nabla_P_ell}
Define the operators 
\begin{align*}
    & \mathcal{A}^{R,r}=\sqrt{\frac{\lambda^{R,r}}{N^{T}N^{I}}}\partial_t^{r}\left(\partial_t^2-\Delta-p\right),\quad r=0,1,\\
    % &\mathcal{A}^{R,0,I}=\sqrt{\frac{\lambda^{R,0,I}}{N^{I}}}(\partial_t^2-\Delta-p),\\
    &\mathcal{A}^{I,0,\alpha}=\sqrt{\frac{\lambda^{I,0,\alpha}}{N^{I}}}\partial^{\alpha},\quad |\alpha|\le 2,\\
    &\mathcal{A}^{I,1,\beta}=\sqrt{\frac{\lambda^{I,1,\beta}}{N^{I}}}\partial^{\beta}\partial_t,\quad |\beta|\le 1, \\
    &\mathcal{A}^{B,r}=\sqrt{\frac{\lambda^{B,r}}{N^{T}N^{B}}}\partial_t^{r}\partial_\nu,\quad r=0,1,2\\
    &\mathcal{A}^{S,r}=\sqrt{\frac{\lambda^{S,r}}{N^{T}N^{S}}}\partial_t^r,\quad r=1,2
\end{align*}
and the operator sets 
\begin{align*}
    &\mathcal{C}_{\mathcal{A}^{R,r}}=\left\{\partial_t^{r}\partial_t^2, \partial_t^r\Delta,\partial_t^r\right\},\quad r=0,1,\\
    &\mathcal{C}_{\mathcal{A}^{I,0,\alpha}}=\left\{\partial^\alpha \right\},\quad \mathcal{C}_{\mathcal{A}^{I,1,\beta}}=\left\{\partial^{\beta}\partial_t\right\}, \\
    & \mathcal{C}_{\mathcal{A}^{B,r}}=\left\{\partial_t^r\partial_\nu\right\},\quad r=0,1,2, \\
    &\mathcal{C}_{\mathcal{A}^{S,r}}=\left\{\partial_t^{r}\right\},\quad r=1,2,\\
\end{align*}
where $|\alpha|\le 2$ and $|\beta|\le 1$. Let $\mathcal{C}$ denote the union of all the sets of operators defined above. 

We use the same notations as in Appendix \ref{subse:appendix_terms} and use the term $\nabla_{\theta_i}\ell_{a,\tau}^{R,0}$ as an example for the computation: 
\begin{equation*}
    \begin{split}
        \left\|\nabla_{\theta_i}\ell_{a,\tau}^{R,0}\right\|_2^2=& \left\|\nabla_{w_i^{\theta}} \ell_{a,\tau}^{R,0}\right\|_2^2+\left|\nabla_{v_i^{\theta}}\ell_{a,\tau}^{R,0}\right|^2+\left|\nabla_{b_i^{\theta}}\ell_{a,\tau}^{R,0}\right|^2+\left|\nabla_{a_i^{\theta}}\ell_{a,\tau}^{R,0}\right|^2\\
        \lesssim & \frac{1}{N^{T}N^{I}} \sum_{\mathcal{P}\in\mathcal{C}_{\mathcal{A}^{R,0}}}\Big(\left\|\nabla_{w_i^{\theta}}\mathcal{P} u_{\theta}(x_a,t_\tau)\right\|_2^2+\left|\nabla_{v_i^{\theta}}\mathcal{P}u_{\theta}(x_a,t_\tau)\right|^2\\
        &\quad +\left|\nabla_{b_i^{\theta}}\mathcal{P}u_{\theta}(x_a,t_\tau)\right|^2+\left|\nabla_{a_i^{\theta}}\mathcal{P}u_{\theta}(x_a,t_\tau)\right|^2\Big)\\
        \lesssim & \frac{1}{N^{T}N^{I}M_\theta}\sum_{\mathcal{P}\in\mathcal{C}_{\mathcal{A}^{R,0}}}\Lambda_0(S^{\theta_i})\left(\left(B_{\mathcal{P}}(S^{\theta_i})+B_{\mathcal{P},w}(S^{\theta_i})+B_{\mathcal{P},v}(S^{\theta_i})\right)S^{\theta_i,4}+B_{\mathcal{P}}(S^{\theta_i})\right),
    \end{split}
\end{equation*}
where the last line is due to \eqref{eq:P_u_theta_w_bound}, \eqref{eq:P_u_theta_v_bound}, and \eqref{eq:P_u_theta_a_and_b_bound}. Generally, the bound is 
\begin{equation*}
    \left\|\nabla_{\theta_i}\ell_{a,\tau}^{R,0}\right\|_2^2\lesssim \frac{1}{N^{T}N^{I}M_{\theta}}(\max\{1,\left\|\theta_i\right\|_2\})^{p_{\mathcal{A}^{R,0}}},
\end{equation*}
since all the $\Lambda_0$, $B_{\mathcal{P}}$, $B_{\mathcal{P},w}$, $B_{\mathcal{P},v}$, $B_{\mathcal{P},b}$, $B_{\mathcal{P},a}$, $S^{\theta}$ are polynomially dependent on $\left\|\theta\right\|_2$.
The norms for the elements in $\nabla_{P}\ell$ are summarized in the Table \ref{tab:gradient_bounds}.
\begin{table}[htbp]
\centering
\caption{Bounds for the gradients of different loss terms.}
\label{tab:gradient_bounds}
\begin{tabular}{c c}
\hline
Bound & Notes \\
\hline
\(\displaystyle 
\left\|\nabla_{\theta_i}\ell_{a,\tau}^{R,r}\right\|_2^2
\lesssim 
\frac{1}{N^{T}N^{I}M_{\theta}}
(\max\{1, \left\|\theta_i\right\|_2\} )^{2(s+4+r)}
\)
& \(\displaystyle r=0,1\)
\\[1.2em]

\(\displaystyle 
\left\|\nabla_{\theta_i}\ell_{a}^{I,0,\alpha}\right\|_2^2
\lesssim 
\frac{1}{N^{I}M_{\theta}}
(\max\{1, \left\|\theta_i\right\|_2\} )^{2(s+2+|\alpha|)}
\)
& \(\displaystyle  |\alpha|\le 2\)
\\[1.2em]

\(\displaystyle 
\left\|\nabla_{\theta_i}\ell_{a}^{I,1,\beta}\right\|_2^2
\lesssim 
\frac{1}{N^{I}M_{\theta}}
(\max\{1, \left\|\theta_i\right\|_2\} )^{2(s+3+|\beta|)}
\)
& \(\displaystyle  |\beta|\le 1\)
\\[1.2em]

\(\displaystyle 
\left\|\nabla_{\theta_i}\ell_{b,\tau}^{B,r}\right\|_2^2
\lesssim 
\frac{1}{N^{T}N^{B}M_{\theta}}
(\max\{1, \left\|\theta_i\right\|_2\} )^{2(s+3+r)}
\)
& \(\displaystyle r=0,1,2\)
\\[1.2em]

\(\displaystyle 
\left\|\nabla_{\theta_i}\ell_{c,\tau}^{S,r}\right\|_2^2
\lesssim 
\frac{1}{N^{T}N^{S}M_{\theta}}
(\max\{1, \left\|\theta_i\right\|_2\} )^{2(s+2+r)}
\)
& \(\displaystyle r=1,2\)
\\[1.2em]

\(\displaystyle 
\left\|\nabla_{\kappa_j}\ell_{a,\tau}^{R,r}\right\|_2^2
\lesssim 
\frac{1}{N^{T}N^{I}M_{\kappa}}
(\max\{1, \left\|\kappa_j\right\|_2\} )^{2(s+2)}
\)
& \(\displaystyle r=0,1\)

\\
\hline
\end{tabular}
\end{table}

For two sets of parameters $P=(\theta,\kappa)$ and $\bar{P}=(\bar{\theta},\bar{\kappa})$, the Lipschitz bounds are summarized in the Table \ref{tab:gradient_lipschitz_bounds}.
\begin{table}[htbp]
\centering
\small
\caption{Lipschitz-type bounds for the gradients of different loss terms.}
\label{tab:gradient_lipschitz_bounds}
\begin{tabular}{c c}
\hline
Bound & Notes \\
\hline
\(\displaystyle 
\left\|\nabla_{\theta_i}\ell_{a,\tau}^{R,r}(P)
-\nabla_{\theta_i}\ell_{a,\tau}^{R,r}(\bar P)\right\|_2^2
\lesssim 
\frac{1}{N^{T}N^{I}M_{\theta}}
\left\|\theta_i-\bar\theta_i\right\|_2^2
\left(\max\{1, \|\theta_i\|_2,\|\bar\theta_i\|_2\}\right)^{2(s+3+r)}
\)
& \(\displaystyle  r=0,1\)
\\[1.4em]

\(\displaystyle 
\left\|\nabla_{\theta_i}\ell_{a}^{I,0,\alpha}(P)
-\nabla_{\theta_i}\ell_{a}^{I,0,\alpha}(\bar P)\right\|_2^2
\lesssim 
\frac{1}{N^{I}M_{\theta}}
\left\|\theta_i-\bar\theta_i\right\|_2^2
\left(\max\{1, \|\theta_i\|_2,\|\bar\theta_i\|_2\}\right)^{2(s+1+|\alpha|)}
\)
& \(\displaystyle |\alpha|\le 2\)
\\[1.4em]

\(\displaystyle 
\left\|\nabla_{\theta_i}\ell_{a}^{I,1,\beta}(P)
-\nabla_{\theta_i}\ell_{a}^{I,1,\beta}(\bar P)\right\|_2^2
\lesssim 
\frac{1}{N^{I}M_{\theta}}
\left\|\theta_i-\bar\theta_i\right\|_2^2
\left(\max\{1, \|\theta_i\|_2,\|\bar\theta_i\|_2\}\right)^{2(s+2+|\beta|)}
\)
& \(\displaystyle |\beta|\le 1\)
\\[1.4em]

\(\displaystyle 
\left\|\nabla_{\theta_i}\ell_{b,\tau}^{B,r}(P)
-\nabla_{\theta_i}\ell_{b,\tau}^{B,r}(\bar P)\right\|_2^2
\lesssim 
\frac{1}{N^{T}N^{B}M_{\theta}}
\left\|\theta_i-\bar\theta_i\right\|_2^2
\left(\max\{1, \|\theta_i\|_2,\|\bar\theta_i\|_2\}\right)^{2(s+2+r)}
\)
& \(\displaystyle r=0,1,2\)
\\[1.4em]

\(\displaystyle 
\left\|\nabla_{\theta_i}\ell_{c,\tau}^{S,r}(P)
-\nabla_{\theta_i}\ell_{c,\tau}^{S,r}(\bar P)\right\|_2^2
\lesssim 
\frac{1}{N^{T}N^{S}M_{\theta}}
\left\|\theta_i-\bar\theta_i\right\|_2^2
\left(\max\{1, \|\theta_i\|_2,\|\bar\theta_i\|_2\}\right)^{2(s+1+r)}
\)
& \(\displaystyle r=1,2\)
\\[1.4em]

\(\displaystyle 
\left\|\nabla_{\kappa_j}\ell_{a,\tau}^{R,r}(P)
-\nabla_{\kappa_j}\ell_{a,\tau}^{R,r}(\bar P)\right\|_2^2
\lesssim 
\frac{1}{N^{T}N^{I}M_{\kappa}}
\left\|\kappa_j-\bar\kappa_j\right\|_2^2
\left(\max\{1, \|\kappa_j\|_2,\|\bar\kappa_j\|_2\}\right)^{2(s+1)}
\)
& \(\displaystyle  r=0,1\)
\\
\hline
\end{tabular}
\end{table}

\subsection{Norms of $\nabla_P \ell$ and $\nabla_P L$}
By the Cauchy-Schwarz inequality and discarding the terms related to the PDE coefficients, we have 
\begin{equation}\label{eq:ell_theta_bound}
    \begin{split}
        \left\|\nabla_{\theta} \ell(P)\right\|_F^2=&\sum_{i=1}^{M_{\theta}}\left(\left\|\nabla_{w_i^{\theta}}\ell\right\|_F^2+\left\|\frac{\partial}{\partial v_i^{\theta}}\ell\right\|_2^2+\left\|\frac{\partial}{\partial b_i^{\theta}}\ell\right\|_2^2 + \left\|\frac{\partial }{\partial a_i^{\theta}} \ell\right\|_2^2\right)\\
        \lesssim & \sum_{i=1}^{M_{\theta}}\sum_{\mathcal P\in\mathcal C}\Big(\sup_{x\in\overline{\Omega},t\in[0,T]}\left\|\nabla_{w_i^{\theta}}\mathcal{P}u_{\theta}(x,t)\right\|_2^2+\sup_{x\in\overline{\Omega},t\in[0,T]}\left|\frac{\partial}{\partial v_i^\theta}\mathcal{P}u_{\theta}(x,t)\right|^2\\
        &\quad +\sup_{x\in\overline{\Omega},t\in[0,T]}\left|\frac{\partial}{\partial b_i^\theta}\mathcal{P}u_{\theta}(x,t)\right|^2+\sup_{x\in\overline{\Omega},t\in[0,T]}\left|\frac{\partial}{\partial a_i^\theta}\mathcal{P}u_{\theta}(x,t)\right|^2\Big)\\
        \lesssim & \Lambda_0(S^{\theta}) \sum_{\mathcal P\in \mathcal C}\left(B_{\mathcal P}(S^{\theta}) + \left(B_{\mathcal P}(S^{\theta})+B_{\mathcal P, w}(S^{\theta})+B_{\mathcal P,v}(S^{\theta})\right)S^{\theta,4}\right):=V_\theta(P;\mathcal{C}),
    \end{split}
\end{equation}
where the last line is due to the bounds \eqref{eq:P_u_theta_a_and_b_bound}, \eqref{eq:P_u_theta_w_bound}, and \eqref{eq:P_u_theta_v_bound} for $\mathcal P u_{\theta}$ and we have 
\[
V_{\theta}(P;\mathcal{C})\lesssim d^2\left(\max\{1,\max_{i\in\left\{1,\cdots,M_{\theta}\right\}}\left\|\theta_i\right\|_2\}\right)^{2(s+5)}.
\]
Similarly, we have 
\begin{equation}\label{eq:ell_kappa_bound}
    \begin{split}
        \left\|\nabla_{\kappa} \ell(P)\right\|_F^2=&\sum_{j=1}^{M_{\kappa}}\left(\left\|\nabla_{w_j^{\kappa}}\ell\right\|_{F}^2 + \left\|\frac{\partial }{\partial b_j^\kappa} \ell\right\|_2^2 + \left\|\frac{\partial}{\partial a_j^\kappa}\right\|_2^2\right)\\
        \lesssim & \sum_{j=1}^{M_\kappa}\left(\sup_{x\in\Omega}\left\|\nabla_{w_j^\kappa}f_{\kappa}(x)\right\|_2^2+\sup_{x\in\Omega}\left|\frac{\partial}{\partial b_j^\kappa}f_{\kappa}(x)\right|^2+\sup_{x\in\Omega}\left|\frac{\partial}{\partial a_j^\kappa}f_{\kappa}(x)\right|^2\right),\\
        \lesssim &\Lambda_0(S^{\kappa})(1+S^{\kappa,3}) :=V_\kappa(P)\lesssim \left(\max\{1,\max_{j\in\{1,\cdots, M_\kappa\}}\left\|\kappa_j\right\|_2\}\right)^{2(s+2)},
    \end{split}
\end{equation}
where the last line is due to the bounds \eqref{eq:f_derive_bound} for $f_\kappa$.
Therefore, 
\begin{equation}\label{eq:ell_P_bound}
    \left\|\nabla_P \ell(P)\right\|_F^2\leq \left\|\nabla_\theta \ell(P)\right\|_F^2 + \left\|\nabla_\kappa \ell(P)\right\|_F^2 \lesssim   V_\theta(P;\mathcal{C})+V_\kappa(P) =: V(P;\mathcal{C}),
\end{equation}
where $V(P;\mathcal{C})$ depends polynomially on $\left\|w_i^{\theta}\right\|_2$, $|v_i^\theta|$, $|b_i^\theta|$, $a_i^\theta$, $\left\|w_j^\kappa\right\|_2$, $|b_j^\kappa|$, and $|a_j^\kappa|$. 

For the term $L(P)=\frac{1}{2}\left\|\ell(P)\right\|_2^2$, by \eqref{eq:ell_theta_bound}, \eqref{eq:ell_kappa_bound} and \eqref{eq:ell_P_bound} we have
\begin{align}
    &\left\|\nabla_\theta L(P)\right\|_2^2\le \left\|\ell(P)\right\|_2^2\left\|\nabla_\theta\ell(P)\right\|_F^2\lesssim V_\theta(P;\mathcal{C})L(P),\label{eq:L_theta_bound}\\
    &\left\|\nabla_\kappa L(P)\right\|_2^2\le \left\|\ell(P)\right\|_2^2\left\|\nabla_\kappa\ell(P)\right\|_F^2\lesssim V_\kappa(P)L(P),\label{eq:L_kappa_bound}\\
    &\left\|\nabla_P L(P)\right\|_2^2\le \left\|\ell(P)\right\|_2^2\left\|\nabla_P\ell(P)\right\|_F^2\lesssim V(P;\mathcal{C})L(P).\label{eq:L_P_bound}
\end{align}

\subsection{The Lipschitz constants of $\ell(P)$ and $\nabla_{P}\ell(P)$}
For two parameters $P=(\theta,\kappa)$ and $\bar{P}=(\bar{\theta},\bar{\kappa})$, due to the bounds \eqref{eq:P_u_lip} and \eqref{eq:f_lip}, the loss vector $\ell(P)$ satisfies 
\begin{equation}\label{eq:ell_Lip}
    \begin{split}
        \left\|\ell(P)-\ell(\bar{P})\right\|_2^2\lesssim & \sum_{\mathcal{P}\in\mathcal C}\sup_{x\in\overline{\Omega},t\in[0,T]}\left|\mathcal Pu_{\theta}(x,t)-\mathcal P u_{\bar{\theta}}(x,t)\right|^2+\sup_{x\in\Omega}\left|f_{\kappa}(x)-f_{\bar{\kappa}}(x)\right|^2\\
        \lesssim & \left\|\theta-\bar{\theta}\right\|_2^2\sum_{\mathcal{P}\in\mathcal{C}}\Phi_{\mathcal P}^{(0)}(S^{\theta},S^{\bar{\theta}})+\left\|\kappa-\bar{\kappa}\right\|_2^2\Psi^{(0)}(S^{\kappa},S^{\bar{\kappa}}).
    \end{split}
\end{equation}

For the term $\nabla_{P}\ell(P)$, due to the bounds \eqref{eq:P_u_a_Lip}, \eqref{eq:P_u_b_Lip}, \eqref{eq:P_u_w_Lip}, and \eqref{eq:P_u_v_Lip} for $\mathcal{P}u_{\theta}-\mathcal{P}u_{\bar{\theta}}$, we have 
\begin{equation*}
    \begin{split}
        \left\|\nabla_\theta\ell(P)-\nabla_\theta\ell(\bar{P})\right\|_{F}^2 = &\sum_{i=1}^{M_{\theta}}\Big(\left\|\nabla_{w_i^{\theta}}\ell(P)-\nabla_{w_i^{\theta}}\ell(\bar{P})\right\|_{F}^2+\left\|\frac{\partial}{\partial v_i^\theta}\ell(P)-\frac{\partial}{\partial v_i^\theta}\ell(\bar{P})\right\|_2^2\\
        &\quad+\left\|\frac{\partial}{\partial b_i^\theta}\ell(P)-\frac{\partial}{\partial b_i^\theta}\ell(\bar{P})\right\|_2^2+\left\|\frac{\partial}{\partial a_i^\theta}\ell(P)-\frac{\partial}{\partial a_i^\theta}\ell(\bar{P})\right\|_2^2\Big)\\
        \lesssim & \sum_{i=1}^{M_{\theta}}\sum_{\mathcal P\in\mathcal C}\Big(\sup_{x\in\overline{\Omega},t\in[0,T]}\left\|\nabla_{w_i^{\theta}}\mathcal{P}u_{\theta}(x,t)-\nabla_{w_i^{\theta}}\mathcal{P}u_{\bar{\theta}}(x,t)\right\|_2^2\\
        &\quad+\sup_{x\in\overline{\Omega},t\in[0,T]}\left|\frac{\partial}{\partial v_i^\theta}\mathcal{P}u_{\theta}(x,t)-\frac{\partial}{\partial v_i^\theta}\mathcal{P}u_{\bar{\theta}}(x,t)\right|^2\\
        &\quad +\sup_{x\in\overline{\Omega},t\in[0,T]}\left|\frac{\partial}{\partial b_i^\theta}\mathcal{P}u_{\theta}(x,t)-\frac{\partial}{\partial b_i^\theta}\mathcal{P}u_{\bar{\theta}}(x,t)\right|^2\\
        &\quad +\sup_{x\in\overline{\Omega},t\in[0,T]}\left|\frac{\partial}{\partial a_i^\theta}\mathcal{P}u_{\theta}(x,t)-\frac{\partial}{\partial a_i^\theta}\mathcal{P}u_{\bar{\theta}}(x,t)\right|^2\Big)\\
        \lesssim & \frac{1}{M_{\theta}}\left\|\theta-\bar{\theta}\right\|_2^2\sum_{\mathcal P \in\mathcal C}\left(\Phi^{(1)}_{\mathcal P,w}(S^\theta,S^{\bar\theta})+\Phi^{(1)}_{\mathcal P,v}(S^\theta,S^{\bar\theta})+\Phi^{(1)}_{\mathcal P,b}(S^\theta,S^{\bar\theta})+\Phi^{(1)}_{\mathcal P,a}(S^\theta,S^{\bar\theta})\right).
    \end{split}
\end{equation*}
Let \(U_{\theta}(S^{\theta},S^{\bar{\theta}};\mathcal{C})\) be the summation term in the last line. Then we have 
\begin{equation}\label{eq:ell_theta_Lip}
    \left\|\nabla_{\theta}\ell(P)-\nabla_{\theta}\ell(\bar{P})\right\|_F^2\lesssim \frac{1}{M_{\theta}}\left\|\theta-\bar{\theta}\right\|_2^2 U_{\theta}(S^{\theta},S^{\bar{\theta}};\mathcal{C}).
\end{equation}
with
\begin{equation*}
    \begin{split}
        U_{\theta}(S^{\theta},S^{\bar{\theta}};\mathcal{C})
        \lesssim  & d^2\left(\max\{1,\max_{i\in\{1\cdots,M_{\theta}\}}\max\left\{\left\|\theta_i\right\|_2,\left\|\bar{\theta}_i\right\|_2\right\}\}\right)^{2(s+4)}.
    \end{split}
\end{equation*}
Similarly, due to the bounds \eqref{eq:f_w_Lip}, \eqref{eq:f_a_Lip}, and \eqref{eq:f_b_Lip} for $f_\kappa-f_{\bar{\kappa}}$, we have 
\begin{equation*}
    \begin{split}
        \left\|\nabla_\kappa\ell(P)-\nabla_\kappa\ell(\bar{P})\right\|_{F}^2 = &\sum_{j=1}^{M_{\kappa}}\Big(\left\|\nabla_{w_j^\kappa}\ell(P)-\nabla_{w_j^\kappa}\ell (\bar{P})\right\|_F^2+\left\|\frac{\partial}{\partial b_j^\kappa}\ell(P)-\frac{\partial}{\partial b_j^\kappa}\ell(\bar{P})\right\|_2^2\\
        &\quad +\left\|\frac{\partial}{\partial a_j^\kappa}\ell(P)-\frac{\partial}{\partial a_j^\kappa}\ell(\bar{P})\right\|_2^2\Big)\\
        \lesssim & \sum_{j=1}^{M_\kappa}\Big(\sup_{x\in\Omega}\left\|\nabla_{w_j^\kappa}f_{\kappa}(x)-\nabla_{w_j^\kappa}f_{\bar{\kappa}}(x)\right\|_2^2+\sup_{x\in\Omega}\left|\frac{\partial}{\partial b_j^\kappa}f_{\kappa}(x)-\frac{\partial}{\partial b_j^\kappa}f_{\bar{\kappa}}(x)\right|^2\\
        &\quad +\sup_{x\in\Omega}\left|\frac{\partial}{\partial a_j^\kappa}f_{\kappa}(x)-\frac{\partial}{\partial a_j^\kappa}f_{\bar{\kappa}}(x)\right|^2\Big)\\
        \lesssim & \frac{1}{M_\kappa}\left\|\kappa-\bar{\kappa}\right\|_2^2\left(\Psi^{(1)}_w(S^\kappa,S^{\bar\kappa})+\Psi^{(1)}_b(S^\kappa,S^{\bar{\kappa}})+\Psi^{(1)}_a(S^\kappa,S^{\bar\kappa})\right),
    \end{split}
\end{equation*}
Let \(U_\kappa(S^\kappa,S^{\bar\kappa})\) be the summation term in the last line. Then we have 
\begin{equation}\label{eq:ell_kappa_Lip}
    \left\|\nabla_\kappa\ell(P)-\nabla_{\kappa}\ell(\bar P)\right\|_F^2 \lesssim \frac{1}{M_\kappa}\left\|\kappa-\bar\kappa\right\|_2^2 U_{\kappa}(S^\kappa,S^{\bar\kappa}),
\end{equation}
with 
\[
U_\kappa(S^\kappa,S^{\bar\kappa})\lesssim \left(\max\{1,\max_{j\in\{1,\cdots,M_\kappa\}}\max\left\{\left\|\kappa_j\right\|_2,\left\|\bar{\kappa}_j\right\|_2\right\}\}\right)^{2(s+1)}.
\]

\section{Proofs in Section \ref{S:stability}} \label{S-A:stability}

\subsection{Proof of Lemma \ref{L:energy-est}}
The proof directly adapts the energy method derived for the zero Dirichlet boundary condition found in \cite[Chapter 7]{Evans:2022PDE}. 
% For the reader's convenience, we provide a self-contained simplified proof in Appendix \ref{S-A:stability}.
We use the convention \(u_t(x,t):=\partial_t u(x,t)\) and \(u_{tt}(x,t):=\partial_t^2 u(x,t)\). Let $v(x,t) = u_t(x,t)$ and \(p_{\max}=\|p(x)\|_{L^\infty(\Omega)}\). Then \(v(x,t)\) is the solution of the following PDE (in distributional sense): 
\begin{equation*}
\left\{
\begin{aligned}  
&v_{tt} - \Delta v - p(x)v = r_t(x,t) & (x,t) \in \Omega \times (0,T), \\  
&v(x,0) = v_0(x) := u_1(x) & x\in \Omega, \\ 
&v_t(x,0) = v_1(x) := \Delta u_0(x) + p(x)u_0(x) + r(x,0) & x\in \Omega, \\
&\partial_\nu v = q_t(x,t) &  (x,t) \in \partial\Omega \times (0,T).
\end{aligned}
\right.
\end{equation*}
Using the assumptions $u_0 \in H^2(\Omega)$, $p \in L^\infty(\Omega)$, and $r(\cdot,0) \in L^2(\Omega)$, the function $v_1(x) \in L^2(\Omega)$ satisfies
\begin{equation*}
\|v_1\|_{L^2(\Omega)}^2 \leq 3 \left( \|\Delta u_0\|_{L^2(\Omega)}^2 + p_{\max}^2\|u_0\|_{L^2(\Omega)}^2 + \|r(\cdot,0)\|_{L^2(\Omega)}^2 \right) \leq C\mathcal{I}_0^2.
\end{equation*}  

Define the standard energy functional \(E_0(t)\) for the original solution $u(x,t)$ as
\begin{equation*}
E_0(t) = \frac{1}{2} \int_\Omega \left( |u_t|^2 + |\nabla u|^2 \right) dx.
\end{equation*}
Similarly, define the energy functional \(E_0(t)\) for the time derivative $v(x,t) = u_t(x,t)$ as
\begin{equation*}
E_1(t) = \frac{1}{2} \int_\Omega \left( |v_t|^2 + |\nabla v|^2 \right) dx = \frac{1}{2} \int_\Omega \left( |u_{tt}|^2 + |\nabla u_t|^2 \right) dx.
\end{equation*}
Testing the original system \eqref{eq:pde_system} with $u_t$ and using Green's First Identity yields
\begin{equation*}
\int_\Omega u_{tt}u_t \, dx + \int_\Omega \nabla u \cdot \nabla u_t \, dx - \int_{\partial\Omega} \partial_\nu u \, u_t \, dS - \int_\Omega p(x)u u_t \, dx = \int_\Omega r u_t \, dx,
\end{equation*}
which simplifies to
\begin{equation*}
\frac{d}{dt}E_0(t) = \int_{\partial\Omega} q u_t \, dS + \int_\Omega p(x)u u_t \, dx + \int_\Omega r u_t \, dx.
\end{equation*}
Similarly, testing the PDE system for $v$ with $v_t = u_{tt}$ yields
\begin{equation*}
\frac{d}{dt}E_1(t) = \int_{\partial\Omega} q_t u_{tt} \, dS + \int_\Omega p(x)u_t u_{tt} \, dx + \int_\Omega r_t u_{tt} \, dx.
\end{equation*}
Integrating both identities from $0$ to $\tau \in [0,T]$ we get  
\begin{equation}\label{E:integral-est}
\begin{aligned}
    E_0(\tau) &= E_0(0) + \int_0^\tau \int_{\partial\Omega} q u_t \, dS dt + \int_0^\tau \int_\Omega p(x)u u_t \, dx dt + \int_0^\tau \int_\Omega r u_t \, dx dt, \\
    E_1(\tau) &= E_1(0) + \int_0^\tau \int_{\partial\Omega} q_t u_{tt} \, dS dt + \int_0^\tau \int_\Omega p(x)u_t u_{tt} \, dx dt + \int_0^\tau \int_\Omega r_t u_{tt} \, dx dt.
\end{aligned}
\end{equation}
Next, we estimate the right‑hand side of the above inequalities, taking the second one as an illustrative example. For the interior terms, Cauchy-Schwarz inequality directly implies  
\begin{equation*}
\begin{gathered}
\int_0^\tau \int_\Omega p(x)u_t u_{tt} \, dx dt \leq p_{\max} \int_0^\tau \left( \frac{1}{2}\|u_t\|_{L^2(\Omega)}^2 + \frac{1}{2}\|u_{tt}\|_{L^2(\Omega)}^2 \right) dt \leq p_{\max} \int_0^\tau \left( E_0(t) + E_1(t) \right) dt, \\
\int_0^\tau \int_\Omega r_t u_{tt} \, dx dt \leq \frac{1}{2}\int_0^\tau \|r_t\|_{L^2(\Omega)}^2 dt + \frac{1}{2}\int_0^\tau \|u_{tt}\|_{L^2(\Omega)}^2 dt \leq \frac{1}{2}\int_0^\tau \|r_t\|_{L^2(\Omega)}^2 dt + \frac{1}{2}\int_0^\tau E_1(t) dt.   
\end{gathered}
\end{equation*}
For the boundary term, we first have by the trace theorem \(\|\partial_t u(\cdot,t)\|_{L^2(\partial\Omega)}^2
\le C\|\partial_t u(\cdot,t)\|_{H^1(\Omega)}^2 \le C\mathcal{E}(t)\) with \(\mathcal{E}(t) = E_0(t)+E_1(t)\). Integration by parts in time gives
\begin{align*}
\int_0^\tau
\int_{\partial\Omega}
\partial_t q\,\partial_{tt}u\,dS\,dt
=
\int_{\partial\Omega}
\partial_t q(\cdot,\tau)\,
\partial_t u(\cdot,\tau)\,dS
-
\int_{\partial\Omega}
\partial_t q(\cdot,0)\,u_1\,dS
-
\int_0^\tau
\int_{\partial\Omega}
\partial_{tt} q\,\partial_t u\,dS\,dt.
\end{align*}
By the H\"older inequality, we have the following estimates
\begin{gather*}
\left| \int_{\partial\Omega} \partial_t q(\cdot,\tau) \partial_t u(\cdot,\tau)\,dS \right|
\le C_\epsilon \|\partial_t q(\cdot,\tau)\|_{L^2(\partial\Omega)}^2 + \epsilon \mathcal E(\tau),  \\
\left| \int_{\partial\Omega} \partial_t q(\cdot,0)u_1\,dS \right| 
\le \frac{1}{2} \|\partial_t q(\cdot,0)\|_{L^2(\partial\Omega)}^2 +
\frac{1}{2} \|u_1\|_{H^1(\Omega)}^2, \\
\left| \int_0^\tau \int_{\partial\Omega} \partial_t^2 q\,\partial_tu\,dS\,dt \right|
\le \frac{1}{2} \int_0^T \|\partial_t^2q(\cdot,t)\|_{L^2(\partial\Omega)}^2\,dt
+ \frac{1}{2} \int_0^\tau\mathcal E(t)\,dt.
\end{gather*}
The Sobolev embedding \(H^1(0,T;L^2(\partial\Omega)) \hookrightarrow C([0,T];L^2(\partial\Omega))\) implies 
\[\sup_{0\le t\le T} \|\partial_tq(\cdot,t)\|_{L^2(\partial\Omega)}^2
\le C_T \int_0^T \Bigl( \|\partial_tq(\cdot,t)\|_{L^2(\partial\Omega)}^2 + \|\partial_t^2q(\cdot,t)\|_{L^2(\partial\Omega)}^2 \Bigr)\,dt.\]
Combining the above estimates, we get the following inequality for the boundary term 
\begin{align*}
\left| \int_0^\tau \int_{\partial\Omega} \partial_tq\,\partial_t^2u\,dS\,dt \right| 
\le \epsilon \mathcal E(\tau) + C \int_0^\tau\mathcal E(t)\,dt + C \|u_1\|_{H^1(\Omega)}^2 + C_T \int_0^T \Bigl(
\|\partial_tq\|_{L^2(\partial\Omega)}^2 + \|\partial_t^2q\|_{L^2(\partial\Omega)}^2 \Bigr)\,dt.    
\end{align*}
Therefore, the integral equation \eqref{E:integral-est} for \(E_1(\tau)\) yields
\[  E_1(\tau) \leq  \epsilon \mathcal E(\tau) + C_T \left( \mathcal{I}_0^2 + \int_0^\tau  \|r\|_{L^2(\Omega)}^2 + \|r_t\|_{L^2(\Omega)}^2 + \|q\|_{L^2(\partial\Omega)}^2 + \|q_t\|_{L^2(\partial\Omega)}^2 + \|q_{tt}\|_{L^2(\partial\Omega)}^2 ~ dt
+ \int_0^\tau  \mathcal{E}(t) dt \right). \]
By a similar estimate for \(E_0(t)\) and combining the two estimates together, we finally obtain an integral inequality:
\begin{equation*}
\begin{aligned}
\mathcal{E}(\tau) \leq C_T \left( \mathcal{I}_0^2 + \int_0^\tau \|r\|_{L^2(\Omega)}^2 + \|r_t\|_{L^2(\Omega)}^2 + \|q\|_{L^2(\partial\Omega)}^2 + \|q_t\|_{L^2(\partial\Omega)}^2 + \|q_{tt}\|_{L^2(\partial\Omega)}^2 ~ dt
+ \int_0^\tau   \mathcal{E}(\tau) ~ dt \right).
\end{aligned}
\end{equation*}
Note that \(\|u_t(\cdot,t)\|_{L^2(\Omega)}+\|u_{tt}(\cdot,t)\|_{L^2(\Omega)}\leq \mathcal{E}(t)\) for any \(t\in[0,T]\). The final conclusion is then obtained by applying Gr\"{o}nwall's inequality to \(\mathcal{E}(\tau)\).

\subsection{Proof of Proposition \ref{P:PDE_estimate}}
Since the networks \(u_\theta\) and \(f_\kappa\) satisfy \(L^{\mathrm{exp}}(u_\theta,f_\kappa)\leq \delta^2\), we can write 
\begin{equation*}
\left\{
    \begin{aligned}
        &\LL u_\theta(x,t) = f_\kappa(x)R(x,t)+\delta(x,t), & (x,t) \in\Omega\times (0,T),\\
        &u_\theta(x,0)=u_0^\epsilon(x) + \delta_{u_0}(x),~ \partial_t u_\theta(x,0)=u_1^\epsilon(x) + \delta_{u_1}(x), & x\in \Omega,\\
        &\partial_\nu u_\theta(x,t)=q^\epsilon(x,t) + \delta_q(x,t), & (x,t) \in\partial\Omega\times (0,T),\\
        &\partial_t u_\theta(x,t)=\psi_1^\epsilon(x,t) + \delta_{\psi_1}(x,t),~ \partial_t^2 u_\theta(x,t)=\psi_2^\epsilon(x,t) + \delta_{\psi_2}(x,t), & (x,t) \in\Omega_s\times (0,T),\\
    \end{aligned}
\right.
\end{equation*}
where the terms like \(\delta(x,t)\) are the disturbance of the PDE as the expected risk is not exactly zero given the optimization error and generalization error. 
Let \(\wt{u}_0(x)=u_0(x)-u_0^\epsilon(x)-\delta_{u_0}(x)\). 
Similar definition and inequality holds for \(\wt{u}_1(x)\), \(\wt{q}(x,t)\) and also the data fitting terms \(\wt{\psi}_1(x,t)=\partial_t u_{\mathrm{tr}}(x,t) - \psi_1^\epsilon(x,t) - \delta_{\psi_1}(x,t)\), \(\wt{\psi}_2(x,t)=\partial_t^2 u_{\mathrm{tr}}(x,t) - \psi_2^\epsilon(x,t) - \delta_{\psi_2}(x,t)\) in \(\Omega_s\times (0,T)\). Let \(\wt{u}(x,t)=u_{\mathrm{tr}}(x,t)-u_\theta(x,t)\) and \(\wt{f}(x)=f_{\mathrm{tr}}(x)-f_\kappa(x)\). Since \(u_{\mathrm{tr}}(x,t)\) and \(f_{\mathrm{tr}}(x)\) are the solutions of the original PDE, we have 
\begin{equation*}
\left\{
    \begin{aligned}
        &\LL \wt{u}(x,t) = \wt{f}(x)R(x,t)+\delta(x,t), & (x,t)\in\Omega\times (0,T),\\
        &\wt{u}(x,0)=\wt{u}_0(x), ~\partial_t \wt{u}(x,0)=\wt{u}_1(x), & x\in\Omega,\\
        &\partial_\nu \wt{u}(x,t)=\wt{q}(x,t), & (x,t)\in\partial\Omega\times (0,T),\\
        &\partial_t \wt{u}(x,t)=\wt{\psi}_1(x,t), ~\partial_t^2 \wt{u}(x,t)=\wt{\psi}_2(x,t), & (x,t)\in\Omega_s\times (0,T).
    \end{aligned}
\right.
\end{equation*}
Let \(v(x,t)\) be the solution of the following hyperbolic PDE:
\begin{equation*}
\left\{
    \begin{aligned}
        &\LL v(x,t) = \delta(x,t), & (x,t)\in \Omega\times (0,T),\\
        &v(x,0)=\wt{u}_0(x), ~\partial_t v(x,0)=\wt{u}_1(x), & x\in\Omega,\\
        &\partial_\nu v(x,t)=\wt{q}(x,t), & (x,t)\in \partial\Omega\times (0,T).
    \end{aligned}
\right.
\end{equation*}
Note that \(\delta(x,t)=\LL u_\theta(x,t) - f_\kappa(x)R(x,t)\) which implies \(\|\delta(x,t)\|_{H^1(0,T; L^2(\Omega))}\leq \delta\) as \(L^{\mathrm{exp}}(u_\theta,f_\kappa)\leq \delta^2\). Moreover, we have 
\(\|\wt{u}_0(x)\|_{H^2(\Omega)} \leq \|u_0(x)-u_0^\epsilon(x)\|_{H^2(\Omega)} + \|\delta_{u_0}(x)\|_{H^2(\Omega)} \leq \epsilon + \delta\), and also \(\|\wt{u}_1(x)\|_{H^1(\Omega)} \leq \epsilon + \delta, \|\wt{q}(x,t)\|_{H^2(0,T; L^2(\partial\Omega))} \leq \epsilon + \delta\).
By Lemma \ref{L:energy-est}, we have
\begin{align*}
    \|\partial_t v(x,t)\|_{L^2(\Omega\times(0,T))} + \|\partial_{tt} v(x,t)\|_{L^2(\Omega\times(0,T))} 
    \leq  C_T \left( \mathcal{I}_0 + \|\delta(x,t)\|_{H^1(0,T;L^2(\Omega))} + \|\wt{q}(x,t)\|_{H^2(0,T;L^2(\Omega))} \right)
\end{align*}
where the constant \(C_T\) depends on \(\Omega,T\) and \(\|p(x)\|_{L^\infty}\) and the \(\mathcal{I}_0\) is the initial data norm given by
\[ \mathcal{I}_0 = \|\wt{u}_0(x)\|_{H^2(\Omega)} + \|\wt{u}_1(x)\|_{H^1(\Omega)}. \]
Therefore we have \(\|\partial_t v(x,t)\|_{L^2(\Omega\times(0,T))} + \|\partial_{tt} v(x,t)\|_{L^2(\Omega\times(0,T))}\lesssim \epsilon + \delta\). Note that the difference \(\wt{u}-v\) satisfies 
\begin{equation*}
\left\{
    \begin{aligned}
        &\LL [\wt{u}-v](x,t) = \wt{f}(x)R(x,t), & (x,t)\in \Omega\times (0,T),\\
        &[\wt{u}-v](x,0)=0, ~\partial_t [\wt{u}-v](x,0)=0, & x\in \Omega,\\
        &\partial_\nu [\wt{u}-v](x,t)=0, & (x,t)\in\partial\Omega\times (0,T),\\
        &\partial_t [\wt{u}-v](x,t)=\wt{\psi}_1(x,t)-\partial_t v(x,t), & (x,t)\in \Omega_s\times (0,T), \\
        &\partial_t^2 [\wt{u}-v](x,t)=\wt{\psi}_2(x,t)-\partial_t^2 v(x,t), & (x,t)\in \Omega_s\times (0,T).
    \end{aligned}
\right.
\end{equation*}
The conclusion then follows directly from Lemma \ref{L:Inv-stab} via the following inequality: 
\begin{align*}
    \|\wt{f}(x)\|_{L^2(\Omega)}\lesssim & \left\|\wt{\psi}_1(x,t)-\partial_t v(x,t)\right\|_{L^2(\Omega_s\times(0,T))}+\left\|\wt{\psi}_2(x,t)-\partial_t^2 v(x,t)\right\|_{L^2(\Omega_s\times (0,T))} \\\lesssim & \left\|\wt{\psi}_1(x,t)\right\|_{L^2(\Omega_s\times(0,T))} + \left\|\partial_t v(x,t)\right\|_{L^2(\Omega\times(0,T))} + \left\|\wt{\psi}_2(x,t)\right\|_{L^2(\Omega_s\times(0,T))} + \left\|\partial_t^2 v(x,t)\right\|_{L^2(\Omega\times(0,T))}.
\end{align*}

\section{Proofs in Section \ref{S:convergence}} \label{S-A:convergence}

\subsection{Proof of Lemma \ref{L:inf-Gram}}\label{subse:proof_inf_Gram}

    We need first prove the existence of the limit and then show the limit is indeed the infinite Gram matrix. Note that each term in \(G\) is given by \((\nabla_P \ell_1(z_1))(\nabla_P \ell_2(z_2))^{\mathrm{T}}\) with \(\ell_1\) and \(\ell_2\) representing one of the types of losses while \(z_1\) and \(z_2\) denoting some temporal-spatial sampling points. Moreover, we can write \(\ell_i(z_i)=\AA_i u_{\theta}(z_i) + \BB_i f_{\kappa}(z_i^x)\) where \(z_i^x\) represents the spatial part of \(z_i\) and \(\AA_i\) denotes some linear temporal-spatial differential operator while \(\BB_i\) some linear spatial operator for \(i=1,2\).
    Under this notation, each element in \(G\) has the form 
    \begin{align*}
        (\nabla_P \ell_1(z_1))(\nabla_P \ell_2(z_2))^{\mathrm{T}} =& (\nabla_\theta \ell_1(z_1))(\nabla_\theta \ell_2(z_2))^{\mathrm{T}} + (\nabla_\kappa \ell_1(z_1))(\nabla_\kappa \ell_2(z_2))^{\mathrm{T}}  \\ 
        =& (\nabla_\theta \AA_1 u_{\theta}(z_1))(\nabla_\theta \AA_2 u_{\theta}(z_2))^{\mathrm{T}} + (\nabla_\kappa \BB_1 f_{\kappa}(z_1^x))(\nabla_\kappa \BB_2 f_{\kappa}(z_2^x))^{\mathrm{T}}.
    \end{align*}
    The first term \((\nabla_\theta \AA_1 u_{\theta}(z_1))(\nabla_\theta \AA_2 u_{\theta}(z_2))^{\mathrm{T}}\) is the DNTK at the two pairs \((z_1,\AA_1)\) and \((z_2,\AA_2)\). By \cite{JinWu:2026DNTK}, when the network \(u_{\theta}\) becomes infinitely wide, the limit in probability exists and is given by 
    \begin{align*}
        &\lim_{M_\theta\to\infty} (\nabla_\theta \AA_1 u_{\theta}(z_1))(\nabla_\theta \AA_2 u_{\theta}(z_2))^{\mathrm{T}} 
        \overset{p}{\longrightarrow} \\
        &  \hspace{2cm} \E_{u\sim\mathcal{N}(0,I_{d+1}),b\sim\mathcal{N}(0,1)}
        \left[ \AA_1\left( \nabla_{a,u,b} \Big( a\sigma(u\cdot z_1+b) \Big)  \right)\cdot 
        \AA_2\left( \nabla_{a,u,b} \Big( a\sigma(u\cdot z_2+b) \Big)  \right)\right].
    \end{align*}
    On the other hand, by changing the order of derivatives we have 
    \begin{equation}\label{E:AA-network}
    \begin{aligned}
        \nabla_\theta \AA_1 u_{\theta}(z_1) =& \nabla_\theta \AA_1\left(\frac{1}{\sqrt{M_{\theta}}}\sum_{i=1}^{M_\theta}a_i^{\theta}\sigma\left(w_i^{\theta}\cdot z_1^x +v_i^{\theta} z_1^t + b_i^{\theta}\right)\right) \\
        =& \frac{1}{\sqrt{M_{\theta}}} \AA_1 \left( \sum_{i=1}^{M_\theta}\nabla_\theta \Big(a_i^{\theta}\sigma\left(w_i^{\theta}\cdot z_1^x +v_i^{\theta} z_1^t + b_i^{\theta}  \right) \Big) \right).
    \end{aligned}    
    \end{equation}
    With \(\theta_i=\{a_i^{\theta},w_i^{\theta},v_i^{\theta},b_i^{\theta}\}\), we have by the i.i.d. initialization of parameters, 
    \begin{equation}\label{E:inf-term}
    \begin{aligned}
        &\E_P\left[ (\nabla_\theta \AA_1 u_{\theta}(z_1))(\nabla_\theta \AA_2 u_{\theta}(z_2))^{\mathrm{T}} \right] \\
        =& \frac{1}{M_\theta} \E_\theta \left[ \AA_1 \left( \sum_{i=1}^{M_\theta}\nabla_\theta \Big(a_i^{\theta}\sigma\left(w_i^{\theta}\cdot z_1^x +v_i^{\theta} z_1^t + b_i^{\theta}  \right) \Big) \right) \cdot \AA_2 \left( \sum_{i=1}^{M_\theta}\nabla_\theta \Big(a_i^{\theta}\sigma\left(w_i^{\theta}\cdot z_2^x +v_i^{\theta} z_2^t + b_i^{\theta}  \right) \Big) \right) \right] \\
        =& \E_{\theta_i} \left[ \AA_1 \left( \nabla_{\theta_i} \Big(a_i^{\theta}\sigma\left(w_i^{\theta}\cdot z_1^x +v_i^{\theta} z_1^t + b_i^{\theta}  \right) \Big) \right) \cdot \AA_2 \left( \nabla_{\theta_i} \Big(a_i^{\theta}\sigma\left(w_i^{\theta}\cdot z_2^x +v_i^{\theta} z_2^t + b_i^{\theta}  \right) \Big) \right) \right],
    \end{aligned}    
    \end{equation}
    which equals the limit above as \((w_i^{\theta},v_i^{\theta})\sim\mathcal{N}(0,I_{d+1})\).  
    Moreover, the same arguments hold for the second term, and we have 
    \begin{align*}
         \E_P\left[ (\nabla_P \BB_1 f_{\kappa}(z_1^x))(\nabla_P \BB_2 f_{\kappa}(z_2^x))^{\mathrm{T}}  \right]  = \E_{\kappa_j} \left[ \BB_1 \left( \nabla_{\kappa_j} \Big(a_j^{\kappa}\sigma\left(w_j^{\kappa}\cdot z_1^x + b_j^{\kappa}  \right) \Big) \right) \cdot \BB_2 \left( \nabla_{\kappa_j} \Big(a_j^{\kappa}\sigma\left(w_j^{\kappa}\cdot z_2^x  + b_j^{\kappa}  \right) \Big) \right) \right]
    \end{align*}
    Thus we finish the equality between infinite-width limit and the expectation of the finite Gram matrix.

    Next, we consider the positivity of the infinite Gram matrix \(G^\infty = G^\infty_\theta+G^\infty_\kappa\) with \(G^\infty_\theta=\E_\theta\left[(\nabla_\theta \ell)(\nabla_\theta \ell)^{\mathrm{T}}\right]\) and \(G^\infty_\kappa=\E_\kappa\left[(\nabla_\kappa \ell)(\nabla_\kappa \ell)^{\mathrm{T}}\right]\). Note that each element in \(G^\infty_\theta\) has the form \eqref{E:inf-term}. Let \( \phi_{\theta_i}(x,t) = a_i^{\theta}\sigma\left(w_i^{\theta}\cdot x +v_i^{\theta} t + b_i^{\theta}  \right)\). Given test vector \(w=\left( (w^{R,r})^{\mathrm{T}} ~~ (w^{I,r,\alpha_r})^{\mathrm{T}} ~~ (w^{B,r})^{\mathrm{T}} ~~ (w^{S,r})^{\mathrm{T}} \right)^{\mathrm{T}}\) with each component having the length as in equation \eqref{E:types-loss_vec}, the inner product induced by \(G^\infty_\theta\) is given by
    \begin{align*}
        w^{\mathrm{T}} G^\infty_\theta w =& \E_{\theta_i} \left[ \left\| \sum_{r,a,\tau} w^{R,r}_{a,\tau}\AA^{R,r}  \nabla_{\theta_i}\phi_{\theta_i}(x_a,t_\tau) + \sum_{r,\alpha_r,a} w^{I,r,\alpha_r}_{a}\AA^{I,r,\alpha_r}  \nabla_{\theta_i}\phi_{\theta_i}(x_a,0)  \right.\right. \\
        & \hspace{2cm} \left.\left. + \sum_{r,b,\tau} w^{B,r}_{b,\tau}\AA^{B,r}  \nabla_{\theta_i}\phi_{\theta_i}(x_b,t_\tau) + \sum_{r,c,\tau} w^{S,r}_{c,\tau}\AA^{S,r} \nabla_{\theta_i}\phi_{\theta_i}(x_{c},t_\tau)  \right\|^2_2 \right] \\
        \geq & \E_{\theta_i} \left[ \left\| \sum_{r,a,\tau} w^{R,r}_{a,\tau}\AA^{R,r}  \sigma_{\theta_i}(x_a,t_\tau) + \sum_{r,\alpha_r,a} w^{I,r,\alpha_r}_{a}\AA^{I,r,\alpha_r}  \sigma_{\theta_i}(x_a,0)  \right.\right. \\
        & \hspace{2cm} \left.\left. + \sum_{r,b,\tau} w^{B,r}_{b,\tau}\AA^{B,r}  \sigma_{\theta_i}(x_b,t_\tau) + \sum_{r,c,\tau} w^{S,r}_{c,\tau}\AA^{S,r} \sigma_{\theta_i}(x_{c},t_\tau)  \right\|^2_2 \right],
    \end{align*}
    where \(\AA^{R,r}=\sqrt{\frac{\lambda^{R,r}}{N^{T}N^{I}}}\partial_t^r(\partial_t^2-\Delta-p)\) corresponding the operator in \(\ell^{R,r}\) on \(u_\theta\) and the same for others, while \(\sigma_{\theta_i}(x,t) = \sigma\left(w_i^{\theta}\cdot x +v_i^{\theta} t + b_i^{\theta}  \right)\) in second line and the inequality holds by only considering the gradient with respect to \(a_i^\theta\), namely \(\nabla_{a^\theta_i}\) in the integrand. Similarly, for the matrix \(G^\infty_\kappa\), we have 
    \begin{align*}
        w^{\mathrm{T}} G^\infty_\kappa w \geq \E_{\kappa_j} \left[ \left\| \sum_{r,a,\tau} w^{R,r}_{a,\tau}\sqrt{\frac{\lambda^{R,r}}{N^{T}N^{I}}} \sigma(w^{\kappa}_j\cdot x_a + b^{\kappa}_j)  \right\|^2_2 \right].
    \end{align*}
    Suppose \(w^{\mathrm{T}} G^\infty w=0\), then we must have both \(w^{\mathrm{T}} G^\infty_\theta w=0\) and \(w^{\mathrm{T}} G^\infty_\kappa w=0\). Let \(\wt{a}\) be the index of the sampling points \(X^I\setminus X^S\) and similar to \(\wt{c}\) while \(c^*\) the index of \(X^I\cap X^S\). Note that positivity also hinges on the sampling point distribution, such as pairwise distinct or pairwise non-parallel \cite{JinWu:2026DNTK}. In addition, the sampling points \((x_a,0)\) in the initial condition coincide with those in the PDE residual if there is some \(t_\tau=0\). To maintain generality, we assume throughout that some \(t_\tau=0\) does occur. By separating the sum \(\sum_{a,\tau}\) and \(\sum_{c,\tau}\) into cases \(t_\tau=0\) and \(t_\tau>0\), we have (with \(r=0,1\) if not specified in the summation \(\sum\))
    \begin{align*}
        w^{\mathrm{T}} G^\infty_\theta w \geq & \E_{\theta_i} \left[ \left\| \sum_{\wt{a},\tau,t_\tau>0} \Big(\sum_{r} w^{R,r}_{\wt{a},\tau}\AA^{R,r}\Big) \sigma_{\theta_i}(x_{\wt{a}},t_\tau) \right.\right. \\
        & \hspace{1cm} + \sum_{\wt{a},t_\tau=0} \Big(\sum_{r} w^{R,r}_{\wt{a},\tau}\AA^{R,r} + \sum_{r,\alpha_r} w_{\wt{a}}^{I,r,\alpha_r}\AA^{I,r,\alpha_r}\Big)\sigma_{\theta_i}(x_{\wt{a}},0) \\
        & \hspace{1cm}  + \sum_{b,\tau} \Big( \sum_{r=0,1,2} w^{B,r}_{b,\tau}\AA^{B,r} \Big) \sigma_{\theta_i}(x_b,t_\tau) + \sum_{\wt{c},\tau} \Big(\sum_{r=1,2} w^{S,r}_{\wt{c},\tau}\AA^{S,r}\Big) \sigma_{\theta_i}(x_{\wt{c}},t_\tau) \\ 
        & \hspace{1cm} +  \sum_{c^*,\tau,t_\tau>0} \Big(\sum_{r} w^{R,r}_{c^*,\tau}\AA^{R,r} + \sum_{r=1,2}  w^{S,r}_{c^*,\tau}\AA^{S,r} \Big)\sigma_{\theta_i}(x_{c^*},t_\tau) \\
        & \hspace{1cm} + \left.\left.  \sum_{c^*,t_\tau=0} \Big( \sum_{r} w^{R,r}_{c^*,\tau}\AA^{R,r} + \sum_{r,\alpha_r} w_{c^*}^{I,r,\alpha_r}\AA^{I,r,\alpha_r} + \sum_{r=1,2}  w^{S,r}_{c^*,\tau}\AA^{S,r} \Big)\sigma_{\theta_i}(x_{c^*},0) \right\|^2_2 \right].
    \end{align*}
     In above sum, all the sampling point are classified so that they are pairwise distinct. By \cite{JinWu:2026DNTK}, \(w^{\mathrm{T}} G^\infty_\theta w=0\) implies each pair \((x,t)\) lies in the the zero set of the operator in front of it, where the zero set of an operator is defined as the intersection of the zero set of all its coefficients. Therefore, each \(w^{R,r}_{\wt{a},\tau}\) in the sum \(\sum_{\wt{a},\tau,t_\tau>0}\) equals to zero as the zero set of \(\AA^{R,r}\) is empty. 
     Similarly, all the \(w^{R,r}_{\wt{a},\tau}\) and \(w_{\wt{a}}^{I,r,\alpha_r}\) in \(\sum_{\wt{a},t_\tau=0}\) and all the \(w^{S,r}_{\wt{c},\tau}\) in \(\sum_{\wt{c},\tau}\) are zero. Note that the normal \(\nu(x)\) does not vanish on the \(C^2\)-continuous boundary. Thus all the \(w^{B,r}_{b,\tau}\) in \(\sum_{b,\tau}\) are zero. Moreover, all the \(w_{c^*,\tau}^{R,r}\) and \(w_{c^*,\tau}^{S,r}\) in \(\sum_{c^*,\tau,t_\tau>0}\) are zero since \(\sum_{r} w^{R,r}_{c^*,\tau}\AA^{R,r} + \sum_{r=1,2}  w^{S,r}_{c^*,\tau}\AA^{S,r}=0\) while there is no spatial derivative term in the operators \(\AA^{S,r}\), and similarly all the \(w^{R,1}_{c^*,\tau}\) in \(\sum_{c^*,t_\tau=0}\) are zero.
     Therefore, we have obtained that the coefficients \(w^{R,r}_{a,\tau}\) for all \(r,\tau\), except \(w^{R,0}_{c^*,\tau}\) with \(t_\tau=0\), are zero. Now, we can derive all the \(w^{R,0}_{c^*,\tau}\) also vanish from the inequality for the matrix \(G^\infty_\kappa\): 
     \begin{align*}
         0 = w^{\mathrm{T}} G^\infty_\kappa w & \geq \E_{\kappa_j} \left[ \left\| \sum_{a} \left( \sum_{r,\tau}w^{R,r}_{a,\tau}\sqrt{\frac{\lambda^{R,r}}{N^{T}N^{I}}} \right) \sigma(w^{\kappa}_j\cdot x_a + b^{\kappa}_j) \right\|^2_2 \right] \\
         & = \E_{\kappa_j} \left[ \left\| \sum_{c^*} \left( \sum_{t_\tau=0}w^{R,0}_{c^*,\tau}\sqrt{\frac{\lambda^{R,r}}{N^{T}N^{I}}} \right) \sigma(w^{\kappa}_j\cdot x_{c^*} + b^{\kappa}_j) \right\|^2_2 \right].
     \end{align*}
     This in turn implies all the elements \(w_{c^*}^{I,r,\alpha_r}\) and \(w_{c^*,\tau}^{S,r}\) in the sum \(\sum_{c^*,t_\tau=0}\) are zero from \(w^{\mathrm{T}} G^\infty_\theta w=0\). Therefore, we have obtained that the test vector \(w\) vanishes from \(w^{\mathrm{T}} G^\infty w=0\), and thus the positivity of \(G^\infty\).

\subsection{Proofs in Subsection \ref{subse:init}}
The proofs of the initialization estimates rely heavily on concentration inequalities of sub-Weibull random variables. In short, a sub-Weibull\((\alpha)\) random variable \(X\) has finite \(\psi_\alpha\)-Orlicz norm: \(\|X\|_{\psi_\alpha}<\infty\), with \(\psi_\alpha := \exp(x^\alpha) - 1\) and \(\|X\|_{\psi_\alpha} := \inf\left\{\epsilon > 0 : 
\mathbb{E}\left[\psi_\alpha\left(\frac{|X|}{\epsilon}\right)\right] \leq 1\right\}\). For example, bounded random variables are sub-Weibull\((\alpha)\) for all \(\alpha>0\) while \(u^{2k}\) for \(u\sim \mathcal{N}(0,1)\) is sub-Weibull(\(\frac{1}{k}\)). We refer to \cite{Vladimirova2020} for other properties of sub-Weibull variables. The following concentration inequality is crucial for the proof of lemmas in Section \ref{S:convergence}.

\begin{lemma}[{\cite[Theorem 3.1]{Kuchibhotla2022}}]\label{L:Concen}
If $X_1, \cdots, X_n$ are independent mean zero random variables with $\|X_i\|_{\psi_\alpha} < \infty$ for all $1 \leq i \leq n$ and some $\alpha > 0$,  then for any vector $a = (a_1, \cdots, a_n) \in \mathbb{R}^n$, the following bound holds:
\begin{align*}
	\mathbb{P}\left(\left|\sum_{i=1}^{n} a_i X_i\right| \geq 2eC(\alpha) \|b\|_2 \sqrt{t} + 2eL_n^*(\alpha) t^{\frac1\alpha} \|b\|_{\beta(\alpha)}\right) &\leq 2e^{-t}, \quad \forall t \geq 0,
\end{align*}
where $b = (a_1 \|X_1\|_{\psi_\alpha}, \cdots, a_n \|X_n\|_{\psi_\alpha}) \in \mathbb{R}^n$,
\[
C(\alpha) := \max\{\sqrt{2}, 2^{\frac1\alpha}\} \times \begin{cases} 
	\sqrt{8}e^3(2\pi)^{\frac14}e^{\frac{1}{24}}\left(\frac{e^{\frac{2}{e}}}{\alpha}\right)^{\frac{1}{\alpha}}, & \text{if } \alpha < 1, \\
	4e + 2(\ln 2)^{\frac{1}{\alpha}}, & \text{if } \alpha \geq 1,
	\end{cases}
	\]
	and for $\beta(\alpha) = \infty$ when $\alpha \leq 1$ and $\beta(\alpha) = 
	\frac{\alpha}{\alpha-1}$ when $\alpha > 1$, and the quantity $L_n^*(\alpha) = L_n(\alpha)C(\alpha)\frac{\|b\|_2}{\|b\|_{\beta(\alpha)}}$ with
	\[
	L_n(\alpha) := \frac{4^{\frac{1}{\alpha}}}{\sqrt{2}\|b\|_2} \times \begin{cases} 
	\|b\|_{\beta(\alpha)}, & \text{if } \alpha < 1, \\
	\frac{4e\|b\|_{\beta(\alpha)}}{C(\alpha)}, & \text{if } \alpha \geq 1.
	\end{cases}
	\]
\end{lemma}

\subsubsection{Proof of Lemma \ref{lem:init_P_bound}}
    By the concentration inequality \( \mathbb P[|x| > t] \leq 2\exp \left( - \frac{t^2}{2\sigma^2} \right) \) for the Gaussian random variable \(x\sim \mathcal{N}(0,\sigma^2)\) \cite[Lemma 1.3]{Rigollet2023}, we have 
    \[
    \mathbb{P}\left(\left\|\theta_i\right\|_2>M\right)\le 2(d+3)\exp\left(-\frac{1}{2}\cdot \frac{M^2}{d+3}\right).
    \]
    If we fix the right side of the above inequality to be $\frac{\delta}{2M_{\theta}}$, there holds
    \[
    \mathbb{P}\left(\left\|\theta_i\right\|_2>\sqrt{2(d+3)\ln\left(\frac{4(d+3)M_\theta}{\delta}\right)}\right)\le \frac{\delta}{2M_\theta},
    \]
    for every $i=1,\cdots,M_\theta$. 
    Thus,
    \[
    \mathbb{P}\left(\sup_{i\in\left\{1,\cdots, M_\theta\right\}}\left\|\theta_i\right\|_2 >\sqrt{2(d+3)\ln\left(\frac{4(d+3)M_\theta}{\delta}\right)}\right)\le \frac{\delta}{2}.
    \]
    Similarly, there holds
    \[
    \mathbb{P}\left(\sup_{j\in\left\{1,\cdots,M_\kappa\right\}}\left\|\kappa_j\right\|_2 > \sqrt{2(d+2)\ln \left(\frac{4(d+2)M_{\kappa}}{\delta}\right)}\right)\le \frac{\delta}{2}.
    \]
    Combining the two probability inequalities above, we complete the proof.
\subsubsection{Proof of Lemma \ref{L:Init-Gram}}
Since the spectral norm of a matrix is bounded by its Frobenius norm, it suffices to bound each entry of the difference matrix 
\begin{align*}
    \Delta G^\infty:=& G(0) - G^\infty = (\nabla_P \ell) (\nabla_P \ell)^{\mathrm{T}} - \E_P\left[ (\nabla_P \ell) (\nabla_P \ell)^{\mathrm{T}} \right] \\
    =& (\nabla_\theta \ell) (\nabla_\theta \ell)^{\mathrm{T}} - \E_\theta\left[ (\nabla_\theta \ell) (\nabla_\theta \ell)^{\mathrm{T}} \right] + (\nabla_\kappa \ell) (\nabla_\kappa \ell)^{\mathrm{T}} - \E_\kappa\left[ (\nabla_\kappa \ell) (\nabla_\kappa \ell)^{\mathrm{T}} \right] \\
    =& G_\theta(0) - G_\theta^\infty + G_\kappa(0) - G_\kappa^\infty 
    =: \Delta G_\theta^\infty + \Delta G_\kappa^\infty.
\end{align*}
We first consider the matrix \(\Delta G_\theta^\infty\), whose entries have the form
\begin{equation*}
\Delta G_\theta^\infty[p,q] = \llan \nabla_\theta \mathcal{A}_p u_\theta(z_p), \nabla_\theta \mathcal{A}_q u_\theta(z_q) \rran - \mathbb{E}_\theta \llan \nabla_\theta \mathcal{A}_p u_\theta(z_p), \nabla_\theta \mathcal{A}_q u_\theta(z_q) \rran, \quad p,q\in[N],
\end{equation*}
where \((z_p,\AA_p)\) and \((z_q,\AA_q)\) are the pair of spatial-temporal points and operators corresponding to their positions in the total loss vector \eqref{E:total-loss_vec}. There are many types of such pairs and we only consider as \((z_p,\AA_p)=((x_a^I,t_\tau),\AA^{R,0})\) and \((z_q,\AA_q)=((x_{a'}^I,0),\AA^{I,0,\bm{0}})\) with \(x_a^I,x_{a'}^I\in X^I\) an example. In this case, we have 
\begin{align*}
   \Delta G_\theta^\infty[p,q] &=  \llan \nabla_\theta \ell_{a,\tau}^{R,0}, \nabla_\theta \ell_{a'}^{I,0,\bm{0}} \rran - \mathbb{E}_\theta \llan \nabla_\theta \ell_{a,\tau}^{R,0}, \nabla_\theta \ell_{a'}^{I,0,\bm{0}} \rran \\
   &= \sum_{i=1}^{M} \llan \nabla_{\theta_i} \ell_{a,\tau}^{R,0}, \nabla_{\theta_i} \ell_{a'}^{I,0,\bm{0}} \rran - \mathbb{E}_{\theta_i} \llan \nabla_{\theta_i} \ell_{a,\tau}^{R,0}, \nabla_{\theta_i} \ell_{a'}^{I,0,\bm{0}} \rran \\
   &=: \frac{1}{M_\theta} \sum_{i=1}^{M} \left[ X_i( \ell_{a,\tau}^{R,0},  \ell_{a'}^{I,0,\bm{0}} ) - \mathbb{E}_{\theta_i} X_i( \ell_{a,\tau}^{R,0},  \ell_{a'}^{I,0,\bm{0}} ) \right] \\
   &=: \frac{1}{M_\theta} \sum_{i=1}^{M} Z_i( \ell_{a,\tau}^{R,0},  \ell_{a'}^{I,0,\bm{0}} ),
\end{align*}
with the random variable \(X_i( \ell_{a,\tau}^{R,0},  \ell_{a'}^{I,0,\bm{0}} )\) given by 
\[ X_i( \ell_{a,\tau}^{R,0},  \ell_{a'}^{I,0,\bm{0}} ) = \llan \sqrt{M_\theta} \nabla_{\theta_i} \ell_{a,\tau}^{R,0}, \sqrt{M_\theta} \nabla_{\theta_i} \ell_{a'}^{I,0,\bm{0}} \rran. \]
Recall from Appendix \ref{subset:norms_elements_nabla_P_ell}, for each \(i\in[M_\theta]\), we have 
\begin{align*}
   \left\| \nabla_{\theta_i} \ell_{a,\tau}^{R,0} \right\|_2^2 
   \lesssim&  \frac{1}{N^{T}N^{I}M_{\theta}} \max\{1,\|\theta_i\|_2\}^{2(s+4)}, \\
   \left\| \nabla_{\theta_i} \ell_{a'}^{I,0,\bm{0}} \right\|_2^2\lesssim&  \frac{1}{N^{I}M_{\theta}} \max\{1,\|\theta_i\|_2\}^{2(s+2)}.
\end{align*}
Therefore, we have 
\begin{align*}
    \left| X_i( \ell_{a,\tau}^{R,0},  \ell_{a'}^{I,0,\bm{0}} ) \right|^2 \leq  \left\| \sqrt{M_\theta} \nabla_{\theta_i} \ell_{a,\tau}^{R,0} \right\|_2^2 \left\| \sqrt{M_\theta} \nabla_{\theta_i} \ell_{a'}^{I,0,\bm{0}} \right\|_2^2 \lesssim \frac{1}{N^{T}N^{I}N^I} \max\{1,\|\theta_i\|_2\}^{2(2s+6)}.
\end{align*}
Note that \(u^{2k}\) for \(u\sim \mathcal{N}(0,1)\) is a sub-Weibull(\(\frac{1}{k}\)) random variable and 
\[ \|u\|^{2k} = \left( \sum_{i=1}^{d} u_i^2 \right)^k \le d^{k-1} \sum_{i=1}^{d} u_i^{2k}, \quad \text{ for } u\sim \mathcal{N}(0,I_d). \]
Thus with \(\alpha = \frac{1}{2s+6}\), we have
\[ \left\| X_i( \ell_{a,\tau}^{R,0},  \ell_{a'}^{I,0,\bm{0}} )\right\|_{\psi_\alpha} \lesssim \sqrt{\frac{1}{N^{T}N^{I}N^I}} \Big\| \|\theta_i\|_2^{2(2s+6)} \Big\|_{\psi_\alpha} \lesssim \frac{d^{2s+6}}{\sqrt{N^{T}N^{I}N^I}}.\]
Similarly, we have 
\[ \left| \mathbb{E}_{\theta_i} X_i( \ell_{a,\tau}^{R,0},  \ell_{a'}^{I,0,\bm{0}} ) \right| \leq \mathbb{E}_{\theta_i} \left| X_i( \ell_{a,\tau}^{R,0},  \ell_{a'}^{I,0,\bm{0}} ) \right| \lesssim  \mathbb{E}_{\theta_i} \frac{1}{\sqrt{N^{T}N^{I}N^I}} \|\theta_i\|_2^{2s+6} \lesssim \frac{d^{2s+6}}{\sqrt{N^{T}N^{I}N^I}}. \]
Since the constants are sub-Weibull(\(\alpha\)) for all \(\alpha>0\), we have 
\[ \|Z_i( \ell_{a,\tau}^{R,0},  \ell_{a'}^{I,0,\bm{0}} )\|_{\psi_\alpha} \lesssim \|X_i( \ell_{a,\tau}^{R,0},  \ell_{a'}^{I,0,\bm{0}} )\|_{\psi_\alpha} + \|\E_\theta X_i( \ell_{a,\tau}^{R,0},  \ell_{a'}^{I,0,\bm{0}} )\|_{\psi_\alpha}  \lesssim \frac{d^{2s+6}}{\sqrt{N^{T}N^{I}N^I}}.  \]
Therefore, in this case, we have, by Lemma \ref{L:Concen}, with probability at least \(1-2\delta\), 
\[  \Big| \Delta G_\theta^\infty[p,q] \Big| = 
	\left| \frac{1}{M_\theta} \sum_{i=1}^{M_\theta} Z_i( \ell_{a,\tau}^{R,0},  \ell_{a'}^{I,0,\bm{0}} ) \right| \lesssim
	\frac{d^{2s+6}}{\sqrt{N^{T}N^{I}N^I}}\left(\frac{1}{\sqrt{M_\theta}}\ln^{\frac{1}{2}}\left( \frac{1}{\delta} \right) + 
	\frac{1}{M_\theta} \ln^{2s+6}\left( \frac{1}{\delta} \right) \right) .  \]
Similarly, such inequality holds with probability at least \(1-2\delta\) for all other types of elements in \(\Delta G_\theta^\infty\), while the highest order of the term \(\ln(\delta^{-1})\) happens in the following case:
\[  \Big| \Delta G_\theta^\infty[p,q] \Big| = 
	\left| \frac{1}{M_\theta} \sum_{i=1}^{M_\theta} Z_i( \ell_{p,\tau}^{R,1},  \ell_{q,\tau}^{R,1} ) \right| \lesssim \frac{d^{2s+10}}{\sqrt{N^{T}N^{I}N^I}} 
	\left( \frac{1}{\sqrt{M_\theta}}\ln^{\frac{1}{2}}\left( \frac{1}{\delta} \right) + 
	\frac{1}{M_\theta} \ln^{2s+10}\left( \frac{1}{\delta} \right) \right).  \]
By squaring and summing over these elements and adjusting the probability for each inequality to \(1-\delta/N^2\), we have with probability at least \(1-\delta\),
\[ \|\Delta G_\theta^\infty\|_F^2 \lesssim d^{4(s+5)} \left( \frac{1}{M_\theta} \ln\left( \frac{N}{\delta}  \right) + \frac{1}{M_\theta^2} \ln^{4(s+5)}\left( \frac{N}{\delta} \right) \right). \]
In order to bound \(\|\Delta G_\theta^\infty\|_F\) by \(\lambda_{\min}\), we require the right hand side be smaller than \(\lambda_{\min}^2\),
from which we get 
	\[ M_\theta \gtrsim \frac{d^{4(s+5)}}{\lambda_{\min}^2} 
	\ln^{2(s+5)}\left(\frac{N}{\delta}\right). \]
Similarly, using the bound on the derivative of the network \(f_\kappa\), to bound \(\|\Delta G_\kappa^\infty\|_F\) by \(\lambda_{\min}\), we need 
	\[ M_\kappa \gtrsim \frac{d^{4(s+2)}}{\lambda_{\min}^2} 
	\ln^{2(s+2)}\left(\frac{2N^TN^I}{\delta}\right). \]

\subsubsection{Proof of Lemma \ref{lem:init_L_bound}}
By the Cauchy-Schwarz inequality and discarding the terms related to the PDE coefficients, the initial loss can be upper bounded as 
\[
L(P(0))\lesssim I_1+I_2+1,
\]
with 
\begin{equation*}
    \begin{split}
        I_1=&\frac{1}{N^T N^I}
\sum_{\tau=1}^{N^T}\sum_{a=1}^{N^I}
\sum_{\mathcal P\in \mathcal C_{TI}}
\left(\mathcal P u_\theta(x_a^I,t_\tau)\right)^2 +
\frac{1}{N^I}
\sum_{a=1}^{N^I}
\sum_{\mathcal P\in \mathcal C_I}
\left(\mathcal P u_\theta(x_a^I,0)\right)^2  \\
&+
\frac{1}{N^T N^B}
\sum_{\tau=1}^{N^T}\sum_{b=1}^{N^B}
\sum_{\mathcal P\in \mathcal C_B}
\left(\mathcal P u_\theta(x_b^B,t_\tau)\right)^2 +
\frac{1}{N^T N^S}
\sum_{\tau=1}^{N^T}\sum_{c=1}^{N^S}
\sum_{\mathcal P\in \mathcal C_S}
\left(\mathcal P u_\theta(x_c^S,t_\tau)\right)^2 ,
    \end{split}
\end{equation*}
and 
\[
I_2=\frac{1}{N^I}
\sum_{a=1}^{N^I}
\left(f_\kappa(x_a^I)\right)^2.
\]
Here \(\mathcal C_{TI}\), \(\mathcal C_I\), \(\mathcal C_B\), and \(\mathcal C_S\) denote the collections of differential operators acting on \(u_\theta\) in the corresponding parts of the empirical loss. More precisely, \(\mathcal C_{TI}=\cup_{r=0,1}\mathcal{C}_{\mathcal{A}^{R,r}}\), \(\mathcal C_I=\left(\cup_{|\alpha|\le 2}\mathcal{C}_{\mathcal{A}^{I,0,\alpha}}\right)\cup\left(\cup_{|\beta|\le 1}\mathcal{C}_{\mathcal{A}^{I,1,\beta}}\right)\), \(\mathcal C_B=\cup_{r=0,1,2}\mathcal{C}_{\mathcal{A}^{B,r}}\), and \(\mathcal{C}_{S}=\cup_{r=1,2} \mathcal{C}_{\mathcal{A}^{S,r}}\). In particular,
\[
\#\mathcal C_{TI}\lesssim 1,
\quad
\#\mathcal C_I\lesssim d^2,
\quad
\#\mathcal C_B\lesssim 1,
\quad
\#\mathcal C_S\lesssim 1 .
\]

We first estimate the terms involving \(u_\theta\). For every operator \(\mathcal P\) in the above collections, we write
\[
\mathcal P u_\theta(x,t)
=
\frac{1}{\sqrt{M_\theta}}
\sum_{i=1}^{M_\theta}
Y_i^{\mathcal P}(x,t),
\]
where
\[
Y_i^{\mathcal P}(x,t)
=
a_i^\theta
C_{\mathcal P}(w_i^\theta,v_i^\theta;x)
\sigma^{(r_{\mathcal P})}
\left(z_i^\theta(x,t)\right), \quad z_i^\theta(x,t)
=w_i^\theta\cdot x+v_i^\theta t+b_i^\theta.
\]
Since \(a_i^\theta\) is independent of \((w_i^\theta,v_i^\theta,b_i^\theta)\) and satisfies \(\mathbb E a_i^\theta=0\), we have
\(
\mathbb E Y_i^{\mathcal P}(x,t)=0 .
\)
Thus, for fixed \((x,t)\) and \(\mathcal P\), the random variables \(Y_i^{\mathcal P}(x,t)\) for \(i\in[M_\theta]\) are independent with zero mean.
By the boundedness of the domain and the growth condition on the activation function, 
we have
\[
\left|Y_i^{\mathcal P}(x,t)\right|
\lesssim
|a_i^\theta|
\left(|(w_i^\theta,v_i^\theta)|_2^{r_{\mathcal P}}\right)
\left(|z_i^\theta(x,t)|+1\right)^{s+1}.
\]
Since the sample points \((x,t)\) lie in a bounded domain, there holds
\(
|z_i^\theta(x,t)|
\lesssim
|\theta_i|_2 .
\)
Moreover, for all operators appearing in the loss, \(r_{\mathcal P}\leq 3\), which implies 
\[
\left|Y_i^{\mathcal P}(x,t)\right|
\lesssim
\max\{1,|\theta_i|_2\}^{s+5}.
\]
Note that \(\theta_i\sim\mathcal N(0,I_{d+3})\). By previous discussions, we have 
\[
\left|Y_i^{\mathcal P}(x,t)\right|_{\psi_{\alpha_\theta}}
\lesssim
(d+3)^{\frac{s+5}{2}},
\quad
\alpha_\theta=\frac{2}{s+5}.
\]
Applying Lemma \(\ref{L:Concen}\) to \(\mathcal P u_\theta(x,t)\) with \(a_i=\frac{1}{\sqrt{M_\theta}}\) and \(X_i=Y_i^{\mathcal P}(x,t)\), we get 
\[
\left|\mathcal P u_\theta(x,t)\right|
\lesssim
(d+3)^{\frac{s+5}{2}}
\sqrt{\ln\left(\frac{\bar N}{\delta}\right)}
+
\frac{(d+3)^{\frac{s+5}{2}}}{\sqrt{M_\theta}}
\ln^{\frac{s+5}{2}}
\left(\frac{\bar N}{\delta}\right)
\]
with probability $1-\frac{\delta}{\bar{N}}$. Taking a union bound over all sample points and all operators in \(\mathcal C_{TI}\), \(\mathcal C_I\), \(\mathcal C_B\), and \(\mathcal C_S\), and using the fact that the total number of such pairs is bounded by \(CN\) for some constant $C$, we obtain, with probability at least \(1-\frac{\delta}{2}\),
\[
\left|\mathcal P u_\theta(x,t)\right|
\lesssim
(d+3)^{\frac{s+5}{2}}
\sqrt{\ln\left(\frac{CN}{\delta}\right)}
+
\frac{(d+3)^{\frac{s+5}{2}}}{\sqrt{M_\theta}}
\ln^{\frac{s+5}{2}}
\left(\frac{CN}{\delta}\right)
\]
simultaneously for all relevant sample points and all relevant operators \(\mathcal P\).
This uniform estimate implies
\[
\begin{split}
I_1\lesssim
d^{s+5}
\ln\left(\frac{N}{\delta}\right)
+
\frac{d^{s+5}}{M_\theta}
\ln^{s+5}
\left(\frac{N}{\delta}\right)
+1 .
\end{split}
\]
Similarly, for the source network, we have with probability at least \(1-\frac{\delta}{2}\),
\[
|f_\kappa(x_a^I)|
\lesssim
(d+2)^{\frac{s+2}{2}}
\sqrt{\ln\left(\frac{CN^{I}}{\delta}\right)}
+
\frac{(d+2)^{\frac{s+2}{2}}}{\sqrt{M_\kappa}}
\ln^{\frac{s+2}{2}}
\left(\frac{CN^{I}}{\delta}\right)
\]
simultaneously for all \(a=1,\cdots,N^I\) with some constant $C$, which implies
\[
I_2
\lesssim
d^{s+2}
\ln\left(\frac{N^{I}}{\delta}\right)
+
\frac{d^{s+2}}{M_\kappa}
\ln^{s+2}
\left(\frac{N^{I}}{\delta}\right)
+1 .
\]

Combining the estimates for the \(u_\theta\) terms and the \(f_\kappa\) term, we conclude that, with probability at least \(1-\delta\),
\[
L(P(0))
\lesssim
d^{s+5}
\ln\left(\frac{N}{\delta}\right)
+
\frac{d^{s+5}}{M_\theta}
\ln^{s+5}
\left(\frac{N}{\delta}\right)
+
\frac{d^{s+2}}{M_\kappa}
\ln^{s+2}
\left(\frac{N^{I}}{\delta}\right)
+1 .
\]

\subsection{Proofs in Subsection \ref{subse:one_step}}

\subsubsection{Proof of Lemma \ref{lem:change_P_one_step}}
    The change of $w^\theta_i$ is given by 
    \begin{equation*}
        \begin{split}
            \left\|\bar w^{\theta}_i-w_i^{\theta}\right\|_2^2=&\left\|\eta\partial_{w_i^{\theta}}L(P)\right\|_2^2
            =\eta^2\left\|\ell(P)^{\mathrm{T}}\nabla_{w_i^{\theta}}\ell(P)\right\|_2^2\\
            \le & \eta^2 \left\|\ell(P)\right\|_2^2 \left\|\nabla_{w_i^\theta}\ell\left(P\right)\right\|_{F}^2\\
            \lesssim & \eta^2 L(P)\left(\sum_{\mathcal{P}\in\mathcal{C}}\sup_{x\in \overline{\Omega}, t\in[0,T]} \left\|\nabla_{w_i^{\theta}}\mathcal{P}u_{\theta}\right\|_2^2\right)\\
            \lesssim & \eta^2 L(P)\frac{1}{M_{\theta}}\Lambda_0(S^{\theta_i})S^{\theta_i,4}\sum_{\mathcal{P}\in\mathcal{C}}\left(B_{\mathcal{P},w}(S^{\theta_i})+B_{\mathcal{P}}(S^{\theta_i})\right)\\
            \lesssim & \frac{1}{M_{\theta}}\eta^2L(P)d^2B_{\theta}^{2(s+5)}
        \end{split}
    \end{equation*}
    where we use the inequality \eqref{eq:P_u_theta_w_bound} in Appendix \ref{subse:appendix_terms}.
    By the inequalities \eqref{eq:P_u_theta_v_bound}, \eqref{eq:P_u_theta_a_and_b_bound}, we have for $i=1,\cdots, M_\theta$, 
    \begin{align*}
        \left|\bar v_i^{\theta}-v_i^{\theta}\right|^2\lesssim & \eta^2 L(P)\frac{1}{M_{\theta}}\Lambda_0(S^{\theta_i})S^{\theta_i,4}\sum_{\mathcal{P}\in\mathcal{C}}\left(B_{\mathcal{P},v}(S^{\theta_i})+B_{\mathcal{P}}(S^{\theta_i})\right)\lesssim  \frac{1}{M_{\theta}}\eta^2L(P)d^2B_{\theta}^{2(s+5)},\\
        \left|\bar b_i^{\theta}-b_i^{\theta}\right|^2\lesssim & \eta^2 L(P)\frac{1}{M_{\theta}}\Lambda_0(S^{\theta_i})S^{\theta_i,4}\sum_{\mathcal{P}\in\mathcal{C}}B_{\mathcal{P}}(S^{\theta_i})\lesssim  \frac{1}{M_{\theta}}\eta^2L(P)d^2B_{\theta}^{2(s+5)},\\
        \left|\bar a_i^{\theta}-a_i^{\theta}\right|^2\lesssim & \eta^2 L(P)\frac{1}{M_{\theta}}\Lambda_0(S^{\theta_i})\sum_{\mathcal{P}\in\mathcal{C}}B_{\mathcal{P}}(S^{\theta_i})\lesssim  \frac{1}{M_{\theta}}\eta^2L(P)d^2B_{\theta}^{2(s+4)}.
    \end{align*}
    % Similarly, for the source network we have for all $j=1,\cdots, M_\kappa$
    % \begin{align*}
    %     \left\|\bar w_j^\kappa-w_j^{\kappa}\right\|_2^2\lesssim &
    %     \eta^2 L(P)\frac{1}{M_{\kappa}}
    %     \Lambda_0(S^{\kappa_j})S^{\kappa_j,3}
    %     \lesssim
    %     \frac{1}{M_{\kappa}}\eta^2L(P)
    %     B_{\kappa}^{2(s+2)},\\
    %     \left|\bar b_j^\kappa-b_j^\kappa\right|^2 \lesssim &
    %     \eta^2 L(P)\frac{1}{M_{\kappa}}
    %     \Lambda_0(S^{\kappa_j})S^{\kappa_j,3}
    %     \lesssim
    %     \frac{1}{M_{\kappa}}\eta^2L(P)
    %     B_{\kappa}^{2(s+2)},\\
    %     \left|\bar a_j^\kappa-a_j^\kappa\right|^2 \lesssim &
    %     \eta^2 L(P)\frac{1}{M_{\kappa}}
    %     \Lambda_0(S^{\kappa_j})
    %     \lesssim
    %     \frac{1}{M_{\kappa}}\eta^2L(P)
    %     B_{\kappa}^{2(s+1)}.
    % \end{align*}
    Therefore, we have the inequality 
    \begin{equation*}
        \sup_{i\in\{1,\cdots,M_\theta\}} \left\|\bar \theta_i-\theta_i\right\|_2\lesssim \frac{\eta}{\sqrt{M_{\theta}}}d B_{\theta}^{s+5}\sqrt{L(P)}, 
    \end{equation*}
    where the implicit constant only depends on $\Omega$, and $T$. Similarly, for the source network we have
    \begin{equation*}
        \sup_{j\in\{1,\cdots,M_\kappa\}} \left\|\bar \kappa_j-\kappa_j\right\|_2\lesssim \frac{\eta}{\sqrt{M_{\kappa}}}B_{\kappa}^{s+2}\sqrt{L(P)}.
    \end{equation*}

\subsubsection{Proof of Lemma \ref{lem:change_L_one_step}}
Note that $\bar{P}=P+h(1)$ with
    \[h(s)=\begin{pmatrix}
        h_\theta(s) & h_\kappa(s)
    \end{pmatrix}
    =\begin{pmatrix}
        -s\eta\nabla_\theta L(P) & -s\eta\nabla_\kappa L(P)
    \end{pmatrix}=-s\eta\nabla_PL(P). 
    \]
Since $P+h(s)=(1-s)P+s\bar{P}$ is a convex combination of $P$ and $\bar{P}$ for $s\in[0,1]$, we can use the 
bounds $S^{\theta}$ and $S^{\kappa}$ in \eqref{eq:def_S_theta} and \eqref{eq:def_S_kappa} to estimate $P+h(s)$. Note that 
\begin{equation*}
    \begin{split}
        L(\bar{P})=&\frac{1}{2}\left\|\ell(\bar{P})\right\|_2^2
        = \frac{1}{2}\left\|\ell(\bar{P})-\ell(P)\right\|_2^2+\ell(P)^{\mathrm{T}}\left(\ell(\bar P)-\ell(P)\right)+\frac{1}{2}\left\|\ell(P)\right\|_2^2.
    \end{split}
\end{equation*}
The first term can be bound by \eqref{eq:ell_Lip} as
\begin{equation}\label{eq:upstep_first_term}
    \begin{split}
        \frac{1}{2}\left\|\ell(\bar{P})-\ell(P)\right\|_2^2\lesssim & \left\|h_\theta(1)\right\|_2^2 \sum_{\mathcal{P}\in\mathcal{C}}\Phi_{\mathcal P}^{(0)}(S^{\theta},S^{\bar\theta})+\left\|h_\kappa(1)\right\|_2^2\Psi^{(0)}(S^{\kappa},S^{\bar\kappa})\\
        \lesssim & \eta^2L(P)\left(V_{\theta}(P;\mathcal{C})\sum_{\mathcal{P}\in\mathcal{C}}\Phi_{\mathcal P}^{(0)}(S^{\theta},S^{\bar{\theta}})+V_{\kappa}(P)\Psi^{(0)}(S^{\kappa},S^{\bar{\kappa}})\right).
    \end{split}
\end{equation}
where the last line is due to \eqref{eq:L_theta_bound} and \eqref{eq:L_kappa_bound}.
The second term can be decomposed as 
\begin{equation*}
    \begin{split}
        &\ell(P)^{\mathrm{T}}\left(\ell(\bar{P})-\ell\left(P\right)\right)\\
        = & \int_{0}^{1}\ell(P)^{\mathrm{T}}\nabla_{P}\ell\left(P+h(s)\right)\left(-\eta \nabla_{P}L(P)\right)^{\mathrm{T}}~\mathrm{d}s\\
        = & \int_0^{1}\ell(P)^{\mathrm{T}}\left(\nabla_{P}\ell(P+h(s))-\nabla_P\ell(P)\right)\left(-\eta\nabla_{P}L(P
        )\right)^{\mathrm{T}}~\mathrm{d}s\\
        &-\eta\int_{0}^{1}\ell(P)^{\mathrm{T}}\nabla_{P}\ell(P)\left(\nabla_{P}\ell(P)\right)^{\mathrm{T}}\ell(P)~\mathrm{d}s,\\
        :=&I_1-I_2,
    \end{split}
\end{equation*}
where we use the expressions $P=P+h(0)$, $\bar{P}=P+h(1)$, and $\nabla_PL(P)=\ell^{\mathrm{T}}\nabla_P\ell(P)$.
The term \(I_1\) satisfies 
\begin{equation}\label{eq:I_1}
    \begin{split}
        I_1^2\le &\eta^2\int_0^{1}\left\|\ell(P)\right\|_2^2\left\|\nabla_{P}\ell(P+h(s))-\nabla_{P}\ell(P)\right\|_F^2\left\|\nabla_{P}L(P)\right\|_2^2~\mathrm{d}s\\
        \lesssim & \eta^2 V(P;\mathcal{C})\left(L(P)\right)^2\int_0^1\left(\frac{1}{M_{\theta}}\left\|h_\theta(s)\right\|_2^2U_\theta(S^\theta,S^{\bar\theta};\mathcal{C})+\frac{1}{M_\kappa}\left\|h_\kappa(s)\right\|_2^2 U_{\kappa}(S^{\kappa},S^{\bar{\kappa}})\right)~\mathrm{d}s\\
        \lesssim & \eta^4 V(P;\mathcal{C}) (L(P))^2\left(\frac{1}{M_\theta}\left\|\nabla_\theta L(P)\right\|_2^2 U_\theta(S^{\theta},S^{\bar\theta};\mathcal{C})+\frac{1}{M_\kappa}\left\|\nabla_\kappa L(P)\right\|_2^2 U_\kappa(S^\kappa,S^{\bar\kappa})\right)\\
        \lesssim & \eta^4 \left(L(P)\right)^3 V(P;\mathcal{C})\left(\frac{V_\theta (P)U_\theta(S^{\theta},S^{\bar\theta};\mathcal{C})}{M_\theta}+\frac{V_\kappa(P) U_\kappa(S^\kappa,S^{\bar\kappa})}{M_\kappa}\right),
    \end{split}
\end{equation}
where the second line is due to \eqref{eq:L_P_bound}, \eqref{eq:ell_theta_Lip}, and \eqref{eq:ell_kappa_Lip}, while the last line is due to \eqref{eq:L_theta_bound} and \eqref{eq:L_kappa_bound}.
Therefore, 
\begin{equation*}
\begin{split}  
    \ell(P)^{\mathrm{T}}\left(\ell(\bar{P})-\ell(P)\right)\le& -2\eta L(P)\lambda_{\min}(G(P))\\
    & +  C\eta^2 (L(P))^{\frac{3}{2}}\sqrt{ V(P;\mathcal{C})\left(\frac{V_\theta (P)U_\theta(S^{\theta},S^{\bar\theta};\mathcal{C})}{M_\theta}+\frac{V_\kappa(P) U_\kappa(S^\kappa,S^{\bar\kappa})}{M_\kappa}\right)},
\end{split}
\end{equation*}
where the $C$ is the square root of the implicit constant in \eqref{eq:I_1}.

In summary, we have 
\begin{equation*}
    \begin{split}
        L(\bar{P})\le L(P)\left(1-2\eta \lambda_{\min} (G(P))+C\eta^2(L(P))^{\frac{1}{2}}D(P,\bar{P},M_{\theta},M_{\kappa};\mathcal{C})+C'\eta^2 D'(P,\bar{P};\mathcal{C})\right),
    \end{split}
\end{equation*}
where $C'$ is the implicit constant in \eqref{eq:upstep_first_term}, and 
\begin{align*}
    D(P,\bar{P},M_{\theta},M_{\kappa};\mathcal{C})=& \sqrt{V(P;\mathcal{C})\left(\frac{V_\theta (P;\mathcal{C})U_\theta(S^{\theta},S^{\bar\theta};\mathcal{C})}{M_\theta}+\frac{V_\kappa(P) U_\kappa(S^\kappa,S^{\bar\kappa})}{M_\kappa}\right)}\\
    \lesssim & \left(dB_{\theta}^{s+5}+B_{\kappa}^{s+2}\right)\left(\frac{d^2B_{\theta}^{2s+9}}{\sqrt{M_{\theta}}}+\frac{B_{\kappa}^{2s+3}}{\sqrt{M_\kappa}}\right)\\
    D'(P,\bar{P};\mathcal{C})=&V_{\theta}(P;\mathcal{C})\sum_{\mathcal{P}\in\mathcal{C}}\Phi_{\mathcal P}^{(0)}(S^{\theta},S^{\bar\theta})+V_{\kappa}(P)\Psi^{(0)}(S^{\kappa},S^{\bar\kappa})\\
    \lesssim & d^4B_\theta^{4s+18}+B_{\kappa}^{4s+6}.
\end{align*}
Here, The $C$ and $C'$ depend only on $\Omega$, and $T$.
Therefore,
\begin{equation*}
\begin{split}
    L(\bar{P})\le & L(P)\Big(1-2\eta\lambda_{\min }(G(P))+C\eta^2 \left(L(P)\right)^{\frac{1}{2}}\left(dB_{\theta}^{s+5}+B_{\kappa}^{s+2}\right)\left(\frac{d^2B_{\theta}^{2s+9}}{\sqrt{M_{\theta}}}+\frac{B_{\kappa}^{2s+3}}{\sqrt{M_\kappa}}\right)\\
    &\quad +C'\eta^2\left(d^4B_\theta^{4s+18}+B_{\kappa}^{4s+6}\right)\Big)
\end{split}
\end{equation*}
Therefore, 
\[
L(\bar{P})\le L(P)\left(1-\eta\lambda_{\min}(G(P))\right),
\]
if the learning rate and network widths satisfy
\begin{gather*}
    \eta\le \frac{\lambda_{\min}(G(P))}{2C'\left(d^{4}B_{\theta}^{4s+18}+B_{\kappa}^{4s+6}\right)}\asymp \frac{\lambda_{\min}(G(P))}{d^{2s+13}\left(\ln(dM_{\theta}/\delta)\right)^{2s+9}+d^{2s+3}(\ln(dM_{\kappa}/\delta))^{2s+3}},\\
    \frac{\eta}{\sqrt{M_{\theta}}}\le \frac{\lambda_{\min }(G(P))}{4C\sqrt{L(P)}d^2B_\theta^{2s+9}(dB_\theta^{s+5}+B_{\kappa}^{s+2})}, \\
    \frac{\eta}{\sqrt{M_{\kappa}}}\le \frac{\lambda_{\min}(G(P))}{4C\sqrt{L(P)} B_{\kappa}^{2s+3}(dB_{\theta}^{s+5}+B_{\kappa}^{s+2})}.
\end{gather*}
We can choose 
\[
\sqrt{M_{\theta}}\ge \frac{2C\sqrt{L(P)}d^2B_{\theta}^{2s+9}}{C'}\ge \frac{2C\sqrt{L(P)}d^2B_{\theta}^{2s+9}\left(dB_{\theta}^{s+5}+B_{\kappa}^{s+2}\right)}{C'(d^2B_{\theta}^{2s+9}+B_{\kappa}^{2s+3})}
\]
\[
\sqrt{M_{\kappa}}\ge \frac{2C\sqrt{L(P)}B_{\kappa}^{2s+3}}{C'}\ge \frac{2C\sqrt{L(P)}B_{\kappa}^{2s+3}(dB_{\theta}^{s+5}+B_{\kappa}^{s+2})}{C' (d^2B_{\theta}^{2s+9}+B_{\kappa}^{2s+3})}
\]
to achieve the bounds for $\eta/\sqrt{M_{\theta}}$ and $\eta/\sqrt{M_{\kappa}}$, which requires 
\begin{equation*}
    M_\theta\gtrsim L(P) d^{2s+13}\left(\ln \left(\frac{dM_{\theta}}{\delta}\right)\right)^{2s+9},\quad M_{\kappa}\gtrsim L(P)d^{2s+3}\left(\ln \left(\frac{d M_{\kappa}}{\delta}\right)\right)^{2s+3}.
\end{equation*}

\subsection{Proofs in Subsection \ref{subse:converge}}

\subsubsection{Proof of Lemma \ref{lem:G_F_norm_Lip}}
    Let $\bar G=\bar G_\theta+\bar G_{\kappa}$ with $\bar G_\theta=\nabla_\theta\ell(\bar P)\left(\nabla_{\theta}\ell(\bar P)\right)^{\mathrm{T}}$ and $\bar G_\kappa=\nabla_\kappa\ell(\bar P)\left(\nabla_{\kappa}\ell(\bar P)\right)^{\mathrm{T}}$. Similarly, we decompose $G=G_\theta+G_\kappa$. 
    Let $\Delta G_{\theta}=\bar G_\theta-G_\theta$ and $\Delta G_{\kappa}=\bar G_\kappa-G_\kappa$.
    \begin{equation*}
        \begin{split}
            \left|\Delta G_{\theta}[p,q]\right|^2=&\left|\left<\nabla_{\theta}\mathcal{A}_p u_{\bar \theta}(z_p),\nabla_{\theta}\mathcal{A}_q u_{\bar \theta}(z_q) \right>-\left<\nabla_{\theta}\mathcal{A}_p u_{\theta}(z_p),\nabla_{\theta}\mathcal{A}_q u_{\theta}(z_q)\right>]\right|^2\\
            \lesssim &\left|\left<\nabla_{\theta}\mathcal{A}_p u_{\bar \theta}(z_p),\nabla_{\theta}\mathcal{A}_q u_{\bar \theta}(z_q) - \nabla_{\theta}\mathcal{A}_q u_{\theta}(z_q)\right>\right|^2+\left|\left<\nabla_{\theta}\mathcal{A}_p u_{\bar \theta}(z_p)-\nabla_{\theta}\mathcal{A}_p u_{\theta}(z_p),\nabla_{\theta}\mathcal{A}_q u_{\theta}(z_q)\right>\right|^2.
        \end{split}
    \end{equation*}
    Here are many types of such pairs and we only consider \((z_p,\AA_p)=((x_a^I,t_\tau),\AA^{R,0})\) and \((z_q,\AA_q)=((x_{a'}^I,0),\AA^{I,0,\bm{0}})\) with \(x_a^I,x_{a'}^I\in X^I\) as an example. With the bounds in Appendix \ref{subset:norms_elements_nabla_P_ell}, there holds
    \begin{equation*}
        \begin{split}
            \left|\Delta G_{\theta}[p,q]\right|^2\lesssim & M_{\theta}\left(\sum_{i=1}^{M_{\theta}}\left\|\nabla_{\theta_i}\ell_{a,\tau}^{R,0}(\bar P)\right\|_2^2\left\|\nabla_{\theta_i}\ell_{a'}^{I,0,\bm{0}}(P)-\nabla_{\theta_i}\ell_{a'}^{I,0,\bm{0}}(\bar P)\right\|_2^2\right)\\
            &+M_{\theta}\left(\sum_{i=1}^{M_{\theta}}\left\|\nabla_{\theta_i}\ell_{a'}^{I,0,\bm{0}}(P)\right\|_2^2\left\|\nabla_{\theta_i}\ell_{a,\tau}^{R,0}(P)-\nabla_{\theta_i}\ell_{a,\tau}^{R,0}(\bar P)\right\|_2^2\right)\\
            \lesssim & \frac{1}{N^{T}N^{I}N^{I}M_{\theta}}\left(\sum_{i=1}^{M_{\theta}}B_{\theta}^{p_{\mathcal{A}^{R,0}}}B_{\theta}^{q_{\mathcal{A}^{I,0,\bm{0}}}}\left\|\theta_i-\bar\theta_i\right\|_2^2\right)\\
            & + \frac{1}{N^{T}N^{I}N^{I}M_{\theta}}\left(\sum_{i=1}^{M_{\theta}}B_{\theta}^{p_{\mathcal{A}^{I,0,\bm{0}}}}B_{\theta}^{q_{\mathcal{A}^{R,0}}}\left\|\theta_i-\bar\theta_i\right\|_2^2\right)\\
            \lesssim & \frac{1}{N^{T}N^{I}N^{I}M_{\theta}}B_{\theta}^{\max\left\{p_{\mathcal{A}^{R,0}}+q_{\mathcal{R}^{I,0,\bm{0}}},p_{\mathcal{A}^{I,0,\bm{0}}}+q_{\mathcal{A}^{R,0}}\right\}}\left\|\theta-\bar{\theta}\right\|_2^2\\
            \lesssim & \frac{1}{N^{T}N^{I}N^{I}M_{\theta}}B_{\theta}^{2(2s+5)}\left\|\theta-\bar{\theta}\right\|_2^2.
        \end{split}
    \end{equation*}

    Then, by summing up all the possible $p$ and $q$, there holds
    \[
    \left\|\Delta G_\theta\right\|_F^2\lesssim \frac{d^2+2d+8}{M_{\theta}}B_{\theta}^{2(2s+9)}\left\|\theta-\bar{\theta}\right\|_2^2. 
    \]
    Similarly, for the source network, we have 
    \[
    \left\|\Delta G_\kappa \right\|_{F}^2\lesssim \frac{1}{M_{\kappa}}B_{\kappa}^{2(2s+3)}\left\|\kappa-\bar{\kappa}\right\|_2^2.
    \]
    The proof is completed by the inequality $\left\|\bar{G}-G \right\|_{F}^2\leq \left\|\Delta G_\theta\right\|_F^2+\left\|\Delta G_\kappa\right\|_F^2$.

\subsubsection{Proof of Theorem \ref{thm:global_convergence}}
Before proving Theorem \ref{thm:global_convergence}, we first establish the following lemma.
\begin{lemma}\label{lem:update}
Suppose the initial parameters satisfy \(\sup_{i\in [M_\theta]}\left\|\theta_i(0)\right\|_2\le \frac{B_{\theta}}{2}\) and \(\sup_{j\in [M_\kappa]}\left\|\kappa_j(0)\right\|_2\le \frac{B_{\kappa}}{2}\).
% with $B_\theta\asymp \sqrt{d\ln(dM_{\theta}/\delta)}$ and $B_{\kappa}\asymp \sqrt{d\ln(dM_{\kappa}/\delta)}$ for some $\delta\in(0,1)$.
% {\color{red} [Is the asymptotic quantity needed in this Lemma?]}
Moreover, assume the minimum eigenvalue of the initial Gram matrix $G(0)=\nabla_{P}\ell(P(0))\left(\nabla_{P}\ell (P(0))\right)^{\mathrm{T}}$ satisfies $\lambda_{\min}(G(0))\ge 2\lambda$ for some $\lambda>0$. Let the parameters follows the gradient descent update step \eqref{E:training-step}.
If the learning rate is small enough such that
\[
0<\eta \le \min\left\{\frac{1}{\lambda}, \frac{C_4 \lambda}{d^4 B_{\theta}^{4s+18}+B_{\kappa}^{4s+6}}\right\},
\]
and $M_{\theta}$, $M_{\kappa}$ is large enough such that
\begin{align*}
    M_{\theta}\ge & \max\left\{ \frac{8C_1C_2^2d^4 B_{\theta}^{6s+28} L(P(0))}{\lambda^4},\; \frac{16C_2^2 d^2B_{\theta}^{2s+8} L(P(0))}{\lambda^2}, \: C_3L(P(0))d^4 B_{\theta}^{4s+18}\right\},\\
    M_{\kappa}\ge & \max \left\{\frac{8C_1C_2^2 B_{\kappa}^{6s+10}L(P(0))}{\lambda^4},\; \frac{16C_2^2B_\kappa^{2s+2}L(P(0))}{\lambda^2}, \; C_3 L(P(0))B_{\kappa}^{4s+6}\right\},
\end{align*}
with $C_1$, $C_2$, $C_3$ and $C_4$ are the same as in Lemma \ref{lem:G_F_norm_Lip}, Lemma \ref{lem:change_P_one_step} and Lemma \ref{lem:change_L_one_step}. 
Then, for all $k$: 
\begin{enumerate}[label=(\alph*)]
    \item \label{enum:P_bound} $\sup_{i\in\{1,\cdots,M_{\theta}\}}\left\|\theta_i(k)\right\|_2\le B_{\theta},\quad \sup_{j\in\{1,\cdots,M_{\kappa}\}}\left\|\kappa_j(k)\right\|_2\le B_{\kappa}$,\vspace{0.5em}
    \item \label{enum:G_eigen_bound} $\lambda_{\min}(G(k))\ge \lambda$,\vspace{0.5em}
    \item \label{enum:L_bound} $L(P(k))\le (1-\eta \lambda)^{k}L(P(0))$.
\end{enumerate}

\end{lemma}
\begin{proof}
We proceed by induction on $k$. The base case $k=0$ is easily verified. For the induction hypothesis, suppose that the statement is true for every $0 \le j < k$. We now prove that the statement also holds when $j=k$. 
First, we consider the change on $\theta_i$: 
\begin{equation}\label{eq:theta_i_chage_k_step}
    \begin{split}
        \left\|\theta_i(k)-\theta_i(0)\right\|_2\le & \sum_{\ell=0}^{k-1}\left\|\theta_i(\ell+1)-\theta_i(\ell)\right\|_2\\
        \le & \sum_{\ell=0}^{k-1}C_2\frac{\eta}{\sqrt{M_{\theta}}} dB_{\theta}^{s+5} \sqrt{L(P(\ell))}\\
        \le & \sum_{\ell=0}^{k-1} C_2\frac{\eta}{\sqrt{M_{\theta}}}dB_{\theta}^{s+5}(1-\eta \lambda)^{\frac{\ell}{2}}\sqrt{L(P(0))}\\
        \le & \frac{C_2\eta}{\sqrt{M_{\theta}}}dB_{\theta}^{s+5}\frac{1}{1-\sqrt{1-\eta \lambda}}\sqrt{L(P(0))}\\
        \le & \frac{2C_2d B_{\theta}^{s+5}}{\sqrt{M_{\theta}}\lambda}\sqrt{L(P(0))},
    \end{split}
\end{equation}  
where the second line is due to Lemma \ref{lem:change_P_one_step} and \ref{enum:P_bound} for $\ell<k$, while the third line is due to \ref{enum:L_bound} for $\ell<k$.
Therefore, 
\begin{equation*}
    \begin{split}
        \left\|\theta_i(k)\right\|_2\le \left\|\theta_i(k)-\theta_{i}(0)\right\|_2+\left\|\theta_i(0)\right\|_2 \le  B_{\theta}\left(\frac{2C_2d B_{\theta}^{s+4}}{\sqrt{M_{\theta}}\lambda}\sqrt{L(P(0))}+\frac{1}{2}\right).
    \end{split}
\end{equation*}
In particular, we have $\left\|\theta_i(k)\right\|_2\le B_{\theta}$ for every $i=1,\cdots,M_\theta$, if 
\[
M_{\theta}\ge \frac{16C_2^2 d^2B_{\theta}^{2s+8} L(P(0))}{\lambda^2}.
\]
Similarly, for the source network, we have 
\begin{equation}\label{eq:kappa_j_change_k_step}
    \left\|\kappa_j(k)-\kappa_j(0)\right\|\le \frac{2C_2B_{\kappa}^{s+2}}{\sqrt{M_\kappa}\lambda}\sqrt{L(P(0))}, 
\end{equation}
and $\left\|\kappa_j\right\|_2\le B_{\kappa}$ for every $j=1,\cdots, M_\kappa$ if 
\[
M_\kappa \ge \frac{16C_2^2B_\kappa^{2s+2}L(P(0))}{\lambda^2}.
\]
Therefore, the \ref{enum:P_bound} is proved for $j=k$. 

Then, according to the Lemma \ref{lem:G_F_norm_Lip}, there holds,
\begin{equation*}
    \begin{split}
        \left\|G(k)-G(0)\right\|_{F}^2\le & \frac{C_1 d^2}{M_\theta }B_{\theta}^{2(2s+9)}\left\|\theta(k)-\theta(0)\right\|_2^2+\frac{C_1}{M_{\kappa}}B_{\kappa}^{2(2s+3)}\left\|\kappa(k)-\kappa(0)\right\|_2^2\\
        \le & \frac{4C_1C_2^2 L(P(0))}{\lambda^2}\left(\frac{d^4 B_{\theta}^{6s+28}}{M_{\theta}}+\frac{B_{\kappa}^{6s+10}}{M_{\kappa}}\right),
    \end{split}
\end{equation*}
where we use the bounds \eqref{eq:theta_i_chage_k_step} and \eqref{eq:kappa_j_change_k_step}.
Thus, $\left\|G(k)-G(0)\right\|_{F}^2\le \lambda^2$ if 
\begin{align*}
    M_{\theta}\ge \frac{8C_1C_2^2d^4 B_{\theta}^{6s+28} L(P(0))}{\lambda^4},\quad M_{\kappa}\ge \frac{8C_1C_2^2 B_{\kappa}^{6s+10}L(P(0))}{\lambda^4}. 
\end{align*}
Then, $\lambda_{\min}(G(k))\ge \lambda_{\min}(G(0))-\left\|G(k)-G(0)\right\|_F \ge \lambda$, which demonstrate \ref{enum:G_eigen_bound} for $j=k$.  

Finally, according to Lemma \ref{lem:change_L_one_step} for $P=P(k-1)$ and $\bar{P}=P(k)$, we have 
\begin{equation*}
    \begin{split}
        L(P(k))\le (1-\eta \lambda) L(P(k-1))\le (1-\eta\lambda)^{k}L(P(0)).
    \end{split}
\end{equation*}
since $L(P(k-1))\le L(P(0))$ and 
$\lambda_{\min}(G(P(k-1)))\ge \lambda$. Thus, the \ref{enum:L_bound} is proved for $j=k$.
\end{proof}

Now, we prove Theorem \ref{thm:global_convergence}. First, combining Lemmas \ref{L:Init-Gram}, \ref{lem:init_P_bound} and \ref{lem:init_L_bound}, 
the following hold simultaneously with probability at least \(1-3\delta\) based on the widths assumption,
\begin{equation}\label{eq:initial_events_global}
\lambda_{\min}(G(0))
\ge
2\lambda, 
\quad 
L(P(0))
\le
L_0,
\end{equation}
\begin{equation}\label{eq:initial_parameter_events_global}
\max_{1\le i\le M_\theta}
\|\theta_i(0)\|_2
\le
\frac{B_\theta}{2},
\quad
\max_{1\le j\le M_\kappa}
\|\kappa_j(0)\|_2
\le
\frac{B_\kappa}{2},
\end{equation}
Moreover, the inequality \(L(P(0))\le L_0\) implies the assumed width conditions
also satisfy the width requirement in Lemma \ref{lem:update}. The conclusions follow by Lemma \ref{lem:update} together with the inequality 
\[
L(P(k))
\le
(1-\eta\lambda)^kL(P(0)) 
\le
(1-\eta\lambda)^kL_0 
\leq e^{-\eta\lambda k}L_0.
\]

\end{document}